\pdfoutput=1
\documentclass{article}

\usepackage{amsmath}
\usepackage{amsthm}
\usepackage{amssymb}
\usepackage{algorithm}
\usepackage{caption}
\usepackage{graphicx}
\usepackage{grffile}
\usepackage{wrapfig,epsfig}
\usepackage{url}
\usepackage{epstopdf}
\usepackage[svgnames]{xcolor}
\usepackage[colorlinks,citecolor=DarkGreen,linkcolor=FireBrick,urlcolor=FireBrick,linktocpage,unicode]{hyperref}

\usepackage{bbm}
\usepackage{dsfont}

    \PassOptionsToPackage{numbers, compress}{natbib}

\usepackage[main, final]{neurips_2026}

\usepackage[utf8]{inputenc}
\usepackage[T1]{fontenc}
\usepackage{mathtools}
\usepackage{slashed}
\usepackage{braket}
\usepackage{microtype}
\usepackage{hyperref}
\usepackage{enumitem}

\let\neuripsauthor\author
\let\neuripsmaketitle\maketitle
\let\neuripsAnd\And
\let\neuripsAND\AND

\allowdisplaybreaks
\usepackage{graphicx}
\usepackage{tikz}
\usepackage{tikz-cd}
\usepackage{times}
 
\usepackage{bm}
\usepackage{physics}
\usepackage{xcolor}
\usepackage{natbib}
\usepackage{mdframed}
\usepackage{nicefrac}
\usepackage{booktabs}
\usepackage{lipsum}
\usepackage{titlesec}
\usepackage{wrapfig,lipsum,booktabs}
\usepackage{authblk}
\usepackage{blindtext}
\usepackage[font=small]{caption}

\usepackage{algorithm}
\usepackage{algpseudocode}
\newcommand{\commentsymbol}{//}%
\algrenewcommand\algorithmiccomment[1]{\hfill {\footnotesize \commentsymbol{} #1}}

\usepackage{titletoc}
\usepackage{todonotes}
\usepackage{authblk}
\usepackage{setspace}
\usepackage{dsfont}

\usepackage[nameinlink,capitalize,noabbrev]{cleveref}

\usepackage{CJK}

\usepackage{array}
\usepackage{bbm}
\usepackage{makecell}

\newcommand{\crefitem}[2]{(\ref{#2})}

\usepackage{dashbox}
\usepackage{xcolor}
\usepackage{colortbl}
\definecolor{lightyellow}{rgb}{1.0, 0.95, 0.7}
\definecolor{Blue}{rgb}{0, 0, 0.8}
\definecolor{blue}{rgb}{0,0,1}
\definecolor{darkgreen}{rgb}{0,0.40,0}
\definecolor{firebrick}{rgb}{0.698,0.133,0.133}
\newif\ifshowmarks
\ifshowmarks
  \colorlet{markred}{red}\colorlet{markblue}{blue}\colorlet{markgreen}{darkgreen}
\else
  \colorlet{markred}{black}\colorlet{markblue}{black}\colorlet{markgreen}{black}
\fi
\newcommand*{\red}[1]{\textcolor{markred}{#1}}

\newcommand*{\Blue}[1]{#1}
\newcommand*{\blue}[1]{\textcolor{markblue}{#1}}
\newcommand*{\green}[1]{\textcolor{markgreen}{#1}}

\newenvironment{keepblue}{}{}

\colorlet{markgrev}{black}

\newcommand*{\grev}[1]{\textcolor{markgrev}{#1}}
\newenvironment{grevedit}{\color{markgrev}}{}

\colorlet{markcrev}{black}     

\newcommand*{\crev}[1]{\textcolor{markcrev}{#1}}
\newenvironment{crevedit}{\color{markcrev}}{}

\definecolor{colorA}{rgb}{1,0,0}
\definecolor{colorB}{rgb}{0,0.3,1}
\definecolor{colorC}{rgb}{0.9,0.8,0.2}
\definecolor{colorD}{rgb}{0,0.65,0}
\definecolor{lesslightgray}{rgb}{0.5,0.5,0.5}
\definecolor{light-gray}{gray}{0.95}

\let\tilde\widetilde
\let\hat\widehat

\newcommand{\calA}{\mathcal{A}}

\newcommand{\calD}{\mathcal{D}}

\newcommand{\calP}{\mathcal{P}}

\newcommand{\calV}{\mathcal{V}}

\newcommand{\argmin}{\mathop{\mathrm{argmin}}}

\def\R{\mathbb{R}}

\DeclareMathOperator*{\E}{{\mathbb{E}}}

\let\cite\citep 

\usepackage{amsthm}
\usepackage[many]{tcolorbox}
\usepackage{etoolbox}
\BeforeBeginEnvironment{proof}{\par\vspace{-1.0\baselineskip}}
\AfterEndEnvironment  {proof}{\par\vspace{-1.0\baselineskip}}

\newtheoremstyle{theoremstyle}
  {.5\baselineskip}
  {.5\baselineskip}
  {}
  {}
  {\bfseries}
  {.}
  {1em}
  {}

\theoremstyle{theoremstyle}
\usepackage{aliascnt}
\newtheorem{theorem}{Theorem}[section]
\newaliascnt{lemma}{theorem}
\newtheorem{lemma}[lemma]{Lemma}
\aliascntresetthe{lemma}
\newaliascnt{corollary}{theorem}
\newtheorem{corollary}[corollary]{Corollary}
\aliascntresetthe{corollary}
\newaliascnt{proposition}{theorem}
\newtheorem{proposition}[proposition]{Proposition}
\aliascntresetthe{proposition}
\newaliascnt{definition}{theorem}
\newtheorem{definition}[definition]{Definition}
\aliascntresetthe{definition}
\newaliascnt{assumption}{theorem}
\newtheorem{assumption}[assumption]{Assumption}
\aliascntresetthe{assumption}
\newaliascnt{remark}{theorem}
\newtheorem{remark}[remark]{Remark}
\aliascntresetthe{remark}
\newaliascnt{problem}{theorem}

\aliascntresetthe{problem}
\newaliascnt{property}{theorem}

\aliascntresetthe{property}

\tcolorboxenvironment{theorem}{
  breakable,
  colback=black!10,
  colframe=white,%
  width=\dimexpr\linewidth+10pt\relax,%  
  enlarge left by=-5pt,%                  
  enlarge right by=-5pt,%                 
  boxsep=0pt,%            
  boxrule=0pt,
  left=5pt,right=5pt,top=3pt,bottom=3pt,
  sharp corners,
  before skip=0.3\baselineskip,
  after skip=0.3\baselineskip,
  fonttitle=\bfseries,
  coltitle=black
}
\tcolorboxenvironment{remark}{
  blanker,
  breakable,
  before skip=.3\baselineskip,
  after  skip=.3\baselineskip
}

\tcolorboxenvironment{proposition}{
  breakable,
  colback=black!10,
  colframe=white,%
  width=\dimexpr\linewidth+10pt\relax,%  
  enlarge left by=-5pt,%                  
  enlarge right by=-5pt,%                 
  boxsep=0pt,%            
  boxrule=0pt,
  left=5pt,right=5pt,top=3pt,bottom=3pt,
  sharp corners,
  before skip=0.3\baselineskip,
  after skip=0.3\baselineskip,
  fonttitle=\bfseries,
  coltitle=black
}

\tcolorboxenvironment{lemma}{
  breakable,
  colback=black!10,
  colframe=white,%
  width=\dimexpr\linewidth+10pt\relax,%  
  enlarge left by=-5pt,%                  
  enlarge right by=-5pt,%                 
  boxsep=0pt,%            
  boxrule=0pt,
  left=5pt,right=5pt,top=3pt,bottom=3pt,
  sharp corners,
  before skip=0.3\baselineskip,
  after skip=0.3\baselineskip,
  fonttitle=\bfseries,
  coltitle=black
}

\tcolorboxenvironment{corollary}{
  breakable,
  colback=black!10,
  colframe=white,%
  width=\dimexpr\linewidth+10pt\relax,%  
  enlarge left by=-5pt,%                  
  enlarge right by=-5pt,%                 
  boxsep=0pt,%            
  boxrule=0pt,
  left=5pt,right=5pt,top=3pt,bottom=3pt,
  sharp corners,
  before skip=0.3\baselineskip,
  after skip=0.3\baselineskip,
  fonttitle=\bfseries,
  coltitle=black
}

\tcolorboxenvironment{definition}{
  breakable,
  colback=black!10,
  colframe=white,%
  width=\dimexpr\linewidth+10pt\relax,%  
  enlarge left by=-5pt,%                  
  enlarge right by=-5pt,%                 
  boxsep=0pt,%            
  boxrule=0pt,
  left=5pt,right=5pt,top=3pt,bottom=3pt,
  sharp corners,
  before skip=0.3\baselineskip,
  after skip=0.3\baselineskip,
  fonttitle=\bfseries,
  coltitle=black
}
\tcolorboxenvironment{assumption}{
  breakable,
  colback=black!10,
  colframe=white,%
  width=\dimexpr\linewidth+10pt\relax,%  
  enlarge left by=-5pt,%                  
  enlarge right by=-5pt,%                 
  boxsep=0pt,%            
  boxrule=0pt,
  left=5pt,right=5pt,top=3pt,bottom=3pt,
  sharp corners,
  before skip=0.3\baselineskip,
  after skip=0.3\baselineskip,
  fonttitle=\bfseries,
  coltitle=black
}

\crefname{theorem}{Theorem}{Theorems}
\crefname{proposition}{Proposition}{Propositions}
\crefname{lemma}{Lemma}{Lemmas}
\crefname{corollary}{Corollary}{Corollaries}
\crefname{definition}{Definition}{Definitions}
\crefname{assumption}{Assumption}{Assumptions}
\crefname{remark}{Remark}{Remarks}
\crefname{problem}{Problem}{Problems}
\crefname{property}{Property}{Properties}
\newaliascnt{hypothesis}{theorem}

\aliascntresetthe{hypothesis}
\tcolorboxenvironment{hypothesis}{
  breakable,
  colback=black!10,
  colframe=white,%
  width=\dimexpr\linewidth+10pt\relax,%  
  enlarge left by=-5pt,%                  
  enlarge right by=-5pt,%                 
  boxsep=0pt,%            
  boxrule=0pt,
  left=5pt,right=5pt,top=3pt,bottom=3pt,
  sharp corners,
  before skip=0.3\baselineskip,
  after skip=0.3\baselineskip,
  fonttitle=\bfseries,
  coltitle=black
}
\crefname{hypothesis}{Hypothesis}{Hypothesises}

\newaliascnt{fact}{theorem}

\aliascntresetthe{fact}
\tcolorboxenvironment{fact}{
  breakable,
  colback=black!10,
  colframe=white,%
  width=\dimexpr\linewidth+10pt\relax,%  
  enlarge left by=-5pt,%                  
  enlarge right by=-5pt,%                 
  boxsep=0pt,%            
  boxrule=0pt,
  left=5pt,right=5pt,top=3pt,bottom=3pt,
  sharp corners,
  before skip=0.3\baselineskip,
  after skip=0.3\baselineskip,
  fonttitle=\bfseries,
  coltitle=black
}
\crefname{fact}{Fact}{Facts}

\newaliascnt{example}{theorem}

\aliascntresetthe{example}
\tcolorboxenvironment{example}{
  breakable,
  colback=black!10,
  colframe=white,%
  width=\dimexpr\linewidth+10pt\relax,%  
  enlarge left by=-5pt,%                  
  enlarge right by=-5pt,%                 
  boxsep=0pt,%            
  boxrule=0pt,
  left=5pt,right=5pt,top=3pt,bottom=3pt,
  sharp corners,
  before skip=0.3\baselineskip,
  after skip=0.3\baselineskip,
  fonttitle=\bfseries,
  coltitle=black
}
\crefname{example}{Example}{Examples}

\newaliascnt{question}{theorem}

\aliascntresetthe{question}
\tcolorboxenvironment{question}{
  breakable,
  colback=black!10,
  colframe=white,%
  width=\dimexpr\linewidth+10pt\relax,%  
  enlarge left by=-5pt,%                  
  enlarge right by=-5pt,%                 
  boxsep=0pt,%            
  boxrule=0pt,
  left=5pt,right=5pt,top=3pt,bottom=3pt,
  sharp corners,
  before skip=0.3\baselineskip,
  after skip=0.3\baselineskip,
  fonttitle=\bfseries,
  coltitle=black
}

\crefname{question}{Question}{Questions}
\numberwithin{equation}{section}
\numberwithin{theorem}{section}

\usepackage{lipsum}

\newcommand*{\annot}[1]{\tag*{\footnotesize{\textcolor{black!50}{\big(#1\big)}}}}
\makeatletter
\let\annot@pending\@empty
\newcommand*{\annoteq}[1]{\gdef\annot@pending{{\let\annot@pending\@empty\footnotesize{\textcolor{black!50}{\big(#1\big)}}}\quad}}
\def\annot@tagform#1{\ifx\annot@pending\@empty\else\maketag@@@{\annot@pending}\global\let\annot@pending\@empty\fi\annot@orig@tagform{#1}}
\AtBeginDocument{\let\annot@orig@tagform\tagform@\let\tagform@\annot@tagform}
\makeatother
\newenvironment{wholeblock}{\tcbset{lines before break=100}\raggedbottom}{}

\makeatletter
\let\save@mathaccent\mathaccent
\newcommand*\if@single[3]{%
    \setbox0\hbox{${\mathaccent"0362{#1}}^H$}%
    \setbox2\hbox{${\mathaccent"0362{\kern0pt#1}}^H$}%
    \ifdim\ht0=\ht2 #3\else #2\fi
}
\newcommand*\rel@kern[1]{\kern#1\dimexpr\macc@kerna}
\newcommand*\widebar[1]{\@ifnextchar^{{\wide@bar{#1}{0}}}{\wide@bar{#1}{1}}}
\newcommand*\wide@bar[2]{\if@single{#1}{\wide@bar@{#1}{#2}{1}}{\wide@bar@{#1}{#2}{2}}}
\newcommand*\wide@bar@[3]{%
    \begingroup
    \def\mathaccent##1##2{%
        \let\mathaccent\save@mathaccent
        \if#32 \let\macc@nucleus\first@char \fi
        \setbox\z@\hbox{$\macc@style{\macc@nucleus}_{}$}%
        \setbox\tw@\hbox{$\macc@style{\macc@nucleus}{}_{}$}%
        \dimen@\wd\tw@
        \advance\dimen@-\wd\z@
        \divide\dimen@ 3
        \@tempdima\wd\tw@
        \advance\@tempdima-\scriptspace
        \divide\@tempdima 10
        \advance\dimen@-\@tempdima
        \ifdim\dimen@>\z@ \dimen@0pt\fi
        \rel@kern{0.6}\kern-\dimen@
        \if#31
        \overline{\rel@kern{-0.6}\kern\dimen@\macc@nucleus\rel@kern{0.4}\kern\dimen@}%
        \advance\dimen@0.4\dimexpr\macc@kerna
        \let\final@kern#2%
        \ifdim\dimen@<\z@ \let\final@kern1\fi
        \if\final@kern1 \kern-\dimen@\fi
        \else
        \overline{\rel@kern{-0.6}\kern\dimen@#1}%
        \fi
    }%
    \macc@depth\@ne
    \let\math@bgroup\@empty \let\math@egroup\macc@set@skewchar
    \mathsurround\z@ \frozen@everymath{\mathgroup\macc@group\relax}%
    \macc@set@skewchar\relax
    \let\mathaccentV\macc@nested@a
    \if#31
    \macc@nested@a\relax111{#1}%
    \else
    \def\gobble@till@marker##1\endmarker{}%
    \futurelet\first@char\gobble@till@marker#1\endmarker
    \ifcat\noexpand\first@char A\else
    \def\first@char{}%
    \fi
    \macc@nested@a\relax111{\first@char}%
    \fi
    \endgroup
    }
\makeatother
\let\bar\widebar

\let\author\neuripsauthor
\let\maketitle\neuripsmaketitle
\let\And\neuripsAnd
\let\AND\neuripsAND
\robustify\bar

\usepackage{grffile}
\usepackage{epsfig}
\usepackage{epstopdf}
\usepackage{subcaption}
\usepackage{verbatim}
\usepackage{lineno}
\usepackage{pgfplots}
\usetikzlibrary{positioning, shapes.geometric, calc, arrows.meta}
\pgfplotsset{compat=1.18}

\setlist[itemize]{
  leftmargin=1em,
  topsep=\dimexpr 6pt-1em\relax plus 1pt minus 1pt,
  itemsep=0pt plus 2pt,
  parsep=0pt plus 1pt,
  partopsep=0pt}
\setlist[enumerate]{
  leftmargin=1.4em,
  topsep=\dimexpr 6pt-1em\relax plus 1pt minus 1pt,
  itemsep=0pt plus 2pt,
  parsep=0pt plus 1pt,
  partopsep=0pt}

\titlespacing*{\section}{0pt}{0pt}{0pt}
\titlespacing*{\subsection}{0pt}{0pt}{0pt}
\titlespacing*{\subsubsection}{0pt}{0pt}{0pt}
\titlespacing{\paragraph}{0pt}{0.1ex}{0.3em}

\title{On JEPA Isotropy}

\author{
\textbf{
Thomas Y.L. Lin$^{1}$
\quad
Han Liu$^{2,3}$
\quad
Jerry Yao-Chieh Hu$^{2,4}$
}
\\[1em]
\begin{minipage}{0.95\textwidth}
\raggedright
\small
$^{1\;}$Department of Physics, University of Washington, Seattle
\\
$^{2\;}$Center for Foundation Models and Generative AI \& \\
 \hphantom{$^\ddag$} Department of Computer Science,
Northwestern University
\\
$^{3\;}$Department of Statistics and Data Science,
Northwestern University
\\
$^{4\;}$Department of Computer Science, College of Connected Computing,
Vanderbilt University
\vspace{1em}
\end{minipage}
\\
\footnotesize
\texttt{
\href{mailto:thermaus@uw.edu}{thermaus@uw.edu},
\href{mailto:hanliu@northwestern.edu}{hanliu@northwestern.edu},
\href{mailto:jhu@u.northwestern.edu}{jhu@u.northwestern.edu}
}
\vspace{-1.5em}
}

\begin{document}
\setlength{\abovedisplayskip}{2pt}
\setlength{\abovedisplayshortskip}{2pt}
\setlength{\belowdisplayskip}{2pt}
\setlength{\belowdisplayshortskip}{2pt}

\maketitle

\begingroup
\setlength{\parskip}{1pt}
\begin{abstract}

\frenchspacing\looseness=-1
We study the empirical risk minimization (ERM) of linear \underline{J}oint-\underline{E}mbedding \underline{P}redictive \underline{A}rchitecture (JEPA) and \grev{identify} its key conditions for optimality.
By casting the embedding bottleneck as a rank constraint, we formulate JEPA as a reduced-rank regression problem
\red{and study ERM via standard oracle inequality.}
\green{We show that JEPA's \red{oracle} risk decreases as \grev{its encoder retains more features} until it saturates at the bottleneck.}
\green{\grev{Complementarily}, JEPA's excess risk is governed by the \grev{spectrum} of \grev{its predictions}.}
\blue{\grev{JEPA thus} reaches optimality at a flat \grev{prediction} spectrum \grev{without requiring an isotropic embedding.}
\grev{We term these conditions} \emph{predictive isotropy} \grev{and \emph{encoder isotropy}, respectively}.}
\green{We \grev{establish} that \grev{the former}, enforced by a regularizer,} subsumes canonical JEPA designs \grev{based on the latter}.
\grev{Experiments} corroborate our theory\grev{, and} 
our regularizer lowers the test risk and generalization gap \grev{of} the existing paradigm.

\end{abstract}
\endgroup

\section{Introduction}
\label{sec:intro}

We study the empirical risk minimization (ERM) of Joint-Embedding Predictive Architecture (JEPA)~\citep{lecun2022path,assran2023self} and establish its conditions for optimality. 
JEPA jointly trains a context encoder and a predictor to predict the target embedding.
It has become a prominent self-supervised learning paradigm~\citep{assran2023self,bardes2023v,bardes2023mc,balestriero2025lejepa}.
A key recipe in JEPA is to enforce isotropy on the encoder's marginal embedding, either through architectures~\citep{assran2023self,bardes2023v,bardes2023mc} or through distributional regularizations~\citep{bardes2021vicreg,balestriero2025lejepa}.
Prior work justifies this recipe by appealing to typical self-supervised methods~\citep{grill2020bootstrap,caron2021emerging,chen2020simple}, by showing it prevents representational~\citep{jing2021understanding,tian2021understanding} and early-training~\citep{ennadir2026understanding} collapse, or by scoping to specific objectives~\citep{balestriero2025lejepa,balestriero2025gaussian}.
More fundamentally, these recipes regularize only the encoder and ignore the predictor, the defining component of JEPA beyond plain Joint-Embedding Architectures (JEAs).

As a result, it remains unclear what JEPA loss is optimizing.
This work targets these gaps through a finite-sample ERM analysis.
Specifically, we answer:
\begin{enumerate}[leftmargin=2.5em,itemsep=0.1em,topsep=0.25em]
\item [(Q1)] 
\blue{How does \grev{the embedding dimension shape feature learning and risk reduction in JEPA}?}

\item [(Q2)] 
\green{What condition allows \emph{joint} learning of JEPA's encoder and predictor to reach optimality?}
\item [(Q3)]
\blue{Why do encoder-isotropy recipes work in practice, and what unifies them?}
\end{enumerate}

Casting the embedding bottleneck as a rank constraint, we formulate JEPA as reduced-rank regression~\citep{anderson1951estimating,izenman1975reduced} and \red{study its population risk via standard oracle inequality} (\cref{thm:unified_risk_decomposition}).
\blue{When JEPA predicts $K$ targets from one context~\citep{assran2023self,bardes2023v} through a $d$-dimensional embedding, its ERM $\widehat B_d$ satisfies,
\begin{align*}
    \mathcal R_K(\widehat B_d) \le \underbrace{\mathcal R_K^\star(d)}_{\text{oracle risk}} + \underbrace{\mathcal E_K(d)}_{\text{excess risk}},
\end{align*}
where $\mathcal E_K(d)$ shrinks with the sample size and depends on the JEPA prediction through the spectrum of its covariance.}
We answer (Q1) by showing that \blue{$\mathcal R_K^\star(\grev{r})$ decreases as JEPA learns more features until \grev{$r$ reaches} the embedding \grev{dimension $d$}} (\cref{prop:rank_growth,prop:capacity_lower_bound} \grev{and \cref{cor:feature_gain}}).
\blue{Even after saturation, heterogeneous targets keep shrinking $\mathcal E_K(d)$ \grev{as they balance the spectrum}} (\cref{rem:sample_complexity,rem:second_saturation}).
We answer (Q2) by showing that \blue{$\mathcal E_K(d)$} \red{reaches optimality} \green{when the JEPA prediction is isotropic, a condition termed \emph{predictive isotropy}} (\cref{lem:predictive_isotropy,thm:predictive_isotropy_opt}).
\blue{This condition improves $\mathcal E_K(d)$ without raising $\mathcal R_K^\star(d)$, so it complements the gains from learning more features.}

\looseness=-1
\red{We answer (Q3) by showing \crev{how predictive isotropy induces} encoder isotropy~\citep{ermolov2021whitening,bardes2021vicreg,balestriero2025gaussian,balestriero2025lejepa} \crev{and when the converse holds}.}
\blue{We introduce a unified view of JEPA isotropy as a gauge equivalence class.}
\blue{Specifically, JEPA's risk depends on the encoder $f$ and predictor $g$ only through their composition $g\circ f$.
Observe that, for any invertible transformation $G$ on the encoder $f$,
the predictor $g$ can absorb it by
\begin{align*}
    (g\circ G^{-1})\circ (G\circ f) = g\circ f.
\end{align*}
We call such a $G$ a \textit{gauge},}
\blue{and show every gauge preserves predictive isotropy and its optimal excess risk.}
Whitening, VICReg, Gaussian-embedding, and LeJEPA~\citep{ermolov2021whitening,bardes2021vicreg,balestriero2025gaussian,balestriero2025lejepa} each 
select a gauge toward a specific marginal embedding 
(\cref{thm:subsumes_cov_isotropy,thm:subsumes_gaussian_isotropy}), \red{so predictive isotropy unifies them}.

Building on this unification, we derive a maximum-entropy regularizer for predictive isotropy that \blue{acts on JEPA predictions rather than the embedding}.
Empirically, it improves both test risk and train-test gap over encoder isotropy on \red{MNIST and CIFAR images}.
\blue{Under weight decay, predictive isotropy makes the embedding isotropic (\cref{prop:weight_decay_isotropy}), so the regularizer also drives it closer to an isotropic Gaussian.}
Synthetic experiments further validate the intermediate claims of our analysis.

\paragraph{Contribution.}
Our contributions include:
\begin{itemize}[leftmargin=1em]
\item \textbf{ERM Theory of JEPA.}
We recast JEPA as reduced-rank regression and \red{derive a finite-sample guarantee on its excess risk (\cref{thm:unified_risk_decomposition}). 
\grev{With} heterogeneous targets\grev{, JEPA} first \grev{lowers its} \red{oracle} risk by \grev{learning more} features and then \grev{lowers its excess risk by balancing the spectrum} once the features saturate the embedding (\cref{prop:rank_growth,rem:second_saturation}).}

\item \textbf{Identifying the Optimality Condition.}
We show that\red{, at fixed oracle risk,} the excess risk \red{reaches optimality} when \red{the JEPA predictions are isotropic \grev{on} their range} \grev{(\cref{thm:predictive_isotropy_opt,thm:iso_expected_risk})}.
\red{\grev{Predictive} isotropy \blue{constrains the encoder and predictor jointly} rather than the encoder alone}.

\item \textbf{Justification and Unification of Encoder Isotropy.}
We give a unified risk-based explanation for empirically successful encoder-isotropy recipes, including Whitening, VICReg, Gaussian-embedding, and LeJEPA.
Under predictive isotropy, these methods arise as gauge choices in the encoder-predictor factorization
(\cref{thm:subsumes_cov_isotropy,thm:subsumes_gaussian_isotropy} \green{and \cref{prop:weight_decay_isotropy}}).

\item \textbf{Regularization Toward the Strongest Guarantee.}
We translate \red{predictive isotropy} into a practical regularizer~\eqref{eq:predictive_isotropy_regularizer}.
Empirically, it reduces test risk and train-test gap, while inducing \red{an encoder embedding closer to an isotropic Gaussian} as a natural byproduct rather than a constraint.

\end{itemize}

\paragraph{Roadmap.}
\cref{sec:background} introduces preliminaries.
\cref{sec:method} develops the reduced-rank regression formulation and \green{the oracle inequality}.
\cref{sec:predictive_isotropy} establishes that predictive isotropy \red{optimizes the excess risk} and shows it subsumes existing encoder-isotropy designs.
\cref{sec:experiments} reports numerical validations.
\cref{sec:concluding_remarks} concludes.
\cref{sec:conclusion,app:proofs,app:experimental-details} contain extended discussion and related work, full proofs, and experimental details, respectively.

\section{Preliminaries}
\label{sec:background}

In this section, we introduce the notation and background needed for our analysis.

Let $ z \in \mathbb{R}^D$ denote a data sample drawn from a distribution $\calP$ on $\mathbb{R}^D$.
A \emph{mask} is an index set $m \subseteq [D]$ selecting a subset of coordinates.
A \emph{mask distribution} $\calD$ is a probability distribution over tuples $(m_c,m_{t,1},\dots,m_{t,K})$ specifying one \emph{context block}
and $K \ge 1$ \emph{target blocks}.\footnote{
We call a mask a \emph{block mask} when it selects a contiguous index set. The target blocks need not be disjoint.}
For a sampled tuple, write
$ z_{\mathrm{ctx}} \coloneqq  z_{m_c} \in \mathbb{R}^{D_x}$ and $ z_{\mathrm{tgt}}^{(k)} \coloneqq  z_{m_{t,k}} \in \mathbb{R}^{D_y^{(k)}}$
for the corresponding context and target subvectors.
JEPA jointly trains an encoder and a predictor to predict the embedding of each target block from the embedding of the context block.

\paragraph{Architecture.}
JEPA consists of three components:
\begin{enumerate}[label=(\roman*), wide=0pt, labelsep=0.3em, leftmargin=1.5em]
    \item A \emph{context encoder} $f_{\theta}: \mathbb{R}^{D_x} \to \mathbb{R}^{d}$ mapping the context block to an embedding ${x} = f_{\theta}({z}_{\mathrm{ctx}})$;
    \item A \emph{target encoder} (\emph{teacher}) $f_{\bar{\theta}}: \mathbb{R}^{D_y^{(k)}} \!\to\! \mathbb{R}^{d}$ mapping each target to an embedding ${y}^{(k)} \!=\! f_{\bar{\theta}}({z}_{\mathrm{tgt}}^{(k)})$;
    \item A \emph{predictor} $g_W : \mathbb{R}^d \times \mathcal Z \to \mathbb{R}^d$
    that predicts the $k$-th target embedding $ y^{(k)}$ from the context
    embedding $ x$ and target-side metadata $q_k \in \mathcal Z$, i.e.,
    $\hat{ y}^{(k)} = g_W( x, q_k)$.
\end{enumerate}

Throughout this work, we assume a frozen teacher and a linear end-to-end map.
\begin{assumption}[Frozen Teacher]
\leavevmode\label{assumption:frozen_teacher}%
The target encoder $f_{\bar\theta}$ is fixed during training of the context encoder $f_{\theta}$ and predictor $g_{W}$.
\end{assumption}
\begin{assumption}[End-to-end linearity]
\leavevmode\label{assumption:e2e_linear}%
The end-to-end map $g_W \circ f_\theta : \mathbb{R}^{D_x} \to \mathbb{R}^{Kd}$ is linear.
\end{assumption}
For explicit matrix-level analysis (\crefrange{sec:jepa_rrr}{sec:two_stage_risk_reduction}), we consider a specialized linearity assumption.
\begin{assumption}[Linear factorization]
\leavevmode\label{assumption:linear}%
The context encoder is linear, and for each target block $k \in [K]$ with fixed metadata $q_k$, the predictor is linear in the context embedding:
\begin{align*}
    f_{\theta}(z_{\mathrm{ctx}}) = A z_{\mathrm{ctx}}, \quad g_W(x, q_k) = W_k x, \qquad A \in \mathbb{R}^{d \times D_x}, \quad W_k \in \mathbb{R}^{d \times d}.
\end{align*}
\end{assumption}

Note \cref{assumption:linear} implies \cref{assumption:e2e_linear} and serves as the working factorization.
\Cref{sec:predictive_isotropy} relaxes it to nonlinear factorizations within the same end-to-end linear map (\cref{lem:gauge_invariance}).

We freeze the teacher to turn JEPA into regression onto fixed targets.
\citet{li2025rethinking} find that frozen-teacher training matches or beats EMA-based JEPA at equal compute.
With linearity, we obtain a closed-form solution for this regression, as in standard analyses of self-supervised learning~\citep{tian2021understanding,jing2021understanding}.

Under \cref{assumption:linear}, stacking the target embeddings,
\begin{align}
     Y &\coloneqq
    \begin{bmatrix}
        ( y^{(1)})^\top &
        \cdots &
        ( y^{(K)})^\top
    \end{bmatrix}^{\!\top}
    \in \mathbb{R}^{Kd}, 
    \label{eq:stacked_targets}
    \\
    \hat{ Y} &=
    \begin{bmatrix}
        \hat{ y}^{(1)} \\
        \vdots \\
        \hat{ y}^{(K)}
    \end{bmatrix}
    =
    W  x,
    \qquad
    W \coloneqq
    \begin{bmatrix}
        W_1 \\
        \vdots \\
        W_K
    \end{bmatrix}
    \in \mathbb{R}^{Kd \times d}. 
    \label{eq:stacked_predictor}
\end{align}
Let {$Z\coloneqq z_{\mathrm{ctx}}$} and regard the \green{end-to-end map} from the context block to the stacked target embedding as {$B\coloneqq WA\in\mathbb R^{Kd\times D_x}$}.
\grev{The $d$-dimensional embedding limits the rank of $B$ to at most $d$, and every $B$ with $\rank(B)\le d$ admits a factorization $B=WA$ with $A\in\mathbb R^{d\times D_x}$ and $W\in\mathbb R^{Kd\times d}$.}
Thus, for the linear frozen-teacher analysis, optimizing over encoder-predictor pairs $(W,A)$ is equivalent to optimizing over rank-constrained maps $B$.

Unless otherwise stated, all expectations are taken over $ z \sim \calP$ and $(m_c,m_{t,1},\dots,m_{t,K}) \sim \calD$.

\begin{definition}[JEPA's population risk]
\leavevmode\label{def:jepa_objective}%
JEPA's population risk is
\begin{align}
    {\mathcal R_K(B)
    \coloneqq
    \frac{1}{K}\red{\mathbb E_{Z,Y}}\bigl[\|Y-BZ\|^2\bigr],}\quad \green{B\in\R^{Kd\times D_x}},
    \label{eq:raw_context_loss}
\end{align}
{and we write $\mathcal R_K(W,A)=\mathcal R_K(WA)$ for the risk of an encoder-predictor pair.}
\end{definition}

The composition $WA$ acts on the context {$Z$} only through its row space, a low-dimensional subspace of $\R^{D_x}$ that captures the directions JEPA effectively operates on. 

\begin{definition}[Predictive subspace]
\leavevmode\label{def:predictive_subspace}%
${\calV}$ is a \emph{predictive subspace} if ${\calV} = \operatorname{row}(WA)$ for some $WA$.
\end{definition}

Denote the second moments
{$\Sigma_{ZZ} := \mathbb{E}[ZZ^\top] \in \mathbb{R}^{D_x \times D_x}$,}
{$\Sigma_{Y^{(k)}Z} := \mathbb{E}[y^{(k)} Z^\top] \in \mathbb{R}^{d \times D_x}$ for $k \in [K]$,}
{and their stack}
{$\Sigma_{YZ} := \mathbb{E}[Y Z^\top] = [\Sigma_{Y^{(1)}Z}^\top, \dots, \Sigma_{Y^{(K)}Z}^\top]^\top \in \mathbb{R}^{Kd \times D_x}$.}
Assume {$\Sigma_{ZZ} \succ 0$}\blue{, and for $n$ i.i.d.\ samples $(Z_i,Y_i)$ write $\widehat\Sigma_{ZZ}\coloneqq\frac1n\sum_iZ_iZ_i^\top$ and $\widehat\Sigma_{YZ}\coloneqq\frac1n\sum_iY_iZ_i^\top$}.

\section{Main Theory}
\label{sec:method}
\AddToHook{env/proof/before}[mainproofspace]{\par\vspace{3.25pt}}
\begingroup
\setlength{\parskip}{5.5pt minus 1pt}

\Cref{sec:jepa_rrr,sec:multi_target,sec:capacity_limit} show how target structure and the embedding bottleneck \grev{shape} the \green{\red{oracle} risk}\grev{.}
\grev{\Cref{sec:post_saturation_eigen}} \green{shows how} \red{\grev{balancing the spectrum}} \green{\grev{improves} the \grev{excess-risk guarantee}} beyond saturation\grev{.}
\grev{\Cref{sec:two_stage_risk_reduction}} \red{combines both \grev{in} a finite-sample oracle inequality} \green{(\cref{thm:unified_risk_decomposition})}.

\subsection{JEPA as Reduced-Rank Regression}
\label{sec:jepa_rrr}

We show that, under frozen teacher and linearity (\cref{assumption:frozen_teacher,assumption:linear}), JEPA reduces to a \underline{R}educed-\underline{R}ank \underline{R}egression (RRR) problem.
For $r \le d$, consider the rank-constrained JEPA.
\blue{Its ERM objective minimizes $\widehat{\mathcal R}_K(B)\coloneqq(nK)^{-1}\sum_{i=1}^n\|Y_i-BZ_i\|^2$, with minimizers}
\begin{align}
    {B}_r^\star
    \in
    \argmin_{\rank(B)\le r}
    \mathcal R_K({B}),
    \quad
    \blue{\widehat B_r\in\argmin_{\rank(B)\le r}\widehat{\mathcal R}_K(B),}
    \label{eq:jepa_rrr_problem}
\end{align}
where $\mathcal R_K({B})$ is the JEPA risk in~\eqref{eq:raw_context_loss}.
Recall $\Sigma_{ZZ}, \Sigma_{YZ}$ from \cref{sec:background} and define
\begin{align}
{
    \underbrace{B_{\mathrm{OLS}}^{\mathrm{raw}} \coloneqq \Sigma_{YZ}\Sigma_{ZZ}^{-1}}_{\text{unconstrained OLS map}},
    \qquad
    \underbrace{T_K \coloneqq B_{\mathrm{OLS}}^{\mathrm{raw}}\Sigma_{ZZ}^{1/2} = \Sigma_{YZ}\Sigma_{ZZ}^{-1/2}}_{\text{\red{whitened OLS solution}}}.
}
\label{eq:raw_context_rrr_objects}
\end{align}
\begin{proposition}[JEPA as reduced-rank regression]
\leavevmode\label{prop:jepa_rrr}%
Under \blue{$\Sigma_{ZZ},\widehat\Sigma_{ZZ}\succ0$}, \cref{assumption:frozen_teacher,assumption:linear}, the optimization \eqref{eq:jepa_rrr_problem} is reduced-rank regression (\cref{def:rrr_problem}) with {$p=D_x$, $q=Kd$, covariate $Z \in \R^{D_x}$}, and response $ Y \in \R^{Kd}$.
\blue{Consequently, \cref{lem:rrr_solution} gives the closed forms}
\begin{align}
    \blue{B_r^\star=[T_K]_r\,\Sigma_{ZZ}^{-1/2},
    \qquad
    \widehat B_r=[\widehat\Sigma_{YZ}\widehat\Sigma_{ZZ}^{-1/2}]_r\,\widehat\Sigma_{ZZ}^{-1/2},}
\label{eq:raw_context_rrr_solution}
\end{align}
\blue{where $[\cdot]_r$ truncates the SVD of a matrix to its $r$ largest singular values.}
\end{proposition}

\green{The singular values of $T_K$ rank whitened context directions by how much of the targets they predict, and the rank-$r$ solution uses only the $r$ most predictive ones.}
Below we study when increasing the number of target blocks can enlarge the predictive structure accessible from the context.

\ifdefined\tcbset\begingroup\setlength{\parskip}{3.5pt minus 1.5pt}\fi
\subsection{Multi-Target Masking and Rank Growth}
\label{sec:multi_target}
Here we characterize JEPA's rank growth.
The predictor in \eqref{eq:jepa_rrr_problem} is subject to two rank bottlenecks: the explicit constraint {$r\le d$} and an intrinsic rank fixed by data.
\cref{lem:rank_Br} makes the latter precise.

\begin{lemma}[Rank of the JEPA solution]
\leavevmode\label{lem:rank_Br}%
Let {$B_r^\star$} be the solution to \cref{prop:jepa_rrr}. 
Then
\begin{align}
    {\rank(B_r^\star)}
    =
    {\min\{r,\,\rank(T_K)\}.}
    \label{eq:rank_Br_star}
\end{align}
\end{lemma}
\begin{proof}
See \cref{pf:lem_3.3_rank} for a detailed proof.
\end{proof}

\red{By \cref{lem:rank_Br}, the targets affect the rank of the JEPA solution through $\rank(T_K)$.}
\red{By \eqref{eq:raw_context_rrr_objects}, each target block $k\in[K]$ has its own whitened OLS solution $M_k\coloneqq\Sigma_{Y^{(k)}Z}\Sigma_{ZZ}^{-1/2}$, and $T_K$ stacks them. Adding a block adds rows to $T_K$, so $\rank(T_K)$ can only grow.}

We define a predictive rank (\cref{def:predictive_rank,prop:rank_growth,cor:saturation}), which measures \emph{how large} the predictable subspace is, and a heterogeneity level (\cref{def:heterogeneity,prop:heterogeneity_identifiability}), which measures \emph{how well} it can be recovered from samples.
\begin{definition}[Predictive rank]
\leavevmode\label{def:predictive_rank}%
For a given $K$, the \emph{predictive rank} is
    {$r_{\mathrm{pop}}(K) \coloneqq \rank(T_K)$}.
\end{definition}

As $T_K \in \mathbb{R}^{Kd \times D_x}$, the predictive rank obeys $r_{\mathrm{pop}}(K) \le \min\{Kd, D_x\}$. 
Intuitively, {$r_{\mathrm{pop}}(K)$} is the predictive subspace dimension before the architectural truncation.
We study how it depends on $K$.
\begin{proposition}[Rank growth]
\leavevmode\label{prop:rank_growth}%
For every $K \ge 1$,
\begin{enumerate}
\item\label{prop:rank_growth:monotone} \textbf{Monotonicity.}
        {$r_{\mathrm{pop}}(K+1) \ge r_{\mathrm{pop}}(K)$}.
\item\label{prop:rank_growth:strict} \textbf{Strict Growth under Complementarity.}
    {$r_{\mathrm{pop}}(K+1) > r_{\mathrm{pop}}(K)$ {iff} $\ker(\red{T_K}) \not\subseteq \ker(M_{K+1})$.}
\end{enumerate}
\end{proposition}
\begin{proof}
    See \cref{pf:thm_3.5_rank} for a detailed proof.
\end{proof}

\begin{corollary}[Saturation]
\leavevmode\label{cor:saturation}%
There exists $K^\star$ with {$r_{\mathrm{pop}}(K)=r_{\mathrm{pop}}(K^\star) \le D_x$} for all $K \ge K^\star$.
\end{corollary}
\red{Besides the predictive rank, it is useful to track how far $T_K$ is from losing rank. To this end, define the predictive Gram matrix}
\begin{align}
    {H_K} \coloneqq {T_K^\top T_K}
    ={
    \sum_{k=1}^K
    M_k^\top M_k
    \in \mathbb R^{D_x \times D_x}.}
    \label{eq:predictor_side_gram}
\end{align}
\blue{Throughout, $\lambda_i(\cdot)$, $\sigma_i(\cdot)$ and $\|\cdot\|_\mathrm{op}$ denote the $i$-th largest eigenvalue, the $i$-th largest singular value and the operator norm.}
\begin{definition}[Heterogeneity level]
\leavevmode\label{def:heterogeneity}%
The heterogeneity level $\lambda_{\mathrm{het}}$ is the smallest nonzero eigenvalue of {$H_K$}, i.e., $\lambda_{\mathrm{het}} \coloneqq {\lambda_{r_{\mathrm{pop}}(K)}(H_K)}$.
\end{definition}
Since {$H_K = T_K^\top T_K$} \red{shares the rank as $T_K$}, $\sqrt{\lambda_{\mathrm{het}}}$ is the smallest nonzero singular value of {$T_K$}:
\begin{align}
    {\sigma_{r_{\mathrm{pop}}(K)}(T_K)} = \sqrt{\lambda_{\mathrm{het}}}.
    \label{eq:sv_floor}
\end{align}

\begin{remark}[Heterogeneity as complementarity]
\leavevmode\label{rem:heterogeneity_interpretation}%
The rank strictly increases at step $K+1$ if and only if the new block's \red{whitened OLS solution} $M_{K+1}$ acts nontrivially on \red{$\ker(T_K)$}, i.e., contributes a predictive direction outside the span accumulated from the first $K$ blocks. 
Heterogeneity is therefore complementarity among the blockwise operators rather than their number.
\end{remark}

The next proposition shows that $\lambda_{\mathrm{het}}$ improves how well the predictive subspace of {$T_K$} is identified.

\begin{proposition}[Heterogeneity controls predictive-subspace identifiability]
\leavevmode\label{prop:heterogeneity_identifiability}%
Assume the family {$\{M_k\}_{k=1}^K$} has heterogeneity level
$\lambda_{\mathrm{het}} > 0$ (\cref{def:heterogeneity}). Let $\widehat T_K$ be \red{any estimator of $T_K$} and let
{$\calV_{K,r_{\mathrm{pop}}}, \widehat{\calV}_{K,r_{\mathrm{pop}}}$} denote the top-{$r_{\mathrm{pop}}(K)$} right singular
subspaces of {$T_K$ and $\widehat T_K$,} respectively.
If the estimation error satisfies $\|\widehat T_K-T_K\|_{\mathrm{op}}\le\eta<\sqrt{\lambda_{\mathrm{het}}}$, then
\begin{align*}
    {\|\sin\Theta(\calV_{K,r_{\mathrm{pop}}}, \widehat{\calV}_{K,r_{\mathrm{pop}}})\|_{\mathrm{op}}}
    {\le
    \frac{\eta}
    {\sqrt{\lambda_{\mathrm{het}}}-\eta}.}
\end{align*}
\end{proposition}
\ifdefined\tcbset\par\endgroup\fi
\begin{proof}
    See \cref{pf:prop_3.8_het} for a detailed proof.
\end{proof}

Thus stronger heterogeneity tightens the
$\sin\Theta$ bound at a fixed $\eta$. 
{The envelope $\eta$ is realized with probability at least $1-\delta$ by standard sub-Gaussian concentration (\cref{cor:whitened_envelope}).}

\subsection{Capacity Limits of the Embedding Bottleneck}
\label{sec:capacity_limit}

Because JEPA predicts through a $d$-dimensional embedding $x = A z_{\mathrm{ctx}}$, its end-to-end map $WA$ has rank at most $d$ and thus incurs an irreducible approximation error when $r_{\mathrm{pop}}(K)>d$.

\begin{proposition}[Capacity decomposition from the embedding bottleneck]
\leavevmode\label{prop:capacity_lower_bound}%
For {any $r\le d$},
\begin{align}
    {\inf_{\rank(B)\le r}}
    \mathbb{E}\left[\|Y - {B} Z\|^2\right]
    =
    \mathbb{E}\left[\|Y - {B^{\mathrm{raw}}_{\mathrm{OLS}}} Z\|^2\right]
    +
    \sum_{j>r} \sigma_j(T_K)^2.
    \label{eq:capacity_lower_bound}
\end{align}
\end{proposition}
\begin{proof}
See \cref{pf:prop_3.9_cap} for a detailed proof.
\end{proof}

By the Eckart--Young theorem~\citep{eckart1936approximation}, the best rank-$d$ approximation of $T_K$ drops exactly its singular values beyond the $d$-th, so the irreducible approximation error is the tail $\sum_{j>d}\sigma_j(T_K)^2$.

\begin{corollary}[Risk reduction per feature]
\leavevmode\label{cor:feature_gain}%
\grev{Fix the $K$ targets and let $S\subseteq\mathbb R^{D_x}$ be a subspace of dimension ${r<\min\{d,r_{\mathrm{pop}}(K)\}}$.
Let $B_S$ be the optimal predictor from the projection of the whitened context $\Sigma_{ZZ}^{-1/2}Z$ onto $S$.
For a unit direction $v\in\operatorname{row}(T_K)$ orthogonal to $S$, let $S'$ be the span of $S$ and $v$.
The risk reduction from adding $v$ and the corresponding oracle risk reduction are, respectively,}\looseness=-1\relax
\[
\grev{\mathcal R_K(B_S)-\mathcal R_K(B_{S'})
=\frac{v^\top H_Kv}{K}\ge\frac{\lambda_{\mathrm{het}}}{K}>0,
\qquad
\mathcal R_K^\star(r)-\mathcal R_K^\star(r+1)
=\frac{\sigma_{r+1}(T_K)^2}{K}.}
\]
\end{corollary}
\begin{proof}
\grev{See \cref{pf:prop_3.9_cap} for a detailed proof.}
\end{proof}
\grev{Together, \Cref{prop:heterogeneity_identifiability} and \Cref{cor:feature_gain} show that stronger heterogeneity makes the predictive subspace easier to identify and guarantees a larger reduction in oracle risk per feature at fixed $K$.}

\subsection{Post-Saturation Gains via Eigenvalue Balancing}
\label{sec:post_saturation_eigen}

\red{\grev{When the predictive rank} $r_{\mathrm{pop}}(K)$ \grev{saturates at} $d$, the tail in~\eqref{eq:capacity_lower_bound} vanishes and extra targets no longer enlarge the predictive subspace. We show that they can still lower the excess risk by making it more robust to noise.}
The excess risk compares the rank-$r$ ERM $\widehat B_r$ with the oracle $B_r^\star=[T_K]_r\Sigma_{ZZ}^{-1/2}$ of \cref{prop:jepa_rrr}, whose risk $\mathcal R_K^\star(r)\coloneqq\mathcal R_K(B_r^\star)$ is the rank-$r$ oracle risk.
Because $B_r^\star$ truncates $T_K$, the excess risk depends on how well the ERM estimates $T_K$.
\red{From $n$ samples, the ERM truncates the SVD of its estimate $\widehat T_K\widehat F^{1/2}$ (\cref{lem:erm_sample_whitening}), where $\widehat T_K\coloneqq\widehat\Sigma_{YZ}\Sigma_{ZZ}^{-1/2}$ and $\widehat F\coloneqq\Sigma_{ZZ}^{1/2}\widehat\Sigma_{ZZ}^{-1}\Sigma_{ZZ}^{1/2}$.
We bound the noise in both factors by the events}
\begin{align}
\label{eq:relative_perturbation_event}
E_T(K;\rho_n)\coloneqq\bigl\{\|\widehat T_K-T_K\|_{\mathrm{op}}\le\rho_n(\delta)\|T_K\|_{\mathrm{op}}\bigr\},
\qquad
E_\Sigma(\varepsilon_n)\coloneqq\bigl\{\|\widehat F-I\|_{\mathrm{op}}\le\varepsilon_n(\delta)\bigr\},
\end{align}
\red{where $\rho_n(\delta)$ bounds the relative estimation error and $\varepsilon_n(\delta)$ bounds the whitening error of $\widehat\Sigma_{ZZ}$ (\crev{\cref{cor:effective_noise}}).
Suppose both hold with probability at least $1-\delta$.}

\begin{lemma}[Excess risk of the learned predictor]
\leavevmode\label{lem:lipschitz_excess_risk}%
For a fixed target count $K$ and rank $r\le d$, let $\calV_{K,r}$, $\widehat{\calV}_{K,r}$ be the top-$r$ right singular subspaces of $T_K$, $\widehat T_K\widehat F^{1/2}$. Then \blue{the rank-$r$ ERM $\widehat B_r$ satisfies, if $\widehat\rho\coloneqq\|\widehat T_K-T_K\|_{\mathrm{op}}/\|T_K\|_{\mathrm{op}}\le1$ and $\widehat\varepsilon\coloneqq\|\widehat F-I\|_{\mathrm{op}}\le\frac12$,}
\begin{align*}
    \blue{\mathcal R_K(\widehat B_r)-\mathcal R_K^\star(r)\le
L\bigl(\underbrace{(\widehat\rho+4\widehat\varepsilon)^2}_{\text{coefficient-estimation error}}+\underbrace{(\|\sin\Theta(\calV_{K,r},\widehat{\calV}_{K,r})\|_{\mathrm{op}}+\widehat\varepsilon)^2}_{\text{subspace-selection error}}\bigr)\grev{,}}
\end{align*}
\grev{where} \red{\grev{$L\coloneqq r\,\sigma_1(T_K)^2/K=r\,\lambda_1(H_K)/K$.}}
\end{lemma}
\begin{proof}
See \cref{pf:lipschitz_excess_risk} for a detailed proof.
\end{proof}
On both events in~\eqref{eq:relative_perturbation_event}, $\widehat\rho\le\rho_n(\delta)$ and $\widehat\varepsilon\le\varepsilon_n(\delta)$, so the coefficient-estimation error is at most $\bar\rho_n(\delta)^2$, where $\bar\rho_n(\delta)\coloneqq\rho_n(\delta)+4\varepsilon_n(\delta)$ is the effective noise level.
\red{\grev{With $\bar\rho_n(\delta)$ fixed, \Cref{prop:post_saturation_risk} bounds the excess risk from both sources of error in \Cref{lem:lipschitz_excess_risk}.}
\grev{It shows that extra targets improve the excess-risk guarantee after saturation when they balance the spectrum of $H_K$ (\Cref{rem:second_saturation}).}}
\begin{proposition}[Post-saturation risk decomposition]
\leavevmode\label{prop:post_saturation_risk}%
Fix \red{$K$ with $r_{\mathrm{pop}}(K)\mathrel{\grev{\le}} d$.}
\red{If $\grev{\rho_n(\delta)\le1}$, then on the event $E_T(K;\rho_n)\cap E_\Sigma(\varepsilon_n)$, assumed to hold with probability at least $1-\delta$,}
\begin{align}
\label{eq:risk_decomposition}
\mathcal R_K(\widehat B_d)\le\underbrace{\red{\mathcal R_K^\star(d)}}_{\text{oracle risk}}+\underbrace{\grev{\frac{5d\,\lambda_1(H_K)}{K}}\,\bar\rho_n(\delta)^2}_{\text{excess risk}}.
\end{align}
\end{proposition}
\begin{proof}
See \cref{pf:post_saturation_risk} for a detailed proof.
\end{proof}

The excess {risk} in~\eqref{eq:risk_decomposition} is governed by two finite-sample effects: shrinkage in $n$ at fixed $K$ (\cref{rem:sample_complexity}) and post-saturation gains in $K$ at fixed $n$ (\cref{rem:second_saturation}).

\ifdefined\tcbset\else\pagebreak[3]\fi
\begin{remark}[Sample complexity]
\leavevmode\label{rem:sample_complexity}%
\red{By \crev{\cref{cor:effective_noise}}, $\bar\rho_n(\delta)=\tilde O(\sqrt{r_{\mathrm{rel}}/n})$ for an effective dimension $r_{\mathrm{rel}}$, so}
\red{\grev{for $0<\varepsilon<L$,} $\mathcal R_K(\widehat B_d)-\mathcal R_K^\star(d)\le\varepsilon$ is obtained at $n=\tilde O(L\,r_{\mathrm{rel}}/\grev{\varepsilon})$}.
\end{remark}

\pagebreak[1]
\begin{remark}[Second saturation]
\leavevmode\label{rem:second_saturation}%
\red{\crev{Let $r_{\mathrm{eff}}(H_K)\coloneqq\Tr (H_K)/\lambda_1(H_K)$ be the effective rank of $H_K$.}}
\green{After $r_{\mathrm{pop}}(K)$ reaches $d$ \crev{(\cref{cor:saturation})}, \crev{extra targets along weak eigendirections of $H_K$} keep raising $\crev{r_{\mathrm{eff}}(H_K)}$\crev{.}
\grev{At fixed $\bar\rho_n(\delta)$ for each $n$,} \crev{this lowers the sample complexity in \cref{rem:sample_complexity} through its factor $L=(\Tr (H_K)/K)\cdot d/r_{\mathrm{eff}}(H_K)$, until $r_{\mathrm{eff}}(H_K)$ reaches $d$ (\cref{cor:post_saturation_balancing}).}}
\end{remark}

\subsection{Risk Reduction in Multi-Target JEPA}
\label{sec:two_stage_risk_reduction}

\red{We now bound the risk of the learned predictor $\widehat B_r$ at every rank $r\le d$, covering JEPA both while its rank grows (\cref{prop:rank_growth}) and after it saturates (\cref{prop:post_saturation_risk}).
Let $\bar\Delta_{K,r}\coloneqq\bigl(\sigma_r(T_K)-\sigma_{r+1}(T_K)\bigr)/\grev{\sigma_1(T_K)}$ be the relative gap at rank $r$.}
\grev{When $T_K$ has rank $d$, the relative gap at $d$ measures its spectral conditioning,}
\begin{align}
    \label{eq:gap_at_d}
    \grev{\bar\Delta_{K,d}=\frac{\sigma_d(T_K)}{\sigma_1(T_K)}
    =\sqrt{\frac{\lambda_d(H_K)}{\lambda_1(H_K)}}\in(0,1].}
\end{align}
\begin{assumption}[Gap-compatible relative perturbation]
\leavevmode\label{ass:gap_compatible_perturbation}%
For the fixed target count $K$ and rank $r\le d$, the \blue{events}
$E_T(K;\rho_n)$ in~\eqref{eq:relative_perturbation_event} \blue{and $E_\Sigma(\varepsilon_n)$ satisfy
$\mathbb P(E_T(K;\rho_n)
\cap E_\Sigma(\varepsilon_n))\ge 1-\delta$} for some 
\blue{$\rho_n(\delta),\varepsilon_n(\delta)$ with $\bar\rho_n(\delta)<\bar\Delta_{K,r}$}.

\end{assumption}

\begin{theorem}[Oracle inequality]
\leavevmode\label{thm:unified_risk_decomposition}%
Under \cref{ass:gap_compatible_perturbation}, on \blue{$E_T(K;\rho_n)\cap E_\Sigma(\varepsilon_n)$},
\begingroup
\thinmuskip=2mu \medmuskip=3mu \thickmuskip=4mu\relax
\begin{align}
\label{eq:unified_risk_bound}
    \mathcal R_K(\red{\widehat B_r})
    \le
    \underbrace{
    \frac{1}{K}\left( \mathbb E\left[\|Y-B_{\mathrm{OLS}}^{\mathrm{raw}}Z\|^2\right] +\sum_{j>r}\sigma_j(T_K)^2\right)
    }_{\mathcal R_K^\star(r),\ \green{\text{rank-}r\text{ \red{oracle} risk}} }
    +
    \underbrace{
    \blue{\grev{\frac{3r\,\lambda_1(H_K)}{K}}\,\left(\frac{\bar\rho_n(\delta)}{\bar\Delta_{K,r}-\bar\rho_n(\delta)}\right)^2}
    }_{\text{excess risk}} .
\end{align}
\endgroup
\end{theorem}
\begin{proof}
See \cref{pf:unified_risk_decomposition} for a detailed proof.
\end{proof}
\red{\grev{The oracle inequality in \Cref{thm:unified_risk_decomposition} quantifies how quickly the risk of the ERM approaches the oracle risk}~\citep{koltchinskii2011oracle}.}
\red{\grev{At a fixed positive relative gap, a} relative perturbation of order $n^{-1/2}$ gives an excess risk of order $n^{-1}$ because \cref{lem:lipschitz_excess_risk} is quadratic.}

\begin{remark}[Risk-reduction levers]
\leavevmode\label{rem:two_stage_mechanism}%
\green{\Blue{\grev{At fixed $n$, the} oracle inequality~\eqref{eq:unified_risk_bound} leaves two ways to lower the risk above the irreducible floor.}
\emph{Capacity.} Complementary targets raise $r_{\mathrm{pop}}(K)$ (\cref{prop:rank_growth}), but the architecture keeps at most $d$ directions, leaving the tail $\frac{1}{K}\sum_{j>d}\sigma_j(T_K)^2$ when $r_{\mathrm{pop}}(K)>d$.
\emph{Conditioning.} \red{The excess risk} decreases as the relative gap $\bar\Delta_{K,r}$ grows.}
\end{remark}

\section{Predictive Isotropy}
\label{sec:predictive_isotropy}
\green{\Cref{thm:unified_risk_decomposition} decomposes JEPA's population risk into an {oracle} risk and an excess risk governed by the conditioning of $T_K$. We show that predictive isotropy, a flat spectrum of $T_K$, gives the strongest guarantee at a fixed oracle risk (\cref{subsec:unique_minimizer}). Because it constrains only the end-to-end map, whitening, VICReg, Gaussian-embedding, and LeJEPA~\citep{ermolov2021whitening,bardes2021vicreg,balestriero2025gaussian,balestriero2025lejepa} arise as its gauge choices that make the embedding isotropic} (\cref{subsubsec:gauge_factorization}).

\subsection{Optimality Condition}

\label{subsec:unique_minimizer}

\red{JEPA's risk depends on the embedding only through the end-to-end map $WA$.
\Blue{Distributional regularization constrains output distributions, so we state the flat spectrum of $T_K$ as a condition on the JEPA prediction $P_K\coloneqq T_K\widetilde Z$ with whitened context $\widetilde Z\coloneqq\Sigma_{ZZ}^{-1/2}Z$.}}
\begin{lemma}[Predictive isotropy]
\leavevmode\label{lem:predictive_isotropy}%
Assuming $\Sigma_{ZZ}\succ 0$, $\mathbb E[\widetilde Z]=0$, and $\operatorname{rank}(T_K)=d$, the JEPA prediction $P_K=T_K\widetilde Z$ has isotropic covariance on its rank-$d$ predictive range iff
\begin{align}
\label{eq:pred_cov_isotropy}
\lambda_1(H_K)=\lambda_2(H_K)=\cdots=\lambda_d(H_K)\green{,\qquad\text{where } H_K\coloneqq T_K^\top T_K}.
\end{align}
\end{lemma}
\begin{proof}
    See \cref{pf:lem_3.22_pred} for a detailed proof.
\end{proof}

\red{\grev{With $\Tr (H_K)$ fixed and $\rank(T_K)\le d$, the} flat spectrum \grev{in~\eqref{eq:pred_cov_isotropy}} minimizes \grev{$\lambda_1(H_K)$} and maximizes \grev{the relative gap $\bar\Delta_{K,d}$ in~\eqref{eq:gap_at_d}}.}

\ifdefined\tcbset\else\pagebreak[3]\fi
\begingroup
\ifdefined\tcbset\tcbset{lines before break=6}\fi
\begin{theorem}[Optimality of predictive isotropy]
\leavevmode\label{thm:predictive_isotropy_opt}%
Fix \grev{$K$, $d\le D_x$,} $\tau>0$ and $\green{\grev{0}}\mathrel{\grev{<}}\blue{\bar\rho_n(\delta)}\mathrel{\grev{<}}\grev{1}$, and consider operators $T_K$ satisfying $\rank(T_K)\mathrel{\grev{\le}}d$ \grev{and} $\Tr (H_K)=\tau$.
\grev{At $r=d$,} the isotropic spectrum $\grev{\lambda_1(H_K)=\cdots=\lambda_d(H_K)=\tau/d}$ uniquely minimizes \grev{both excess-risk guarantees:}
\begin{itemize}
    \item Over all such operators, the excess-risk guarantee in~\Cref{prop:post_saturation_risk} has minimum $\frac{5\tau\bar\rho_n(\delta)^2}{K}$.

    \item Among those satisfying $\bar\rho_n(\delta)<\bar\Delta_{K,d}$, the guarantee in~\Cref{thm:unified_risk_decomposition} has minimum $\frac{3\tau\bar\rho_n(\delta)^2}{K(1-\bar\rho_n(\delta))^2}$.
\end{itemize}

\end{theorem}
\endgroup
\begin{proof}
See \cref{pf:thm_3.23_pred} for a detailed proof.
\end{proof}

\green{At fixed trace $\tau$ and target} \blue{second moment} \green{$\mathbb E\|Y\|^2$, every operator in \cref{thm:predictive_isotropy_opt} has the same \red{oracle} risk $\mathcal R_K^\star(d)=\tfrac1K(\mathbb E\|Y\|^2-\tau)$, so predictive isotropy \red{\crev{gives the strongest guarantee}} \crev{at this} \red{oracle} risk.}
\red{Beyond the guarantee, isotropy minimizes the expected excess risk itself in a Gaussian model.}

\begin{keepblue}
\begin{proposition}[Predictive isotropy minimizes the expected risk]
\leavevmode\label{thm:iso_expected_risk}%
\color{markblue}
Let $d,K\ge2$, $D_x>d$, $\sigma>0$, $Z\sim N(0,I_{D_x})$ and $Y=T_KZ+\epsilon$ with independent $\epsilon\sim N(0,\sigma^2I_{Kd})$, where $\rank(T_K)\mathrel{\crev{\le}}d$ and $\Tr (H_K)=\tau\mathrel{\crev{>}}\crev{0}$. \red{Let $\widehat B_d$ be the ERM~\eqref{eq:raw_context_rrr_solution} on $n$ i.i.d.\ draws $\mathcal S$ of $(Z,Y)$.} For all $n\ge N(d,K,D_x,\tau,\sigma)$ and all such $T_K$, the expected excess risk is minimal exactly \crev{at the isotropic spectrum of \cref{thm:predictive_isotropy_opt}}. \red{For each such $T_K$ \crev{of rank $d$},}
\begin{align}
\red{\mathbb E_{\mathcal S}}[\mathcal R_K(\widehat B_d)]-\crev{\mathcal R_K^\star(d)}=\frac{3d(K-1)(D_x-d)\sigma^4}{n^2K}\sum_{i=1}^d\frac{1}{\lambda_i(H_K)}+\crev{\frac{A_n}{K}}+\crev{O(n^{-3})},
\label{eq:iso_gap}
\end{align}
\crev{where $A_n$ does not depend on $T_K$ and is given in~\eqref{eq:iso_An_cn}.}
\end{proposition}
\begin{proof}
See \cref{pf:iso_expected_risk} for a detailed proof.
\end{proof}
\end{keepblue}
\grev{The guarantee depends on the spectrum only through $\lambda_1(H_K)$ and $\bar\Delta_{K,d}$. In the expansion~\eqref{eq:iso_gap} of the expected excess risk, the spectrum enters through $\sum_i1/\lambda_i(H_K)$, which diverges as $\lambda_d(H_K)\to0$.}
\crev{The flat spectrum \grev{minimizes both the guarantee and this sum because it} is the unique \green{\crev{majorization}}-minimum at trace $\tau$ (\cref{par:majorization_principle}).}
\grev{For any other fixed spectrum, the expected excess risk exceeds the isotropic minimum by $\Theta(n^{-2})$ at rank $d$ and by $\Theta(n^{-1})$ below rank $d$ (\cref{pf:iso_fixed_rates}).}

\subsection{Gauge Choices and Regularization}
\label{subsubsec:gauge_factorization}
\red{Predictive isotropy constrains only the end-to-end map and leaves its split into encoder and predictor free. We now use this freedom to explain existing encoder-isotropy designs as particular splits.} \crev{We then propose a regularizer that acts on the map directly and needs no choice of split.}

We specify an encoder-predictor factorization that bridges the predictive isotropy with the embedding isotropy of canonical JEPA paradigms~\citep{balestriero2025lejepa}.
\green{Let} $T_K = U_K S_K V_K^\top$ \green{be the rank-$d$ SVD} of the \red{whitened OLS solution}, and let $V_K^\top \widetilde Z \in \R^d$ be the \emph{SVD coordinate} of the whitened context.

\begin{lemma}[Gauge invariance of the rank-$d$ optimum]
\leavevmode\label{lem:gauge_invariance}%
Let a gauge $G : \mathbb{R}^d \to \mathbb{R}^d$ be any {measurable} map with {an a.e. inverse $G^{-1}$ on the support}.
Define an encoder-predictor factorization
\begin{align*}
\Lambda_G \coloneqq G \circ V_K^\top \Sigma_{ZZ}^{-1/2}, \qquad
F_G \coloneqq U_K S_K \circ G^{-1}.
\end{align*}
Then $F_G \circ \Lambda_G$ realizes the population rank-$d$ prediction $P_K$ for every choice of $G$.
\end{lemma}

By \cref{lem:gauge_invariance}, predictive isotropy (\cref{lem:predictive_isotropy}) is gauge-invariant, so it constrains $T_K$ without committing to any embedding distribution.
We can thus choose a gauge $G$ for downstream purposes. 
In particular, it can realize either of the two encoder regularization paradigms in JEPA: 
covariance isotropy (whitening~\citep{ermolov2021whitening} or VICReg-style~\citep{bardes2021vicreg}) or Gaussian isotropy (LeJEPA~\citep{balestriero2025lejepa}, SIGReg-style).

\begin{theorem}[Subsumption of covariance isotropy]
\leavevmode\label{thm:subsumes_cov_isotropy}%
\green{Assume $\mathbb E[Z]=0$.} 
For any orthogonal gauge $G:\mathbb{R}^d \to \mathbb{R}^d$,
the encoder-predictor factorization $(\Lambda_G, F_G)$ in
\cref{lem:gauge_invariance} induces an isotropic covariance embedding
$\mathrm{Cov}(\Lambda_G(Z)) = I_d$.
\end{theorem}
\begin{proof}
See \cref{pf:thm_3.27_cov} for a detailed proof.
\end{proof}

\cref{thm:subsumes_cov_isotropy} realizes covariance isotropy with a linear gauge.
We next show that a nonlinear gauge can realize the strictly stronger property of isotropic-Gaussian embedding under a mild assumption.

\begin{theorem}[Subsumption of Gaussian isotropy]
\leavevmode\label{thm:subsumes_gaussian_isotropy}%
Assume $V_K^\top \widetilde Z$ has \red{an absolutely continuous distribution} on $\mathbb{R}^d$. 
Then there exists a gauge $G^\star:\mathbb{R}^d \to \mathbb{R}^d$ such that the encoder-predictor factorization $(\Lambda_{G^\star}, F_{G^\star})$ in \cref{lem:gauge_invariance} induces an isotropic Gaussian embedding
$\Lambda_{G^\star}(Z) \sim N(0, I_d)$.
\end{theorem}
\begin{proof}[Proof Sketch]
\green{Since the distribution of $V_K^\top\widetilde Z$ has a density by assumption, Brenier's theorem~\citep{villani2009optimal} gives a map $G^\star$ pushing it to $N(0,I_d)$, and since $N(0,I_d)$ also has a density, $G^\star$ is invertible almost everywhere.}
{Using an a.e. inverse on the support, the encoder-predictor pair $(\Lambda_{G^\star}, F_{G^\star})$ then satisfies the conclusion by construction (\cref{lem:gauge_invariance}).} \red{Please see \cref{pf:subsumes_gaussian_isotropy} for a detailed proof.}
\end{proof}

When the context is Gaussian, the gauge in \cref{thm:subsumes_gaussian_isotropy} collapses to the identity.
\begin{corollary}[Linear-Gaussian special case]
\leavevmode\label{cor:linear_gauss}%
If the context follows a Gaussian distribution $Z \sim N(0, \Sigma_{ZZ})$, the encoder-predictor factorization reduces to the linear pair
\begin{align*}
\Lambda_I = V_K^\top \Sigma_{ZZ}^{-1/2}, \qquad F_I = U_K S_K.
\end{align*}
\end{corollary}
\begin{proof}
See \cref{pf:cor_3.24_linear} for a detailed proof.
\end{proof}

Subsumption in \cref{thm:subsumes_cov_isotropy,thm:subsumes_gaussian_isotropy} is one-way.
Encoder isotropy alone does not imply predictive isotropy, since it 
leaves the predictor free to give the end-to-end map any conditioning.
Moreover, by \cref{lem:gauge_invariance}, selecting a gauge \crev{keeps the optimality condition in} \cref{thm:predictive_isotropy_opt} \crev{and} costs no excess risk.

\crev{We now turn predictive isotropy into a regularizer.}
\blue{\Cref{thm:predictive_isotropy_opt,thm:iso_expected_risk} show that the excess risk and its guarantee are smallest under predictive isotropy, so our regularizer \red{pushes the end-to-end map toward it}. 
{Both results concern the population prediction, but when it is near isotropy, softly balancing the spectrum of that map eventually lowers its expected risk (\crev{\cref{thm:soft_balancing}}).}}
\Cref{thm:subsumes_cov_isotropy,thm:subsumes_gaussian_isotropy} and \cref{prop:weight_decay_isotropy} further show that, under such regularization, encoder isotropy need not be imposed separately, nor must a gauge in \cref{lem:gauge_invariance} be chosen manually.

\paragraph{Maximum-entropy regularization induces isotropic-Gaussian embedding.}
The excess risk prescribes only the spectral condition~\eqref{eq:pred_cov_isotropy} on $H_K$, equivalently covariance isotropy of $P_K$ on its rank-$d$ predictive range.
This places candidate regularizers on a two-axis frontier: \emph{fidelity}, whether $\mathcal R = 0$ implies~\eqref{eq:pred_cov_isotropy}, and \emph{commitment}, how much distributional structure $\mathcal R = 0$ enforces beyond it.
The least-committing faithful choice is the maximum-entropy satisfying predictive isotropy.
At trace $\tau$, \cref{lem:trace_constrained_max_entropy} shows that this is uniquely $N(0,\tfrac{\tau}{d}I_d)$ on the intrinsic predictive range.

Therefore, we propose a maximum-entropy regularizer for the intrinsic
predicted output
$
    \widehat P_K^{\mathrm{int}}
    \coloneqq
    \widehat U_K^\top \widehat W\widehat A Z
    \in\mathbb R^d
$,
where $\widehat U_K\in\mathbb R^{Kd\times d}$ spans the learned rank-$d$
predictive range.
By the Cram\'er--Wold theorem~\citep{cramer1936some}, in its hyperspherical
form~\citep[Lemma~3]{balestriero2025lejepa}, the {condition}
$\widehat P_K^{\mathrm{int}}\sim N(0,I_d)$ \green{(trace $\tau=d$)} is equivalent to
$u^\top\widehat P_K^{\mathrm{int}}\sim N(0,1)$ for every
$u\in\mathbb S^{d-1}$. We approximate this all-direction condition by
sampling $|\calA|$ random unit vectors
$\calA\subset\mathbb S^{d-1}$, projecting the predictor output onto
each direction, and averaging the Epps--Pulley standard-normal statistic
$\mathrm{EP}$~\citep{epps1983test}:
\begin{align}
\label{eq:predictive_isotropy_regularizer}
    \mathcal R_{\mathrm{PI}}(\widehat P_K^{\mathrm{int}};\calA)
    \coloneqq
    \frac{1}{|\calA|}
    \sum_{u\in\calA}
    \mathrm{EP}\left(\{u^\top \widehat p_i\}_{i=1}^N\right),
\end{align}
where
$\widehat p_i \coloneqq \widehat U_K^\top \widehat W\widehat A Z_i$ is the intrinsic predicted output on the \green{$i$-th of $N$ samples in a minibatch}.

\green{As in} \cref{lem:predictive_isotropy}, the covariance part of $N(0,I_d)$ enforces predictive isotropy on \green{the learned end-to-end map $\widehat W\widehat A\Sigma_{ZZ}^{1/2}$}. 
The Gaussian part is its maximum-entropy completion. \eqref{eq:predictive_isotropy_regularizer} is therefore the predictive analogue of LeJEPA's SIGReg~\citep{balestriero2025lejepa}, constraining $\mathcal L(\widehat P_K^{\mathrm{int}})$ rather than $\mathcal L(AZ)$.

\paragraph{\green{Weight decay selects the gauge.}}
\green{The loss and any regularizer of the end-to-end map are invariant to the gauge, so they do not determine which embedding training reaches. 
\red{JEPA training typically uses weight decay}~\citep{krogh1991simple,assran2023self,balestriero2025lejepa} that penalizes the encoder and predictor separately and thereby selects the gauge up to rotation. \red{In this gauge, an isotropic embedding is equivalent to predictive isotropy.}}
\red{\crev{Let} $\widetilde A\coloneqq A\Sigma_{ZZ}^{1/2}$ \crev{be the encoder in whitened coordinates}, so that $AZ=\widetilde A\widetilde Z$. Given samples $\{(Z_i,Y_i)\}_{i=1}^n$ with $\widetilde Z_i\coloneqq\Sigma_{ZZ}^{-1/2}Z_i$, training minimizes the JEPA loss with a regularizer $\mathcal R$ of the end-to-end map $W\widetilde A$ and $\ell_2$ weight decay $\beta>0$,}
\begin{align}
\label{eq:weight_decayed_erm}
\green{\min_{W,\widetilde A}\ \frac{1}{nK}\sum_{i=1}^n\|Y_i-W\widetilde A\widetilde Z_i\|^2+\mathcal R(W\widetilde A)+\frac\beta2\bigl(\|W\|_F^2+\|\widetilde A\|_F^2\bigr).}
\end{align}
\begin{proposition}[\green{Isotropy under weight decay}]
\leavevmode\label{prop:weight_decay_isotropy}%
\red{Assume $\mathbb E[Z]=0$ and that $\mathcal R$ is differentiable, and let $s>0$. At any \crev{stationary point} of~\eqref{eq:weight_decayed_erm}, \crev{$\lambda_i(\mathrm{Cov}(AZ))=\sigma_i(W\widetilde A)$ for $i=1,\ldots,d$. In particular,} $\mathrm{Cov}(AZ)=sI_d$ if and only if $\sigma_1(W\widetilde A)=\cdots=\sigma_d(W\widetilde A)=s$. If moreover $U^\top WAZ\sim N(0,I_d)$ for an orthonormal basis $U$ of $\operatorname{col}(W)$, then $AZ\sim N(0,I_d)$.}
\end{proposition}
\begin{proof}
\green{See \cref{pf:weight_decay_isotropy} for a detailed proof.}
\end{proof}

\red{\crev{By \cref{prop:weight_decay_isotropy},} an isotropic embedding \crev{under weight decay} implies predictive isotropy, which \crev{gives the strongest excess-risk guarantee} at fixed oracle risk (\cref{thm:predictive_isotropy_opt}).}
\crev{This justifies the two encoder regularization paradigms in JEPA~\citep{ermolov2021whitening,bardes2021vicreg,balestriero2025lejepa}.}
\crev{\grev{By} \cref{thm:subsumes_cov_isotropy,thm:subsumes_gaussian_isotropy}\grev{, both are} gauge choices of the same end-to-end map, \grev{on which}~\eqref{eq:predictive_isotropy_regularizer} enforces predictive isotropy directly.}

\par\endgroup
\RemoveFromHook{env/proof/before}[mainproofspace]

\section{Experimental Studies}
\label{sec:experiments}

\subsection{Synthetic Experiment}
\label{subsec:synthetic-experiments}

\paragraph{Setup.}
\crev{We \grev{use} frozen-teacher linear experiments on a linear-Gaussian model, where the population operators are known and \grev{no} nonlinear optimization \grev{is involved} (\cref{app:synthetic-experimental-details}).}

\paragraph{Models and baselines.}
\crev{\grev{The learned model is} rank-$d$ RRR on finite samples\grev{. Its} population counterpart and unconstrained OLS \grev{are the baselines}.}

\paragraph{Metrics.}
We \grev{report the excess and population risks, together with} the predictive rank, the heterogeneity level, the \grev{squared relative gap} $\grev{\bar\Delta_{K,d}^2}$\grev{, and the effective rank $r_{\mathrm{eff}}(H_K)$}.

\begin{figure}[t]
    \centering
    \includegraphics[width=0.95\linewidth]{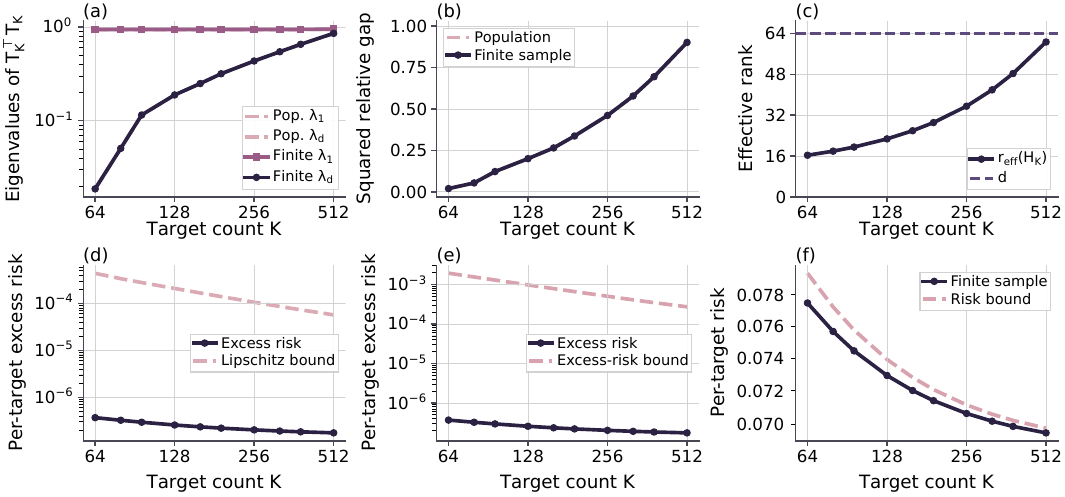}
    \caption{\small \textbf{Post-saturation conditioning ($r_{\mathrm{pop}}(K)=d$).}
    Adding target blocks along weak directions raises $\grev{\bar\Delta_{K,d}^2}$ and lowers the excess and \green{population} risks (\cref{prop:post_saturation_risk}).
    Against $K$: (a) extreme eigenvalues of $H_K$, (b) \grev{squared relative gap} $\grev{\bar\Delta_{K,d}^2}$, \red{(c) \grev{effective rank $r_{\mathrm{eff}}(H_K)$ and its maximum $d$}}, (d) excess risk and its Lipschitz bound (\cref{lem:lipschitz_excess_risk}), (e) excess risk and \green{its} bound \red{(\cref{prop:post_saturation_risk})}, and (f) \green{population risk} and \green{its} bound.}
    \label{fig:post-saturation}
    \vspace{-1.0em}
\end{figure}

\paragraph{Results.}
\Cref{fig:post-saturation} \grev{shows the regime after} the rank saturates at $d$. \grev{There,} adding target blocks along weak directions raises $\grev{\bar\Delta_{K,d}^2}$ \grev{and $r_{\mathrm{eff}}(H_K)$} and lowers both the excess and \green{population} risks, as \mbox{\cref{prop:post_saturation_risk}} \grev{suggests}.
\blue{\grev{\Cref{fig:reduction-diagnostics,fig:k-saturation,fig:heterogeneity,fig:bottleneck,fig:unified-risk,fig:predictive-isotropy,fig:gauge-factorization}} confirm the reduction to RRR, rank growth, identifiability, the bottleneck floor, the oracle inequality, predictive isotropy, and the gauge factorization.}

\subsection{Realistic Experiment}
\label{subsec:realistic-regularizer-experiments}

\begin{figure}[!t]
    \centering
    \includegraphics[width=0.9\linewidth]{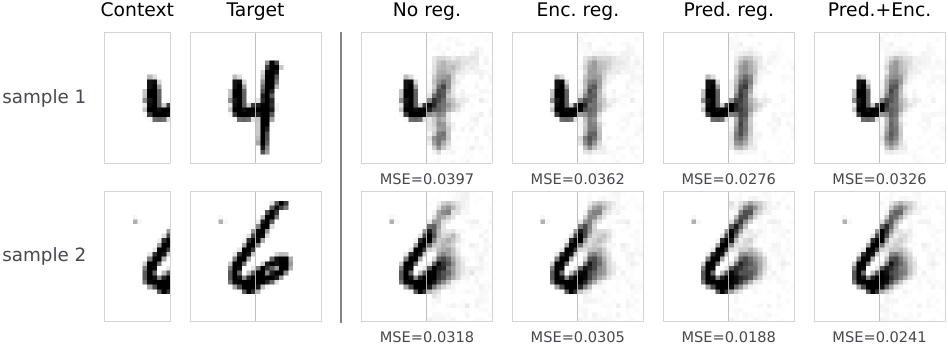}
    \caption{\small \textbf{\green{Half-completions on MNIST.}} \red{Cell labels give the target-half pixel MSE of each held-out sample, which is lowest in every row with the predictive regularizer.}}
\label{fig:regularizer-mnist-cnn-samples}
\vspace{-1.5em}
\end{figure}

\paragraph{Setup.}
We test the practical regularizer~\eqref{eq:predictive_isotropy_regularizer} in nonlinear \red{JEPA tasks on images}. \green{The context is the left half of an image and the target is the right half.}
\crev{The predictor targets a frozen $16$-dimensional embedding of the right half. We take \grev{its} top $16$ canonical variates with the left half and divide each by its canonical correlation\grev{, so} the best linear prediction has identity covariance.}
\red{A pixel head \grev{only} renders completions \grev{from the detached predictions} (\cref{fig:regularizer-mnist-cnn-samples}) \grev{and does not affect JEPA training}.}

\paragraph{Data.}
\grev{We use the} \texttt{sklearn} $8\times8$ \grev{digits as the small-data setting and} standard $28\times28$ MNIST \grev{as the larger one}. \green{CIFAR-10 and CIFAR-100 provide $32\times32$ RGB natural images of different diversity.} \grev{We never use labels, and we normalize all pixels to $[0,1]$.}

\paragraph{Models.}
The $8{\times}8$ digits task uses an MLP encoder\red{, predictor, and pixel head}. \green{MNIST and CIFAR-10/100 use a convolutional encoder} \red{with a $16$-dimensional embedding, a linear predictor, and a convolutional pixel head.} \blue{Architectures and optimizer settings are in \cref{tab:architectures} and \cref{app:real-image-regularizer-details}.}

\paragraph{Baselines.}
We compare four objectives: no regularization, encoder-side regularization, prediction-side regularization, and both combined.
Encoder-side regularization applies the Gaussianity penalty to the encoder embedding, as SIGReg does in LeJEPA~\citep{balestriero2025lejepa}.
Prediction-side regularization applies our regularizer~\eqref{eq:predictive_isotropy_regularizer} \red{to the predictions}. \crev{Both add a moment-matching term on the mean and covariance (\cref{app:real-image-regularizer-details}).}
The combined objective is an ablation testing whether encoder-side regularization adds anything beyond prediction-side regularization.

\paragraph{Metrics.}
\red{We report the latent test risk, the MSE between the predictions and the teacher embedding, and its train--test gap (test minus train).}
\blue{We also report the pixel MSE of the completions and, for MNIST, the foreground MSE, since most target pixels are background.}

\paragraph{Results.}
\red{On all tasks, prediction-side regularization lowers the latent test risk below encoder-side regularization on every seed (\cref{tab:regularizer-realdata}).}
\red{Relative to encoder-side regularization, it lowers the latent test risk by 17\%, 9\%, 9\%, and 9\% and the train--test gap by 54\%, 60\%, 58\%, and 55\% on $8{\times}8$ digits, MNIST, and CIFAR-10/100.}
\red{On the small-data $8{\times}8$ digits, it also lowers the pixel MSE of the completions by 26\%.}
\red{Encoder-side regularization makes the embedding more isotropic than prediction-side regularization, yet leaves its predictions less isotropic and less Gaussian.}
\red{This matches \cref{thm:subsumes_cov_isotropy,thm:subsumes_gaussian_isotropy}, where} \green{predictive isotropy subsumes encoder isotropy as a gauge choice}.
\red{Prediction-side regularization alone lowers the Gaussianity distance of the whitened encoder embedding by 35\% and 37\% on CIFAR-10/100, while encoder-side regularization does not (\cref{fig:regularizer-cifar10,fig:regularizer-cifar100}), showing that the embedding moves closer to an isotropic Gaussian as a byproduct.}

\begin{table}[t]
\centering
\color{markred}
\caption{\small \textbf{Regularizer comparison on real images.}
Mean $\pm$ standard error over ten seeds, \red{with each regularizer weight chosen by latent risk.
Pixel and foreground (FG) MSE are in units of $10^{-2}$, and FG MSE excludes background pixels.}
Time is wall-clock training time, with the ratio to no regularization in parentheses.}
\label{tab:regularizer-realdata}
\scriptsize
\setlength{\tabcolsep}{2pt}
\begin{tabular}{llccccc}
\hline
Task & Objective & Latent Risk & Test--Train Gap & Pixel MSE & FG MSE & Time \\
\hline
$8{\times}8$ digits & No reg. &
$5.656{\pm}0.142$ &
$5.649{\pm}0.143$ &
$10.23{\pm}0.19$ &
- &
$2.16{\pm}0.01$ s \ $(1.00{\times})$ \\
$8{\times}8$ digits & Enc. reg. &
$4.303{\pm}0.099$ &
$3.291{\pm}0.080$ &
$10.42{\pm}0.19$ &
- &
$2.38{\pm}0.01$ s \ $(1.10{\times})$ \\
$8{\times}8$ digits & Pred. reg. &
$3.575{\pm}0.105$ &
$\mathbf{1.506{\pm}0.080}$ &
$\mathbf{7.69{\pm}0.09}$ &
- &
$2.39{\pm}0.01$ s \ $(1.11{\times})$ \\
$8{\times}8$ digits & Pred.+Enc. &
$\mathbf{3.571{\pm}0.104}$ &
$1.530{\pm}0.078$ &
$7.88{\pm}0.14$ &
- &
$2.93{\pm}0.02$ s \ $(1.36{\times})$ \\
\hline
MNIST CNN & No reg. &
$0.357{\pm}0.001$ &
$0.250{\pm}0.003$ &
$3.571{\pm}0.008$ &
$12.01{\pm}0.02$ &
$12.84{\pm}0.03$ s \ $(1.00{\times})$ \\
MNIST CNN & Enc. reg. &
$0.365{\pm}0.002$ &
$0.190{\pm}0.002$ &
$3.554{\pm}0.009$ &
$11.97{\pm}0.03$ &
$13.85{\pm}0.18$ s \ $(1.08{\times})$ \\
MNIST CNN & Pred. reg. &
$\mathbf{0.334{\pm}0.001}$ &
$\mathbf{0.075{\pm}0.001}$ &
$\mathbf{3.531{\pm}0.009}$ &
$\mathbf{11.91{\pm}0.03}$ &
$14.39{\pm}0.18$ s \ $(1.12{\times})$ \\
MNIST CNN & Pred.+Enc. &
$0.360{\pm}0.002$ &
$0.138{\pm}0.002$ &
$3.541{\pm}0.009$ &
$11.94{\pm}0.03$ &
$15.47{\pm}0.06$ s \ $(1.20{\times})$ \\
\hline
CIFAR-10 CNN & No reg. &
$0.538{\pm}0.004$ &
$0.448{\pm}0.006$ &
$3.395{\pm}0.003$ &
- &
$14.60{\pm}0.02$ s \ $(1.00{\times})$ \\
CIFAR-10 CNN & Enc. reg. &
$0.525{\pm}0.003$ &
$0.340{\pm}0.006$ &
$3.378{\pm}0.003$ &
- &
$14.97{\pm}0.04$ s \ $(1.02{\times})$ \\
CIFAR-10 CNN & Pred. reg. &
$\mathbf{0.477{\pm}0.002}$ &
$\mathbf{0.143{\pm}0.005}$ &
$3.377{\pm}0.002$ &
- &
$16.00{\pm}0.13$ s \ $(1.10{\times})$ \\
CIFAR-10 CNN & Pred.+Enc. &
$0.514{\pm}0.003$ &
$0.264{\pm}0.007$ &
$\mathbf{3.370{\pm}0.003}$ &
- &
$17.20{\pm}0.21$ s \ $(1.18{\times})$ \\
\hline
CIFAR-100 CNN & No reg. &
$0.541{\pm}0.003$ &
$0.455{\pm}0.005$ &
$3.673{\pm}0.003$ &
- &
$14.49{\pm}0.03$ s \ $(1.00{\times})$ \\
CIFAR-100 CNN & Enc. reg. &
$0.526{\pm}0.004$ &
$0.337{\pm}0.005$ &
$3.649{\pm}0.002$ &
- &
$14.93{\pm}0.04$ s \ $(1.03{\times})$ \\
CIFAR-100 CNN & Pred. reg. &
$\mathbf{0.480{\pm}0.003}$ &
$\mathbf{0.150{\pm}0.003}$ &
$3.641{\pm}0.003$ &
- &
$16.30{\pm}0.12$ s \ $(1.13{\times})$ \\
CIFAR-100 CNN & Pred.+Enc. &
$0.515{\pm}0.003$ &
$0.263{\pm}0.004$ &
$\mathbf{3.640{\pm}0.003}$ &
- &
$17.00{\pm}0.24$ s \ $(1.17{\times})$ \\
\hline
\end{tabular}
    \vspace{-1.5em}
\end{table}

\section{Concluding Remarks}
\label{sec:concluding_remarks}
We give a finite-sample ERM analysis of JEPA and {identify an} optimality condition.
Casting JEPA as reduced-rank regression (\cref{prop:jepa_rrr}), we \red{derive a guarantee on its excess risk} (\cref{thm:unified_risk_decomposition}).
\grev{With heterogeneous targets, JEPA lowers its} \green{\red{oracle} risk} \grev{by learning more features until they saturate the embedding} (\cref{prop:rank_growth,prop:capacity_lower_bound}).
\red{At fixed oracle risk, the} excess risk \grev{and its guarantee are smallest} \red{under} a flat-spectrum condition termed \emph{predictive isotropy} (\cref{thm:predictive_isotropy_opt,thm:iso_expected_risk}).
Because the risk is gauge-invariant, predictive isotropy \red{constrains the spectrum of} the end-to-end map but leaves its encoder–predictor factorization free. Existing encoder-isotropy recipes each fix a gauge realizing it (\cref{lem:gauge_invariance,thm:subsumes_cov_isotropy,thm:subsumes_gaussian_isotropy}).
We derive a predictive-isotropy regularizer~\eqref{eq:predictive_isotropy_regularizer} that subsumes isotropic-Gaussian embedding without fixing a gauge.
\green{Empirically, it lowers test risk over encoder-side regularization on all image tasks.}
We \grev{discuss} related work \grev{in} \cref{sec:conclusion}.

\begin{ack}
\crev{The authors would like to thank Steven Brunton, Jiachen Yao, Lufang Chiang, Shih-Hsin Wang, Dino Feng, Andrew Chen and Divij Chawla for helpful conversations, support and insights.}
The authors also thank anonymous reviewers and program chairs for constructive comments.

JH is partially supported by Northwestern University’s Walter P. Murphy Fellowship and Terminal Year Fellowship (Paul K. Richter Memorial Award).
Han Liu is partially supported by 
AbbVie, Dolby and Chan Zuckerberg Biohub Chicago Spoke Award.
The content is solely the responsibility of the authors and does not necessarily represent the official
views of the funding agencies.
All authors declare no competing interests.

\section*{Reproducibility}
All reported experiments use ten deterministic seeds.
{Code and configurations for every figure and table are available at \url{https://github.com/thermau5/on-jepa-isotropy}.}
\crev{The repository also contains a Lean~4 proof of the statement of every numbered result.}

\end{ack}

\bibliography{refs}
\bibliographystyle{unsrtnat}

\newpage
\normalsize
\titlespacing*{\section}{0pt}{*1}{*1}
\titlespacing*{\subsection}{0pt}{*1.25}{*1.25}
\titlespacing*{\subsubsection}{0pt}{*1.5}{*1.5}
\setlist[itemize]{leftmargin=1em}
\setlist[enumerate]{leftmargin=1.4em}

\setlength{\abovedisplayskip}{7pt plus 2pt minus 5pt}
\setlength{\abovedisplayshortskip}{0pt plus 3pt}
\setlength{\belowdisplayskip}{7pt plus 2pt minus 5pt}
\setlength{\belowdisplayshortskip}{4pt plus 3pt minus 3pt}

\AddToHook{env/proof/before}[appendixproofspace]{\par\vspace{0.5\baselineskip}}
\AddToHook{env/proof/after}[appendixproofspace]{\par\vspace{0.5\baselineskip}}

\part*{Appendix}
\appendix	
{
\setlength{\parskip}{-0em}
\startcontents[sections]
\printcontents[sections]{ }{1}{}
}

\section*{Impact Statement}
By the theoretical nature of this work, we do not anticipate any negative social impact.

\section*{LLM Usage Disclosure}
\begin{crevedit}
We used large language models in five ways.
They helped us find errors in the proofs and the code and search for related work.
They served as coding assistants for the numerical experiments and for reproducing related work and our own results.
They proposed rewordings of sentences and alternative derivations, which the authors accepted, changed or rejected.
They wrote the Lean~4 proofs of our numbered results, which the Lean kernel checked.
\Cref{pf:iso_expected_risk,sec:soft_balancing} were added after the review, following discussions with other NeurIPS researchers.
They give a concrete quantitative instance of the theory in \cref{sec:method,sec:predictive_isotropy}, and LLMs assisted the derivation of their proofs.
The authors supplied the intuition behind each proof and determined the statement of each result, the structure of each proof in the paper, the interpretation of each result and the final presentation.
\end{crevedit}

\clearpage

\section{Supplementary Theoretical Backgrounds}

\subsection{Reduced-Rank Regression}
\label{sec:rrr_background}

Given paired random vectors $x \in \mathbb{R}^p$ and $y \in \mathbb{R}^q$, the population squared-loss regression problem
\begin{align}
\label{eq:unconstrained_prob}
    \min_{B \in \mathbb{R}^{q \times p}} \mathbb{E}\bigl[\|y - Bx\|^2\bigr]
\end{align}
admits the closed-form ordinary least squares (OLS) minimizer $B_{\mathrm{OLS}} \coloneqq {\Sigma_{yx}\Sigma_{xx}^{-1}}$ when {$\Sigma_{xx} \succ 0$}.

Reduced-rank regression (RRR)~\citep{izenman1975reduced,reinsel1998multivariate} restricts the minimization in~\eqref{eq:unconstrained_prob} to $\mathrm{rank}(B) \le r$.
\begin{definition}[Reduced-rank regression problem]
\leavevmode\label{def:rrr_problem}%
Given paired $ x \in \mathbb R^p$, $ y \in \mathbb R^q$ as predictor and response random vectors, for a prescribed rank $r \leq \min(p,q)$, the reduced-rank regression is
\begin{align}
    B_{\mathrm{RRR}}
    \in
    \arg\min_{B \in \mathbb R^{q \times p}}
    \mathbb E\bigl[\| y - B x\|^2\bigr]
    \quad
    \text{subject to} \quad
    \operatorname{rank}(B) \le r.
    \label{eq:rrr_obj}
\end{align}
\end{definition}

The constraint $\operatorname{rank}(B)\le r$  means the linear predictor factors through an $r$-dimensional representation.
The following lemma gives a closed-form solution.
\begin{lemma}[RRR solution, Theorem 2.2 of~\citet{reinsel1998multivariate}]
\red{Assume $\Sigma_{xx}\succ0$.} Let $V_r \in \mathbb R^{p\times r}$ collect eigenvectors corresponding to the top $r$ eigenvalues of $\Sigma_{xx}^{1/2} B_{\mathrm{OLS}}^\top B_{\mathrm{OLS}} \Sigma_{xx}^{1/2}$.
A solution to \eqref{eq:rrr_obj} is
\label{lem:rrr_solution}
\begin{align}
    B_{\mathrm{RRR}} = B_{\mathrm{OLS}}\Sigma_{xx}^{1/2}V_rV_r^\top\Sigma_{xx}^{-1/2}.
\end{align}
\end{lemma}
Equivalently, the RRR solution is the best rank-$r$ approximation of $B_{\mathrm{OLS}}\Sigma_{xx}^{1/2}$, unwhitened by $\Sigma_{xx}^{-1/2}$. RRR thus retains the $r$ predictor-space directions most useful for linearly predicting $y$.

\begin{remark}[Connection to CCA and PCA]
\leavevmode\label{remark:cca_pca}%
Reduced-rank regression is closely related to canonical correlation analysis (CCA). \red{With the response also whitened,} the rank-$r$ solution spans the leading $r$ canonical directions linking the predictor and response spaces. 
As a special case, when $ y =  x$, the corresponding reduced-rank
self-prediction problem recovers the principal subspace of $\Sigma_{xx}$, linking RRR to PCA.
\end{remark}

\subsection{Useful Lemmas}

\begin{lemma}[{Joint-covariance control of cross-covariance noise~\citep{koltchinskii2017concentration}}]
\leavevmode\label{lem:concentration}%
Let $(Z_i,Y_i)_{i=1}^n$ be i.i.d.\ samples with $Z\in\mathbb R^{D_x}$ and $Y\in\mathbb R^{Kd}$, and assume $U\coloneqq (Y^\top,Z^\top)^\top$ is \red{mean-zero and} sub-Gaussian with second moment $M\coloneqq \E[UU^\top]$. \crev{Its sub-Gaussian constant is the smallest $\kappa$ with $\|\langle u,U\rangle\|_{\psi_2}\le\kappa\,\E[\langle u,U\rangle^2]^{1/2}$ for every $u$.} Let $\widehat M\coloneqq n^{-1}\sum_{i=1}^n U_iU_i^\top$ and $\widehat\Sigma_{YZ}\coloneqq n^{-1}\sum_{i=1}^nY_iZ_i^\top$. There is a constant $C>0$ \red{depending only on the sub-Gaussian constant of $U$} such that for any $\delta\in(0,1)$, with probability at least $1-\delta$,
\begin{align*}
    {
    \|\widehat{\Sigma}_{YZ}-\Sigma_{YZ}\|_{\mathrm{op}}
    \le
    C\|M\|_{\mathrm{op}}
    \left(
    \sqrt{\frac{r_{\grev{\mathrm{eff}}}(M)+\log(1/\delta)}{n}}
    +
    \frac{r_{\grev{\mathrm{eff}}}(M)+\log(1/\delta)}{n}
    \right),}
\end{align*}
where $r_{\grev{\mathrm{eff}}}(M)\coloneqq \Tr(M)/\|M\|_{\mathrm{op}}$ is the effective rank of $M$.
\end{lemma}

\begin{proof}
\red{Since $U=(Y^\top,Z^\top)^\top$,}
\begin{align*}
    {M= \begin{pmatrix}
        \E[YY^\top] & \E[YZ^\top]\\
        \E[ZY^\top] & \E[ZZ^\top]
    \end{pmatrix}
    =\begin{pmatrix}
        \Sigma_{YY} & \Sigma_{YZ}\\
        \Sigma_{ZY} & \Sigma_{ZZ}
    \end{pmatrix},}
\end{align*}
and hence
\begin{align*}
    {\widehat{M}-M = \begin{pmatrix}
        \widehat{\Sigma}_{YY}-\Sigma_{YY} & \widehat{\Sigma}_{YZ}-\Sigma_{YZ}\\
        \widehat{\Sigma}_{ZY}-\Sigma_{ZY} & \widehat{\Sigma}_{ZZ}-\Sigma_{ZZ}
    \end{pmatrix}.}
\end{align*}
For unit vectors $a$ and $b$, the vectors $u=(a^\top,0^\top)^\top$ and $v=(0^\top,b^\top)^\top$ are also unit vectors, so with probability at least $1-\delta$,
\begin{align*}
\|\widehat\Sigma_{YZ}-\Sigma_{YZ}\|_{\mathrm{op}}
= & ~\sup_{\|a\|=\|b\|=1}u^\top(\widehat M-M)v
\annot{$\widehat\Sigma_{YZ}-\Sigma_{YZ}$ is the upper-right block of $\widehat M-M$}\\
\le & ~\|\widehat M-M\|_{\mathrm{op}}\\
\le & ~C\|M\|_{\mathrm{op}}\left(\sqrt{\frac{r_{\grev{\mathrm{eff}}}(M)+\log(1/\delta)}{n}}+\frac{r_{\grev{\mathrm{eff}}}(M)+\log(1/\delta)}{n}\right).
\annot{Effective-rank inequality of~\citet{koltchinskii2017concentration}}
\end{align*}
\end{proof}

\begin{corollary}[{Whitened-operator envelope}]
\leavevmode\label{cor:whitened_envelope}%
Let $\Sigma_{ZZ}\succ0$ and $\widehat T_K=\widehat\Sigma_{YZ}\Sigma_{ZZ}^{-1/2}$. With probability at least $1-\delta$,
\begin{align*}
    {\|\widehat T_K-T_K\|_{\mathrm{op}}
    \le
    \eta_n^T(\delta)
    \coloneqq
    \frac{\eta_n^{YZ}(\delta)}{\sqrt{\lambda_{\min}(\Sigma_{ZZ})}},}
\end{align*}
where $\eta_n^{YZ}(\delta)$ denotes the right-hand side of \cref{lem:concentration}.
\end{corollary}
\begin{proof}
With probability at least $1-\delta$,
\begin{align*}
\|\widehat T_K-T_K\|_{\mathrm{op}}
= & ~\|(\widehat\Sigma_{YZ}-\Sigma_{YZ})\Sigma_{ZZ}^{-1/2}\|_{\mathrm{op}}
\annot{Use $T_K=\Sigma_{YZ}\Sigma_{ZZ}^{-1/2}$}\\
\le & ~\|\widehat\Sigma_{YZ}-\Sigma_{YZ}\|_{\mathrm{op}}\,\|\Sigma_{ZZ}^{-1/2}\|_{\mathrm{op}}
=\frac{\|\widehat\Sigma_{YZ}-\Sigma_{YZ}\|_{\mathrm{op}}}{\sqrt{\lambda_{\min}(\Sigma_{ZZ})}}\\
\le & ~\frac{\eta_n^{YZ}(\delta)}{\sqrt{\lambda_{\min}(\Sigma_{ZZ})}}.
\annot{\cref{lem:concentration}}
\end{align*}
\end{proof}

\begin{corollary}[Whitening-error envelope]
\leavevmode\label{cor:whitening_envelope}%
\color{markblue}
Suppose that $\widetilde Z\coloneqq\Sigma_{ZZ}^{-1/2}Z$ is mean-zero and sub-Gaussian. For $\delta\in(0,1)$ let
\begin{align*}
\eta_n^{Z}(\delta)\coloneqq C\Bigl(\sqrt{\frac{D_x+\log(1/\delta)}{n}}+\frac{D_x+\log(1/\delta)}{n}\Bigr),
\end{align*}
where $C>0$ depends only on the sub-Gaussian constant of $\widetilde Z$. If $\eta_n^{Z}(\delta)\le\frac12$, then with probability at least $1-\delta$ we have
\begin{align*}
\|\widehat F-I\|_{\mathrm{op}}\le\crev{2\eta_n^{Z}(\delta)}.
\end{align*}
\end{corollary}
\begin{proof}
\color{markblue}

Let $\widehat W\coloneqq\Sigma_{ZZ}^{-1/2}\widehat\Sigma_{ZZ}\Sigma_{ZZ}^{-1/2}$ be the sample second moment of $\widetilde Z$. The second moment of $\widetilde Z$ is $I$, with $\|I\|_{\mathrm{op}}=1$ and $r_{\grev{\mathrm{eff}}}(I)=D_x$, so the inequality of~\citet{koltchinskii2017concentration} used in \cref{lem:concentration}, with $M=I$, gives $\|\widehat W-I\|_{\mathrm{op}}\le\eta_n^{Z}(\delta)\le\frac12$ with probability at least $1-\delta$.
Every eigenvalue $w$ of $\widehat W$ is then at least $\frac12$, so $\widehat W$ is invertible and $\widehat F=\widehat W^{-1}$. Hence
\begin{align*}
\|\widehat F-I\|_{\mathrm{op}}
= & ~\max_w\frac{|w-1|}{w}
\annot{$\widehat F$ has eigenvalues $1/w$}\\
\le & ~2\max_w|w-1|
\annot{Use $w\ge\frac12$}\\
= & ~2\|\widehat W-I\|_{\mathrm{op}}\le2\eta_n^{Z}(\delta).
\end{align*}
\end{proof}

\begin{crevedit}
\Cref{cor:whitened_envelope} bounds the estimation error $\|\widehat T_K-T_K\|_{\mathrm{op}}$ and \cref{cor:whitening_envelope} bounds the whitening error $\|\widehat F-I\|_{\mathrm{op}}$, each with probability at least $1-\delta$.
The events in~\eqref{eq:relative_perturbation_event} need both bounds at once with probability at least $1-\delta$, and the first one relative to $\|T_K\|_{\mathrm{op}}$.
We give each bound failure probability $\delta/2$ and divide the first by $\|T_K\|_{\mathrm{op}}$.
The resulting effective noise level $\bar\rho_n(\delta)=\rho_n(\delta)+4\varepsilon_n(\delta)$ is of order $\sqrt{r_{\mathrm{rel}}/n}$, where $r_{\mathrm{rel}}$ is the effective dimension of \cref{rem:sample_complexity}.
\end{crevedit}

\begin{corollary}[\crev{Effective noise level}]
\leavevmode\label{cor:effective_noise}%
\begin{crevedit}
Let $(Z_i,Y_i)_{i=1}^n$ be i.i.d.\ samples. Assume $\Sigma_{ZZ}\succ0$, $T_K\ne0$, and that $U=(Y^\top,Z^\top)^\top$ and $\widetilde Z=\Sigma_{ZZ}^{-1/2}Z$ are mean-zero sub-Gaussian. Let $M=\E[UU^\top]$ \mbox{\color{markcrev}and}
\[\color{markcrev}
r_{\mathrm{rel}}\coloneqq D_x+\frac{\|M\|_{\mathrm{op}}^2\,r_{\mathrm{eff}}(M)}{\lambda_{\min}(\Sigma_{ZZ})\,\|T_K\|_{\mathrm{op}}^2}.
\]
\color{markcrev}%
Let $\rho_n(\delta)\coloneqq\eta_n^T(\delta/2)/\|T_K\|_{\mathrm{op}}$ and $\varepsilon_n(\delta)\coloneqq2\eta_n^Z(\delta/2)$, with $\eta_n^T$ and $\eta_n^Z$ from \cref{cor:whitened_envelope,cor:whitening_envelope}. There is a constant $C>0$ depending only on the sub-Gaussian constants of $U$ and $\widetilde Z$ such that for any $\delta\in(0,1)$ and $n\ge C^2r_{\mathrm{rel}}\log(2e/\delta)$, both events in~\eqref{eq:relative_perturbation_event} hold with probability at least $1-\delta$ \mbox{\color{markcrev}and}
\[\color{markcrev}
\bar\rho_n(\delta)\le C\sqrt{\frac{r_{\mathrm{rel}}\log(2e/\delta)}{n}}\le1.
\]
\color{markcrev}%
\end{crevedit}
\end{corollary}
\begin{proof}
\begin{crevedit}
We bound both terms of $\bar\rho_n(\delta)$ by a multiple of $\sqrt{r_{\mathrm{rel}}\ell/n}$, where $\ell\coloneqq\log(2e/\delta)$.
Let $C_0\ge1$ be the larger constant of \cref{lem:concentration,cor:whitening_envelope} and let $C\coloneqq18C_0$. Let $a_K\coloneqq\|M\|_{\mathrm{op}}/(\sqrt{\lambda_{\min}(\Sigma_{ZZ})}\,\|T_K\|_{\mathrm{op}})$, so that $r_{\mathrm{rel}}=D_x+a_K^2\,r_{\mathrm{eff}}(M)$. Then
\begin{align*}
\sqrt{\lambda_{\min}(\Sigma_{ZZ})}\,\|T_K\|_{\mathrm{op}}
\le\|T_K\Sigma_{ZZ}^{1/2}\|_{\mathrm{op}}
=\|\Sigma_{YZ}\|_{\mathrm{op}}
\le\|M\|_{\mathrm{op}}
\annot{$\Sigma_{YZ}$ is a block of $M$}
\end{align*}
gives $a_K\ge1$. For $m\in\{r_{\mathrm{eff}}(M),D_x\}$,
\begin{align*}
\frac{m+\log(2/\delta)}{n}
\le & ~\frac{m\ell}{n}
\annot{Use $m\ge1$}\\
\le & ~\frac{r_{\mathrm{rel}}\ell}{n}
\annot{Use $a_K\ge1$}\\
\le & ~1.
\annot{Use $n\ge C^2r_{\mathrm{rel}}\ell$}
\end{align*}
Hence
\begin{align*}
\bar\rho_n(\delta)
= & ~\frac{\eta_n^T(\delta/2)}{\|T_K\|_{\mathrm{op}}}+8\eta_n^Z(\delta/2)\\
\le & ~2C_0\bigl(a_K\sqrt{r_{\mathrm{eff}}(M)}+8\sqrt{D_x}\bigr)\sqrt{\ell/n}
\annot{Use $\sqrt t+t\le2\sqrt t$ for $t\le1$}\\
\le & ~18C_0\sqrt{r_{\mathrm{rel}}\ell/n}
\annot{Use $a_K^2\,r_{\mathrm{eff}}(M)\le r_{\mathrm{rel}}$ and $D_x\le r_{\mathrm{rel}}$}\\
\le & ~1.
\annot{Use $n\ge C^2r_{\mathrm{rel}}\ell$}
\end{align*}
The last line gives $\eta_n^Z(\delta/2)\le1/8$, so \cref{cor:whitening_envelope} applies. \Cref{cor:whitened_envelope,cor:whitening_envelope} each fail with probability at most $\delta/2$, so both events hold with probability at least $1-\delta$.
\end{crevedit}
\end{proof}

\begin{corollary}[\crev{Post-saturation balancing}]
\leavevmode\label{cor:post_saturation_balancing}%
\begin{crevedit}
Assume $\rank(T_K)=d$. Let $L=d\,\lambda_1(H_K)/K$ be the factor of \cref{lem:lipschitz_excess_risk} at $r=d$, and let $r_{\mathrm{eff}}(H_K)=\Tr(H_K)/\lambda_1(H_K)$ be the effective rank of $H_K$.
\begin{enumerate}[label=(\roman*)]
\item The factor and the effective rank \mbox{\color{markcrev}satisfy}
\[\color{markcrev}
L=\frac{\Tr(H_K)}{K}\,\frac{d}{r_{\mathrm{eff}}(H_K)}
\qquad\text{and}\qquad
r_{\mathrm{eff}}(H_K)\le d,
\]
\color{markcrev}%
with equality if and only if $\lambda_1(H_K)=\lambda_d(H_K)$.
\item If an added target block gives $H_{K+1}=H_K+b\,vv^\top$ for $b>0$ and a unit eigenvector $v$ of $H_K$ with eigenvalue at most $\lambda_1(H_K)-b$, then $r_{\mathrm{eff}}(H_{K+1})=r_{\mathrm{eff}}(H_K)+b/\lambda_1(H_K)$.
\end{enumerate}
\end{crevedit}
\end{corollary}
\begin{proof}
\begin{crevedit}
\emph{Part (i).} Let $\lambda_1\ge\cdots\ge\lambda_d>0$ be the nonzero eigenvalues of $H_K$. Then
\begin{align*}
L
= & ~\frac{d\lambda_1}{K}
=\frac{\Tr(H_K)}{K}\,\frac{d}{r_{\mathrm{eff}}(H_K)},
\annot{Use $r_{\mathrm{eff}}(H_K)=\Tr(H_K)/\lambda_1$}\\
r_{\mathrm{eff}}(H_K)
= & ~\sum_{j=1}^d\frac{\lambda_j}{\lambda_1}\le d,
\annot{Use $\lambda_j\le\lambda_1$}
\end{align*}
with equality exactly when $\lambda_d=\lambda_1$.

\emph{Part (ii).} Let $\lambda$ be the eigenvalue of $v$. Then
\begin{align*}
\lambda_1(H_{K+1})
= & ~\max\{\lambda_1,\lambda+b\}=\lambda_1,
\annot{Use $\lambda+b\le\lambda_1$}\\
r_{\mathrm{eff}}(H_{K+1})
= & ~\frac{\Tr(H_K)+b}{\lambda_1}
=r_{\mathrm{eff}}(H_K)+\frac{b}{\lambda_1}.
\annot{Use $\|v\|=1$}
\end{align*}
\end{crevedit}
\end{proof}

\begin{lemma}[ERM under sample whitening]
\leavevmode\label{lem:erm_sample_whitening}%
\color{markblue}
Let $\widehat\Sigma_{ZZ}\succ0$. \red{With $\widehat T_K$ and $\widehat F$ from \cref{sec:post_saturation_eigen}, let $\widehat S_K\coloneqq\widehat T_K\widehat F^{1/2}$, whose top-$r$ right singular subspace is $\widehat{\calV}_{K,r}$.}
\begin{enumerate}[label=(\roman*)]
\item The ERM in~\eqref{eq:jepa_rrr_problem} reduces to a truncated SVD of $\widehat S_K$,
\begin{align*}
\widehat B_r=[\widehat S_K]_r\,\widehat F^{1/2}\Sigma_{ZZ}^{-1/2}.
\end{align*}
\item If $\|\widehat T_K-T_K\|_{\mathrm{op}}\le\|T_K\|_{\mathrm{op}}$, then
\begin{align*}
\|\widehat S_K-T_K\|_{\mathrm{op}}\le\|\widehat T_K-T_K\|_{\mathrm{op}}+2\|T_K\|_{\mathrm{op}}\|\widehat F-I\|_{\mathrm{op}}.
\end{align*}
\end{enumerate}
\end{lemma}
\begin{proof}
\color{markblue}
\emph{Part (i).} Let $\widehat B_{\mathrm{OLS}}\coloneqq\widehat\Sigma_{YZ}\widehat\Sigma_{ZZ}^{-1}$ be the sample OLS map and $R\coloneqq\Sigma_{ZZ}^{1/2}\widehat F^{-1/2}$. Then
\begin{align*}
RR^\top
= & ~\Sigma_{ZZ}^{1/2}\widehat F^{-1}\Sigma_{ZZ}^{1/2}
=\widehat\Sigma_{ZZ},
\annot{Use $\widehat F^{-1}=\Sigma_{ZZ}^{-1/2}\widehat\Sigma_{ZZ}\Sigma_{ZZ}^{-1/2}$}\\
\widehat B_{\mathrm{OLS}}R
= & ~\widehat\Sigma_{YZ}\Sigma_{ZZ}^{-1/2}\widehat F\,\Sigma_{ZZ}^{-1/2}\Sigma_{ZZ}^{1/2}\widehat F^{-1/2}
=\widehat T_K\widehat F^{1/2}
=\widehat S_K.
\annot{Invert the same identity}
\end{align*}
For every $B$,
\begin{align*}
\widehat{\mathcal R}_K(B)-\widehat{\mathcal R}_K(\widehat B_{\mathrm{OLS}})
= & ~\frac{1}{nK}\sum_{i=1}^n\|(B-\widehat B_{\mathrm{OLS}})Z_i\|^2
\annot{Expand around $\widehat B_{\mathrm{OLS}}Z_i$ and use $\widehat B_{\mathrm{OLS}}\widehat\Sigma_{ZZ}=\widehat\Sigma_{YZ}$}\\
= & ~\frac1K\|(B-\widehat B_{\mathrm{OLS}})R\|_F^2
\annot{Use $\tfrac1n\textstyle\sum_iZ_iZ_i^\top=\widehat\Sigma_{ZZ}=RR^\top$}\\
= & ~\frac1K\|BR-\widehat S_K\|_F^2.
\annot{Use $\widehat B_{\mathrm{OLS}}R=\widehat S_K$}
\end{align*}
Because $R$ is invertible, $\rank(BR)=\rank(B)$, so $\widehat B_rR$ is a best rank-$r$ approximation of $\widehat S_K$ in Frobenius norm. By the Eckart--Young theorem~\citep{eckart1936approximation}, $\widehat B_rR=[\widehat S_K]_r$. We obtain (i) by multiplying on the right by $R^{-1}=\widehat F^{1/2}\Sigma_{ZZ}^{-1/2}$.

\emph{Part (ii).} Since $\widehat S_K=\widehat T_K\widehat F^{1/2}$,
\begin{align*}
\|\widehat S_K-T_K\|_{\mathrm{op}}
= & ~\|(\widehat T_K-T_K)+\widehat T_K(\widehat F^{1/2}-I)\|_{\mathrm{op}}\\
\le & ~\|\widehat T_K-T_K\|_{\mathrm{op}}+\|\widehat T_K\|_{\mathrm{op}}\,\|\widehat F^{1/2}-I\|_{\mathrm{op}}
\annot{Triangle inequality}\\
\le & ~\|\widehat T_K-T_K\|_{\mathrm{op}}+2\|T_K\|_{\mathrm{op}}\,\|\widehat F^{1/2}-I\|_{\mathrm{op}}
\annot{The assumption gives $\|\widehat T_K\|_{\mathrm{op}}\le2\|T_K\|_{\mathrm{op}}$}\\
\le & ~\|\widehat T_K-T_K\|_{\mathrm{op}}+2\|T_K\|_{\mathrm{op}}\,\|\widehat F-I\|_{\mathrm{op}}.
\annot{Use $|\sqrt f-1|\le|f-1|$ for each eigenvalue $f\ge0$ of $\widehat F$}
\end{align*}
\end{proof}

\begin{lemma}[Wedin-type subspace perturbation~\cite{wedin1972perturbation}]
\leavevmode\label{lem:wedin}%
Let $M \in \mathbb{R}^{m \times p}$ and $r \le \min(m,p)$, and let $\widehat M$ satisfy $\|\widehat M - M\|_{\mathrm{op}} \le \epsilon$.
Let ${\calV_r}$ and ${\widehat{\calV}_r}$ be the top-$r$ right singular subspaces of $M$ and $\widehat M$, and let $g_r(M) \coloneqq \sigma_r(M) - \sigma_{r+1}(M)$ be the \emph{Wedin gap at level $r$}, where $\sigma_{r+1}(M) \coloneqq 0$ if $\mathrm{rank}(M) \le r$.
If $\epsilon < g_r(M)$, then
\begin{align*}
\|\sin\Theta({\calV_r}, {\widehat{\calV}_r})\|_{\mathrm{op}} \;\le\; \frac{\epsilon}{g_r(M) - \epsilon}.
\end{align*}
\end{lemma}
\begin{proof}
\red{By Weyl's inequality, $\sigma_r(\widehat M)-\sigma_{r+1}(M)\ge g_r(M)-\epsilon>0$}, so
\begin{align*}
\|\sin\Theta(\calV_r,\widehat{\calV}_r)\|_{\mathrm{op}}
\le & ~\frac{\|\widehat M-M\|_{\mathrm{op}}}{\sigma_r(\widehat M)-\sigma_{r+1}(M)}
\annot{Wedin's $\sin\Theta$ theorem~\cite{wedin1972perturbation}}\\
\le & ~\frac{\epsilon}{g_r(M)-\epsilon}.
\end{align*}
\end{proof}

\subsection{Maximum-Entropy Distributions}
\label{subsec:max_entropy_laws}
Let $X$ be an absolutely continuous random vector
in $\mathbb R^d$ with density $p_X$. Its differential entropy is
\begin{align*}
    h(X)\coloneqq -\int_{\mathbb R^d} p_X(x)\log p_X(x)\,dx ,
\end{align*}
whenever the integral is well-defined.

\begin{lemma}[Gaussian maximum entropy under fixed covariance]
\leavevmode\label{lem:gaussian_max_entropy}%
Let $X$ be an absolutely continuous random vector in $\mathbb R^d$ with
mean $\mu$ and covariance $\Sigma\succ 0$. Then
\begin{align*}
    h(X)
    \le
    \frac12 \log\bigl((2\pi e)^d \det \Sigma\bigr),
\end{align*}
with equality if and only if $X\sim N(\mu,\Sigma)$.
\end{lemma}

\begin{proof}
Let $G\sim N(\mu,\Sigma)$. \red{Because}
$D_{\mathrm{KL}}(\mathcal L(X)\,\|\,\mathcal L(G))\ge 0$,
\begin{align*}
    -h(X)-\mathbb E\log p_G(X)\ge 0.
\end{align*}
Because $X$ and $G$ have the same mean and covariance,
\begin{align*}
    -\mathbb E\log p_G(X)
    =
    \frac12 \log\bigl((2\pi)^d\det\Sigma\bigr)
    +
    \frac12\mathbb E[(X-\mu)^\top\Sigma^{-1}(X-\mu)]
    =
    \frac12 \log\bigl((2\pi e)^d\det\Sigma\bigr).
\end{align*}
Equality holds iff the KL divergence is zero, \red{that is, iff $X\sim N(\mu,\Sigma)$}.
\end{proof}

\begin{lemma}[Trace-constrained maximum entropy]
\leavevmode\label{lem:trace_constrained_max_entropy}%
Let $X$ be an absolutely continuous random vector in $\mathbb R^d$ with mean zero, covariance $C\succ 0$, and $\Tr(C)=\tau$. Then
\begin{align*}
    h(X)
    \le
    \frac12 \log\bigl((2\pi e)^d\det C\bigr)
    \le
    \frac d2 \log\left(2\pi e\,\frac{\tau}{d}\right),
\end{align*}
\red{with equality} if and only if
$X\sim N(0,\tfrac{\tau}{d}I_d)$.
\end{lemma}

\begin{proof}
By \cref{lem:gaussian_max_entropy} with $\Sigma=C$ and $\mu=0$,
\begin{align*}
    h(X)
    \le
    \frac12\log\bigl((2\pi e)^d\det C\bigr),
\end{align*}
with equality iff $X\sim N(0,C)$.
\red{By the} arithmetic-geometric mean (AM-GM) inequality,
\begin{align*}
    \det C
    =
    \prod_{i=1}^d \lambda_i(C)
    \le
    \left(\frac{1}{d}\sum_{i=1}^d \lambda_i(C)\right)^d
    =
    \left(\frac{\tau}{d}\right)^d,
\end{align*}
with equality iff $\lambda_1(C)=\cdots=\lambda_d(C)=\tau/d$, i.e.,
$C=\tfrac{\tau}{d}I_d$.
\red{Both equalities hold iff}
$X\sim N(0,\tfrac{\tau}{d}I_d)$.
\end{proof}

\paragraph{Connection to predictive isotropy.}
\label{par:majorization_principle}
\cref{thm:predictive_isotropy_opt} is an instance of the same fixed-trace principle. \red{Among positive rank-$d$ spectra with} \blue{trace} $\Tr(H_K)=\tau$, the flat spectrum $(\tau/d,\ldots,\tau/d)$ is the unique majorization-minimum \citep{roberts1974convex,marshall1979inequalities}\red{, and by AM-GM it maximizes} $\frac12\sum_{i=1}^d\log\lambda_i(H_K)$.
Thus $\grev{\bar\Delta_{K,d}}=1$ means \blue{the $d$ nonzero eigenvalues of $H_K$ are equal}.

\section{Related Works and Discussion}
\label{sec:conclusion}
\paragraph{Finite-sample theory of joint-embedding learning.}
\Blue{%
\crev{We study the ERM of JEPA.}
Under linearization, the predictive objective becomes reduced-rank regression (\cref{prop:jepa_rrr})\crev{, and the spectral conditioning of the end-to-end map governs its excess risk} (\cref{thm:unified_risk_decomposition}).
The closest work \grev{is} \citet{littwin2024jepa}\grev{, who study} deep linear JEPA\grev{. They use} \crev{the implicit bias of training to explain} why latent prediction avoids noisy reconstruction targets\crev{.}
\crev{Their result \grev{is about} optimization \grev{and} ours \grev{is about} the empirical risk minimizer.}
\crev{Contrastive} \grev{works} bound \crev{the} downstream error \grev{under} latent-class or multi-view assumptions\grev{, and} show that \grev{a linear classifier on the learned features needs fewer labels} \crev{\citep{saunshi2019theoretical,tosh2021contrastive}.}
\crev{Spectral} \grev{works} obtain linear-probe guarantees from the augmentation graph \crev{\citep{haochen2021provable}.}
\crev{These} \grev{works} study contrastive objectives without a predictor.
Pretext-task and non-contrastive \grev{works explain the} downstream quality and \grev{how collapse is avoided, using} paired views, conditional independence, predictors and training dynamics \citep{lee2021predicting,tian2020understanding}\crev{.}
\crev{Kernel-regime} \grev{works describe} how augmentations, inductive bias and regularization \grev{affect} generalization and the optimal joint embedding \citep{kiani2022joint,cabannes2023ssl}.
None of \crev{these} \grev{works} treats the predictor as a rank bottleneck.}

\paragraph{Encoder isotropy and anti-collapse.}
\Blue{%
For JEPA, \crev{the strongest excess-risk guarantee at fixed oracle risk} \grev{is given by} \crev{a flat} spectrum of the whitened end-to-end map (\cref{lem:predictive_isotropy,thm:predictive_isotropy_opt}).
Encoder isotropy is \crev{a} gauge choice in the encoder-predictor factorization \crev{that satisfies} predictive isotropy (\cref{lem:gauge_invariance,thm:subsumes_cov_isotropy,thm:subsumes_gaussian_isotropy}).
\crev{Many non-contrastive methods avoid collapse \grev{through a constraint on} the encoder embedding. \grev{Whitening methods} whiten each batch \citep{ermolov2021whitening}, Barlow Twins pushes the cross-correlation matrix \grev{to} the identity \citep{zbontar2021barlow}, and VICReg \grev{has} variance and covariance penalties \grev{in addition to the} invariance term \citep{bardes2021vicreg}.}
\crev{Recent JEPA \grev{works argue that the optimal embedding is isotropic Gaussian} \citep{balestriero2025lejepa,balestriero2025gaussian}.}}

\paragraph{Entropy and Gaussianity.}
\Blue{%
\crev{The guarantee \grev{in \cref{thm:predictive_isotropy_opt} only asks for a} flat spectrum~\eqref{eq:pred_cov_isotropy} of $H_K$ \grev{and leaves} the distribution of the prediction free.}
\crev{\grev{At trace $\tau$, the isotropic prediction with the largest entropy is} $N(0,\tfrac{\tau}{d}I_d)$ (\cref{lem:trace_constrained_max_entropy}).}
\grev{There is also} \crev{a gauge whose embedding is isotropic Gaussian} (\cref{thm:subsumes_gaussian_isotropy})\grev{, so} Gaussian embedding regularization \grev{can be seen as the encoder side of this} ERM condition. \grev{Our} regularizer~\eqref{eq:predictive_isotropy_regularizer} \grev{is the prediction side}.}

\paragraph{Limitations.}
\Blue{%
Our results hold for a linearized JEPA with a frozen target encoder\grev{, so they do not cover}
representation-dependent feature learning in deep encoders \grev{or}
the coupled training dynamics of EMA or jointly updated target networks.
\crev{We leave adaptive teachers and nonlinear feature learning to future work.}}

\section{Proofs of Main Text}
\label{app:proofs}

\subsection{Proof of Rank of the JEPA Solution}
\label{pf:lem_3.3_rank}
\begin{proof}[Proof of \cref{lem:rank_Br}]
\blue{By \cref{prop:jepa_rrr}, $B_r^\star=[T_K]_r\Sigma_{ZZ}^{-1/2}$. Since $\Sigma_{ZZ}\succ0$, the matrix $\Sigma_{ZZ}^{-1/2}$ is invertible and maps $\mathbb R^{D_x}$ onto itself, so
\begin{align*}
\operatorname{col}(B_r^\star)=[T_K]_r\,\Sigma_{ZZ}^{-1/2}\,\mathbb R^{D_x}=[T_K]_r\,\mathbb R^{D_x}=\operatorname{col}([T_K]_r).
\end{align*}
Hence $\operatorname{rank}(B_r^\star)=\operatorname{rank}([T_K]_r)$.
The truncation $[T_K]_r$ keeps the $\min\{r,\operatorname{rank}(T_K)\}$ nonzero singular values of $T_K$, which gives~\eqref{eq:rank_Br_star}.}
\end{proof}

\subsection{Proof of Rank Growth and Saturation}
\label{pf:thm_3.5_rank}
\begin{proof}[Proof of \cref{prop:rank_growth}]
\color{markred}
We compare the kernels of $T_K$ and $T_{K+1}$ and then apply rank-nullity.

By construction, $T_{K+1}$ stacks the new block $M_{K+1}$ below $T_K$, so
for every $v\in\mathbb R^{D_x}$
\begin{align*}
    T_{K+1}v=\begin{pmatrix}T_Kv\\ M_{K+1}v\end{pmatrix}.
\end{align*}
This vector vanishes exactly when $T_Kv=0$ and $M_{K+1}v=0$, so
\begin{align}
    \ker(T_{K+1})=\ker(T_K)\cap\ker(M_{K+1})\subseteq\ker(T_K).
    \label{eq:kernel_recursion}
\end{align}

Every $T_K$ has $D_x$ columns, so rank-nullity gives $r_{\mathrm{pop}}(K)=\rank(T_K)=D_x-\dim\ker(T_K)$, and
\begin{align*}
r_{\mathrm{pop}}(K+1)
= & ~D_x-\dim\ker(T_{K+1})\ge D_x-\dim\ker(T_K)=r_{\mathrm{pop}}(K).
\annot{Use~\eqref{eq:kernel_recursion}}
\end{align*}
This proves \crefitem{prop:rank_growth}{prop:rank_growth:monotone}.

For \crefitem{prop:rank_growth}{prop:rank_growth:strict},
\begin{align*}
r_{\mathrm{pop}}(K+1)>r_{\mathrm{pop}}(K)
\iff & ~\ker(T_{K+1})\subsetneq\ker(T_K)
\annot{Rank-nullity, with the kernels nested by~\eqref{eq:kernel_recursion}}\\
\iff & ~M_{K+1}v\neq0\text{ for some }v\in\ker(T_K)
\annot{Use~\eqref{eq:kernel_recursion}}\\
\iff & ~\ker(T_K)\not\subseteq\ker(M_{K+1}).
\end{align*}
This proves \crefitem{prop:rank_growth}{prop:rank_growth:strict}.
\end{proof}

\begin{proof}[Proof of \cref{cor:saturation}]
\red{By \crefitem{prop:rank_growth}{prop:rank_growth:monotone}, $r_{\mathrm{pop}}(K)$ is a nondecreasing integer sequence bounded by $D_x$, so it is eventually constant.}
\end{proof}

\subsection{Proof of Heterogeneity and Identifiability}
\label{pf:prop_3.8_het}
\begin{proof}[Proof of \cref{prop:heterogeneity_identifiability}]
By assumption,
{$\|\widehat T_K - T_K\|_{\mathrm{op}} \le \eta$.}
{Since $\rank(T_K)=r_{\mathrm{pop}}(K)$, the Wedin gap is $g_{r_{\mathrm{pop}}}(T_K)=\sqrt{\lambda_{\mathrm{het}}}$ by~\eqref{eq:sv_floor}.
\Cref{lem:wedin} with $r=r_{\mathrm{pop}}(K)$ and $\epsilon=\eta$ then gives the claim.}
\end{proof}

\subsection{\texorpdfstring{Proof\grev{s} of Capacity Decomposition \grev{and Risk Reduction per Feature}}{Proofs of Capacity Decomposition and Risk Reduction per Feature}}
\label{pf:prop_3.9_cap}
\begin{proof}[Proof of \cref{prop:capacity_lower_bound}]
For an end-to-end map $B$, expanding the risk~\eqref{eq:raw_context_loss} around $B_{\mathrm{OLS}}^{\mathrm{raw}}=\Sigma_{YZ}\Sigma_{ZZ}^{-1}$ gives
\begin{align}
K\,\mathcal R_K(B)
&=\mathbb E\bigl[\|Y-BZ\|^2\bigr] \nonumber\\
&=\mathbb E\bigl[\|Y-B_{\mathrm{OLS}}^{\mathrm{raw}}Z\|^2\bigr]+\mathbb E\bigl[\|(B_{\mathrm{OLS}}^{\mathrm{raw}}-B)Z\|^2\bigr]
\annot{The cross term vanishes since $\mathbb E[(Y-B_{\mathrm{OLS}}^{\mathrm{raw}}Z)Z^\top]=0$}\\
&=\mathbb E\bigl[\|Y-B_{\mathrm{OLS}}^{\mathrm{raw}}Z\|^2\bigr]+\|B\Sigma_{ZZ}^{1/2}-T_K\|_F^2.
\label{eq:pf_risk_identity}
\end{align}
Only the second term depends on $B$, so
\begin{align*}
\inf_{\rank(B)\le r}\mathbb E\bigl[\|Y-BZ\|^2\bigr]
= & ~\mathbb E\bigl[\|Y-B_{\mathrm{OLS}}^{\mathrm{raw}}Z\|^2\bigr]+\inf_{\rank(B)\le r}\|B\Sigma_{ZZ}^{1/2}-T_K\|_F^2
\annot{Use~\eqref{eq:pf_risk_identity}}\\
= & ~\mathbb E\bigl[\|Y-B_{\mathrm{OLS}}^{\mathrm{raw}}Z\|^2\bigr]+\inf_{\rank(M)\le r}\|M-T_K\|_F^2
\annot{$M=B\Sigma_{ZZ}^{1/2}$ ranges over all matrices of rank at most $r$, as $\Sigma_{ZZ}^{1/2}$ is invertible}\\
= & ~\mathbb E\bigl[\|Y-B_{\mathrm{OLS}}^{\mathrm{raw}}Z\|^2\bigr]+\sum_{j>r}\sigma_j(T_K)^2.
\annot{Eckart--Young theorem~\citep{eckart1936approximation}}
\end{align*}
This proves~\eqref{eq:capacity_lower_bound}.
\end{proof}

\par\vspace{.8\baselineskip}
\begin{proof}[Proof of \cref{cor:feature_gain}]
\begin{grevedit}
We minimize~\eqref{eq:pf_risk_identity} over linear predictors that use only the projection of $\Sigma_{ZZ}^{-1/2}Z$ onto $S$.
Let $P_S$ be the orthogonal projector onto $S$. In whitened coordinates, the constraint on $M=B\Sigma_{ZZ}^{1/2}$ is $M=MP_S$. By orthogonality,
\begin{align*}
\|M-T_K\|_F^2
&=\|M-T_KP_S\|_F^2+\|T_K(I-P_S)\|_F^2.
\end{align*}
The minimizer is $B_S=T_KP_S\Sigma_{ZZ}^{-1/2}$. For $S'=S\oplus\operatorname{span}\{v\}$, we have
\begin{align*}
K\bigl(\mathcal R_K(B_S)-\mathcal R_K(B_{S'})\bigr)
= & ~\|T_K(I-P_S)\|_F^2-\|T_K(I-P_{S'})\|_F^2
\annot{Use~\eqref{eq:pf_risk_identity}}\\
= & ~\|T_Kv\|^2
\annot{$P_{S'}=P_S+vv^\top$ and $\|v\|=1$}\\
= & ~v^\top H_Kv
\annot{Use~\eqref{eq:predictor_side_gram}}\\
\ge & ~\lambda_{\mathrm{het}}.
\annot{$v\in\operatorname{row}(T_K)=\ker(H_K)^\perp$ and \cref{def:heterogeneity}}
\end{align*}
Let $v_1,\ldots,v_{r+1}$ be the first $r+1$ right singular vectors in one SVD of $T_K$.
For $S=\operatorname{span}\{v_1,\ldots,v_r\}$ and $v=v_{r+1}$, the two predictors attain the oracle risks by~\eqref{eq:raw_context_rrr_solution}, and $\|T_Kv\|^2=\sigma_{r+1}(T_K)^2$.
\end{grevedit}
\end{proof}

\subsection{Proof of Excess Risk of the Learned Predictor}
\label{pf:lipschitz_excess_risk}
\begin{proof}[Proof of \cref{lem:lipschitz_excess_risk}]
\color{markred}
We write both risks in terms of $T_K$ through~\eqref{eq:pf_risk_identity}, then compare the learned predictor with the oracle.
\blue{By \cref{lem:erm_sample_whitening}, $\widehat C\coloneqq\widehat B_r\Sigma_{ZZ}^{1/2}=\widehat S_K\widehat Q\widehat F^{1/2}$, where $\widehat Q$ is the projection onto $\widehat{\calV}_{K,r}$. 
Because $\widehat F$ is symmetric, the rows of $\widehat C$ lie in $\widehat F^{1/2}\widehat{\calV}_{K,r}$. Let $\widehat P$ be the projection onto this subspace.}
Then $\widehat C=\widehat C\widehat P$, and
\begin{align*}
\blue{\widehat C-T_K
=(\widehat C-T_K)\widehat P-T_K(I-\widehat P).}
\end{align*}
The two terms are orthogonal because \blue{$(I-\widehat P)\widehat P=0$}.
Taking $B=\widehat B_r$ in~\eqref{eq:pf_risk_identity} and using \cref{prop:capacity_lower_bound} for the oracle,
\begin{align*}
K\,\mathcal R_K(\widehat B_r)&=\mathbb E\bigl[\|Y-B_{\mathrm{OLS}}^{\mathrm{raw}}Z\|^2\bigr]+\blue{\|(\widehat C-T_K)\widehat P\|_F^2+\|T_K(I-\widehat P)\|_F^2},\\
K\,\mathcal R_K^\star(r)&=\mathbb E\bigl[\|Y-B_{\mathrm{OLS}}^{\mathrm{raw}}Z\|^2\bigr]+\sum_{j>r}\sigma_j(T_K)^2.
\end{align*}
Subtracting gives
\begin{align}
K\bigl(\mathcal R_K(\widehat B_r)-\mathcal R_K^\star(r)\bigr)
=\blue{\|(\widehat C-T_K)\widehat P\|_F^2}
+\Bigl(\|T_K(I-\blue{\widehat P})\|_F^2-\sum_{j>r}\sigma_j(T_K)^2\Bigr).
\label{eq:pf_excess_split}
\end{align}
The first term is the coefficient-estimation error, and the second is the subspace-selection error.

Because \blue{$\widehat P$} has rank $r$, the first term of~\eqref{eq:pf_excess_split} is at most \blue{$r\|(\widehat C-T_K)\widehat P\|_{\mathrm{op}}^2$. To bound this norm, take a unit vector $u=\widehat F^{1/2}w$ in the range of $\widehat P$, with $w\in\widehat{\calV}_{K,r}$. Because $\widehat Qw=w$ and $\widehat S_K=\widehat T_K\widehat F^{1/2}$,
\begin{align*}
(\widehat C-T_K)u=\widehat S_K\widehat Q\widehat Fw-T_Ku=(\widehat T_K-T_K)u+\widehat S_K\widehat Q(\widehat F-I)w.
\end{align*}
Here $\|w\|\le(1-\widehat\varepsilon)^{-1/2}$ and $\|\widehat S_K\|_{\mathrm{op}}\le(1+\widehat\rho)(1+\widehat\varepsilon)^{1/2}\|T_K\|_{\mathrm{op}}$, so
\begin{align*}
\|(\widehat C-T_K)u\|
\le & ~\|\widehat T_K-T_K\|_{\mathrm{op}}+\|\widehat S_K\|_{\mathrm{op}}\,\|\widehat F-I\|_{\mathrm{op}}\,\|w\|\\
\le & ~\bigl(\widehat\rho+(1+\widehat\rho)(1+\widehat\varepsilon)^{1/2}(1-\widehat\varepsilon)^{-1/2}\,\widehat\varepsilon\bigr)\|T_K\|_{\mathrm{op}}\\
\le & ~(\widehat\rho+4\widehat\varepsilon)\|T_K\|_{\mathrm{op}}.
\annot{Use $\widehat\rho\le1$ and $\widehat\varepsilon\le\tfrac12$}
\end{align*}
Hence $\|(\widehat C-T_K)\widehat P\|_{\mathrm{op}}\le(\widehat\rho+4\widehat\varepsilon)\|T_K\|_{\mathrm{op}}$.}
For the second term, let $v_1,v_2,\dots$ be the right singular vectors of $T_K$, so that $V_{K,r}=[v_1,\dots,v_r]$.
Then
\begin{align*}
\|T_K(I-\blue{\widehat P})\|_F^2-\sum_{j>r}\sigma_j(T_K)^2
= & ~\sum_j\sigma_j(T_K)^2\|(I-\blue{\widehat P})v_j\|^2-\sum_{j>r}\sigma_j(T_K)^2
\annot{Use $T_K^\top T_K=\sum_j\sigma_j(T_K)^2v_jv_j^\top$}\\
= & ~\sum_{j\le r}\sigma_j(T_K)^2\|(I-\blue{\widehat P})v_j\|^2-\sum_{j>r}\sigma_j(T_K)^2\|\blue{\widehat P}v_j\|^2
\annot{Use $\|(I-\widehat P)v_j\|^2=1-\|\widehat Pv_j\|^2$}\\
\le & ~\sigma_1(T_K)^2\,\|(I-\blue{\widehat P})V_{K,r}\|_F^2.
\annot{Drop the second sum}
\end{align*}
Because $V_{K,r}$ has orthonormal columns, the singular values of $(I-\blue{\widehat P})V_{K,r}$ are the sines $\sin\theta_1,\dots,\sin\theta_r$ of the principal angles between $\calV_{K,r}$ and \blue{$\widehat F^{1/2}\widehat{\calV}_{K,r}$}. Hence
\begin{align*}
\|(I-\blue{\widehat P})V_{K,r}\|_F^2
= & ~\sum_{i=1}^r\sin^2\theta_i\le r\,\bigl\|\sin\Theta\bigl(\calV_{K,r},\widehat F^{1/2}\widehat{\calV}_{K,r}\bigr)\bigr\|_{\mathrm{op}}^2\\
\le & ~r\bigl(\|\sin\Theta(\calV_{K,r},\widehat{\calV}_{K,r})\|_{\mathrm{op}}+\|(I-\widehat P)\widehat Q\|_{\mathrm{op}}\bigr)^2
\annot{Triangle inequality for $\|\sin\Theta\|_{\mathrm{op}}$}\\
\le & ~\blue{r\bigl(\|\sin\Theta(\calV_{K,r},\widehat{\calV}_{K,r})\|_{\mathrm{op}}+\widehat\varepsilon\bigr)^2}.
\annot{Use $(I-\widehat P)\widehat F^{1/2}\widehat Q=0$ and $\|\widehat F^{1/2}-I\|_{\mathrm{op}}\le\widehat\varepsilon$}
\end{align*}
Inserting these bounds into~\eqref{eq:pf_excess_split} and using $\sigma_1(T_K)=\|T_K\|_{\mathrm{op}}$,
\begin{align*}
K\bigl(\mathcal R_K(\widehat B_r)-\mathcal R_K^\star(r)\bigr)
\le\blue{r\,\sigma_1(T_K)^2\Bigl((\widehat\rho+4\widehat\varepsilon)^2+\bigl(\|\sin\Theta(\calV_{K,r},\widehat{\calV}_{K,r})\|_{\mathrm{op}}+\widehat\varepsilon\bigr)^2\Bigr).}
\end{align*}
Dividing by $K$ gives the claim with $L=r\,\sigma_1(T_K)^2/K$.
\end{proof}

\subsection{Proof of Post-Saturation Risk Decomposition}
\label{pf:post_saturation_risk}
\begin{proof}[Proof of \cref{prop:post_saturation_risk}]
\color{markred}
\begin{grevedit}
Let $\widehat S_K=\widehat T_K\widehat F^{1/2}$ as in \cref{lem:erm_sample_whitening}\crev{, and let $\Pi$ be the orthogonal projection onto the column space of $[\widehat S_K]_d$. Then}
\begin{align*}
\widehat B_d\Sigma_{ZZ}^{1/2}
&=[\widehat S_K]_d\widehat F^{1/2}
\annot{\crev{\cref{lem:erm_sample_whitening}(i), with $\widehat\Sigma_{ZZ}\succ0$ on $E_\Sigma(\varepsilon_n)$}}\\
&=\crev{\Pi\widehat S_K\widehat F^{1/2}}
\annot{\crev{Use $\Pi(\widehat S_K-[\widehat S_K]_d)=0$}}\\
&=\Pi\widehat T_K\widehat F.
\annot{\crev{Use $\widehat S_K=\widehat T_K\widehat F^{1/2}$}}
\end{align*}
\crev{Let $\eta\coloneqq(\rho_n(\delta)+2\varepsilon_n(\delta))\|T_K\|_{\mathrm{op}}$. On $E_T(K;\rho_n)\cap E_\Sigma(\varepsilon_n)$, for $a\in\{\tfrac12,1\}$,}
\begin{align*}
\|\widehat T_K\widehat F^a-T_K\|_{\mathrm{op}}
&\le\|\widehat T_K-T_K\|_{\mathrm{op}}+\|\widehat T_K\|_{\mathrm{op}}\|\widehat F^a-I\|_{\mathrm{op}}
\annot{\grev{Triangle inequality}}\\
&\le\bigl(\rho_n(\delta)+(1+\rho_n(\delta))\varepsilon_n(\delta)\bigr)\|T_K\|_{\mathrm{op}}
\annot{\grev{$|f^a-1|\le|f-1|$ for $f\ge0$}}\\
&\le\eta.
\annot{\grev{Use $\rho_n(\delta)\le1$}}
\end{align*}
\crev{For the part of $T_K$ outside the range of $\Pi$,}
\begin{align*}
\|(I-\Pi)T_K\|_{\mathrm{op}}
&\le\|T_K-\widehat S_K\|_{\mathrm{op}}+\|(I-\Pi)\widehat S_K\|_{\mathrm{op}}
\annot{\grev{Orthogonal projection is contractive}}\\
&=\|T_K-\widehat S_K\|_{\mathrm{op}}+\min_{\rank(A)\le d}\|\widehat S_K-A\|_{\mathrm{op}}
\annot{\grev{Best rank-$d$ approximation}}\\
&\le 2\|T_K-\widehat S_K\|_{\mathrm{op}}
\annot{\grev{Use $\rank(T_K)\le d$ and take $A=T_K$}}\\
&\le 2\eta .
\annot{\grev{Take $a=\tfrac12$}}
\end{align*}
\crev{Hence}
\begin{align}
K\bigl(\mathcal R_K(\widehat B_d)-\mathcal R_K^\star(d)\bigr)
&=\|\widehat B_d\Sigma_{ZZ}^{1/2}-T_K\|_F^2
\annot{\grev{Use~\eqref{eq:pf_risk_identity} and $\rank(T_K)\le d$}}\\
&=\|\Pi(\widehat T_K\widehat F-T_K)\|_F^2+\|(I-\Pi)T_K\|_F^2
\annot{\grev{Use $\Pi(I-\Pi)=0$}}\\
&\le\crev{d\,\|\widehat T_K\widehat F-T_K\|_{\mathrm{op}}^2+d\,\|(I-\Pi)T_K\|_{\mathrm{op}}^2}
\annot{\crev{Both terms have rank at most $d$}}\\
&\le d\eta^2+d(2\eta)^2
\annot{\crev{Take $a=1$ in the first term}}\\
&=5d\eta^2.
\label{eq:post_saturation_excess_risk_bound}
\end{align}
\crev{Dividing by $K$ gives~\eqref{eq:risk_decomposition} because $\eta^2\le\lambda_1(H_K)\,\bar\rho_n(\delta)^2$.}
\end{grevedit}
\end{proof}

\subsection{Proof of the Oracle Inequality}
\label{pf:unified_risk_decomposition}
\begin{proof}[Proof of \cref{thm:unified_risk_decomposition}]
\color{markred}\nopagebreak
On \blue{$E_T(K;\rho_n)\cap E_\Sigma(\varepsilon_n)$, \cref{ass:gap_compatible_perturbation} gives $\widehat\rho+4\widehat\varepsilon\le\bar\rho_n(\delta)<\bar\Delta_{K,r}\le1$, so \cref{lem:lipschitz_excess_risk} applies. \Cref{lem:erm_sample_whitening} gives $\|\widehat S_K-T_K\|_{\mathrm{op}}\le\bar\rho_n(\delta)\|T_K\|_{\mathrm{op}}$, so}
\begin{align*}
\|\sin\Theta(\calV_{K,r},\widehat{\calV}_{K,r})\|_{\mathrm{op}}
\le & ~\frac{\blue{\bar\rho_n(\delta)}\|T_K\|_{\mathrm{op}}}{\sigma_r(T_K)-\sigma_{r+1}(T_K)-\blue{\bar\rho_n(\delta)}\|T_K\|_{\mathrm{op}}}
\annot{\cref{lem:wedin}}\\
= & ~\frac{\blue{\bar\rho_n(\delta)}}{\bar\Delta_{K,r}-\blue{\bar\rho_n(\delta)}}.
\annot{Divide by $\|T_K\|_{\mathrm{op}}$}
\end{align*}
Substituting this into \cref{lem:lipschitz_excess_risk},
\begin{align*}
\mathcal R_K(\widehat B_r)-\mathcal R_K^\star(r)
\le & ~\blue{L\bar\rho_n(\delta)^2\Bigl(1+\Bigl(\frac{1}{\bar\Delta_{K,r}-\bar\rho_n(\delta)}+\frac14\Bigr)^2\Bigr)}
\annot{Use $\widehat\varepsilon\le\bar\rho_n(\delta)/4$}\\
\le & ~\blue{\frac{3L\bar\rho_n(\delta)^2}{(\bar\Delta_{K,r}-\bar\rho_n(\delta))^2}}.
\annot{Use $0<\bar\Delta_{K,r}-\bar\rho_n(\delta)\le1$}
\end{align*}
Adding $\mathcal R_K^\star(r)$ to both sides gives~\eqref{eq:unified_risk_bound}.
\end{proof}

\subsection{Proof of Predictive Isotropy}
\label{pf:lem_3.22_pred}
\begin{proof}[Proof of \cref{lem:predictive_isotropy}]
Let $T_K = U_K S_K V_K^\top$ be a compact singular value decomposition, where $U_K \in \mathbb{R}^{Kd \times d}$ and $V_K \in \mathbb{R}^{D_x \times d}$ have orthonormal columns, and $S_K = \operatorname{diag}(\sigma_1(T_K), \ldots, \sigma_d(T_K))$.
Since $\operatorname{rank}(T_K)=d$, $P_K=T_K\widetilde Z$ lies in its rank-$d$ predictive range $\operatorname{col}(U_K)$, so we check the covariance of its coordinates $U_K^\top P_K\in\mathbb R^d$.
The whitened context has identity covariance,
\begin{align*}
\operatorname{Cov}(\widetilde Z)
= & ~\mathbb E[\widetilde Z\widetilde Z^\top]
\annot{Use $\mathbb E[\widetilde Z]=0$}\\
= & ~\Sigma_{ZZ}^{-1/2}\,\mathbb E[ZZ^\top]\,\Sigma_{ZZ}^{-1/2}=I_{D_x}.
\annot{Use $\widetilde Z=\Sigma_{ZZ}^{-1/2}Z$ and $\mathbb E[ZZ^\top]=\Sigma_{ZZ}$}
\end{align*}
Hence
\begin{align*}
\operatorname{Cov}(U_K^\top P_K)
= & ~\operatorname{Cov}(U_K^\top T_K\widetilde Z)
\annot{Use $P_K=T_K\widetilde Z$}\\
= & ~S_KV_K^\top\operatorname{Cov}(\widetilde Z)\,V_KS_K
\annot{Use $U_K^\top T_K=S_KV_K^\top$}\\
= & ~S_KV_K^\top V_KS_K=S_K^2
\annot{Use $\operatorname{Cov}(\widetilde Z)=I_{D_x}$ and $V_K^\top V_K=I_d$}\\
= & ~\operatorname{diag}\bigl(\lambda_1(H_K),\dots,\lambda_d(H_K)\bigr).
\annot{Use $H_K=T_K^\top T_K=V_KS_K^2V_K^\top$}
\end{align*}
So $P_K$ has isotropic covariance on its range exactly when $U_K^\top P_K$ has covariance $cI_d$ for some $c>0$, that is, when $\lambda_1(H_K)=\cdots=\lambda_d(H_K)$. This is~\eqref{eq:pred_cov_isotropy}.
\end{proof}

\subsection{Proof of the Optimality of Predictive Isotropy}
\label{pf:thm_3.23_pred}
\begin{proof}[Proof of \cref{thm:predictive_isotropy_opt}]
Let $\lambda_1\ge\cdots\ge\lambda_d\mathrel{\grev{\ge}}0$ be the \grev{$d$ largest} eigenvalues of $H_K$. \grev{They sum to $\tau$ because $\rank(H_K)=\rank(T_K)\le d$.} Then $L=d\,\sigma_1(T_K)^2/K=d\lambda_1/K$.
\grev{The excess-risk guarantee in~\eqref{eq:risk_decomposition} satisfies}
\begin{grevedit}
\begin{align*}
5L\bar\rho_n(\delta)^2
= & ~\frac{5\tau\bar\rho_n(\delta)^2}{K}\,\frac{d}{r_{\mathrm{eff}}(H_K)}\\
\ge & ~\frac{5\tau\bar\rho_n(\delta)^2}{K}.
\annot{\grev{Use $r_{\mathrm{eff}}(H_K)\le\rank(T_K)\le d$}}
\end{align*}
\end{grevedit}
\grev{Equality holds exactly when $r_{\mathrm{eff}}(H_K)=d$, or equivalently $\lambda_1=\cdots=\lambda_d=\tau/d$.}
\grev{For~\eqref{eq:unified_risk_bound}, the condition $\bar\Delta_{K,d}>\bar\rho_n(\delta)>0$ implies $\sigma_d(T_K)>0$, hence $\rank(T_K)=d$. The isotropic spectrum satisfies this condition because $\bar\Delta_{K,d}=1$.}
At $r=d$, the \green{\grev{guarantee}} \grev{in}~\eqref{eq:unified_risk_bound} satisfies
\begin{align*}
\frac{3L\bar\rho_n(\delta)^2}{(\bar\Delta_{K,d}-\bar\rho_n(\delta))^2}
\ge & ~\blue{\frac{3L\bar\rho_n(\delta)^2}{(1-\bar\rho_n(\delta))^2}}
\annot{Use $\grev{\bar\Delta_{K,d}}\le1$ \grev{from~\eqref{eq:gap_at_d}}}\\
\ge & ~\blue{\frac{3\tau\bar\rho_n(\delta)^2}{K(1-\bar\rho_n(\delta))^2}}.
\annot{Use $\lambda_1\ge\tau/d$}
\end{align*}
The last expression does not depend on the spectrum. Both inequalities are equalities exactly when $\lambda_1=\cdots=\lambda_d$, so the isotropic spectrum uniquely minimizes the \grev{guarantee} \grev{in~\eqref{eq:unified_risk_bound}}.
\end{proof}

\begin{keepblue}\subsection{Proof of Expected-Risk Optimality of Predictive Isotropy}
\label{pf:iso_expected_risk}
{
\providecommand{\Tr}{\operatorname{Tr}}
A flat spectrum minimizes the bound in \cref{thm:predictive_isotropy_opt}. \crev{\Cref{thm:iso_expected_risk} shows that it also minimizes the expected excess risk of the ERM among all nonnegative spectra with rank at most $d$ and energy $\tau$, for every $n\ge N(d,K,D_x,\tau,\sigma)$.}

\crev{We first express the excess risk in \cref{thm:iso_expected_risk} through the error $\widehat B_d-T$ of the ERM. With $m:=Kd$, $p:=D_x$ and $T:=T_K$, \cref{thm:iso_expected_risk} assumes $Y=TZ+\epsilon$ with $Z\sim N(0,I_p)$ and independent $\epsilon\sim N(0,\sigma^2I_m)$. Let $\widehat B_d$ be the ERM~\eqref{eq:raw_context_rrr_solution} on the $n$ draws $\mathcal S$, and let $r_n(T):=\E_{\mathcal S}[\|\widehat B_d-T\|_F^2]$. For every $B\in\R^{m\times p}$, the risk~\eqref{eq:raw_context_loss} is}
\begin{crevedit}
\begin{align*}
K\mathcal R_K(B)=\E[\|(T-B)Z+\epsilon\|^2]=\|B-T\|_F^2+m\sigma^2.
\end{align*}
\end{crevedit}%
\crev{The excess risk of the ERM is therefore}
\begin{align}
\E[\mathcal R_K(\widehat B_d)]-\mathcal R_K^\star(d)
= & ~\frac{r_n(T)}{K}.
\annoteq{\crev{$\mathcal R_K^\star(d)=\mathcal R_K(T)=\frac{m\sigma^2}{K}$ because $\rank(T)\le d$}}
\label{eq:iso_rn}
\end{align}
\crev{It therefore suffices to show that $r_n(T)$ is smallest at the flat spectrum for every $n\ge N$. Let $\lambda_i:=\lambda_i(T^\top T)$ for $i=1,\ldots,d$, so that $\sum_i\lambda_i=\tau$, and let $T_{\mathrm{flat}}$ be any $T$ with $\lambda_i=\frac{\tau}{d}$ for all $i$.}

\crev{To compute $r_n(T)$ we express the ERM $\widehat B_d$ in~\eqref{eq:raw_context_rrr_solution} through $T$ and the noise. From here on $Z\in\R^{n\times p}$ and $Y\in\R^{n\times m}$ denote the data matrices with rows the samples $(Z_i,Y_i)$ of \cref{sec:background}. Their empirical second moments are $\widehat\Sigma_{ZZ}=\frac{Z^\top Z}{n}$ and $\widehat\Sigma_{YZ}=\frac{Y^\top Z}{n}$. Let $Q_n:=\widehat\Sigma_{ZZ}$, which is invertible almost surely for $n\ge p$. The ERM is}
\begin{crevedit}
\begin{align}
\widehat B_d
= & ~[\widehat\Sigma_{YZ}\widehat\Sigma_{ZZ}^{-\frac{1}{2}}]_d\widehat\Sigma_{ZZ}^{-\frac{1}{2}}
\annot{Apply~\eqref{eq:raw_context_rrr_solution} with $r=d$}\\*
= & ~[X_n]_dQ_n^{-\frac{1}{2}},
\qquad
X_n:=\frac{1}{n}Y^\top ZQ_n^{-\frac{1}{2}},
\label{eq:iso_erm}
\end{align}
\end{crevedit}%
\crev{where $[M]_q$ is a best approximation of $M$ of rank at most $q$ in Frobenius norm. The data matrices satisfy $Y=ZT^\top+\mathcal E_{\mathrm{obs}}$, where $\mathcal E_{\mathrm{obs}}$ holds the draws of $\epsilon$. Substituting this into $X_n$ gives}
\begin{crevedit}
\begin{align}
X_n
= & ~\frac{1}{n}(TZ^\top+\mathcal E_{\mathrm{obs}}^\top)ZQ_n^{-\frac{1}{2}}\notag\\*
= & ~TQ_n^{\frac{1}{2}}+\sqrt vG,
\qquad
v:=\frac{\sigma^2}{n},
\quad
G:=\frac{1}{\sigma}\mathcal E_{\mathrm{obs}}^\top\cdot\frac{1}{\sqrt n}ZQ_n^{-\frac{1}{2}}.
\label{eq:iso_split}
\end{align}
\end{crevedit}%
\crev{Given $Z$, the first factor of $G$ has independent $N(0,1)$ entries and the second has orthonormal columns, so $G$ has independent $N(0,1)$ entries. This holds for every $Z$, so $G$ is independent of $Q_n$. Inserting~\eqref{eq:iso_erm} and then~\eqref{eq:iso_split} into $r_n(T)$ gives} 
\begin{align}
r_n(T)
= & ~\E[\|([TQ_n^{\frac{1}{2}}+\sqrt vG]_d-TQ_n^{\frac{1}{2}})Q_n^{-\frac{1}{2}}\|_F^2].
\label{eq:iso_rep}
\end{align}

\crev{Take $L\in O(m)$ and $R\in O(p)$, and replace each sample $(Z_i,Y_i)$ by $(R^\top Z_i,LY_i)$. Then $T$ becomes $LTR$ in \cref{thm:iso_expected_risk}, and the ERM~\eqref{eq:iso_erm} becomes $L\widehat B_dR$. Hence}
\begin{crevedit}
\begin{align}
r_n(LTR)=\E[\|L(\widehat B_d-T)R\|_F^2]=r_n(T).
\annot{$L$ and $R$ keep the Frobenius norm}
\end{align}
\end{crevedit}%
\crev{By the SVD every operator with the singular values of $T$ has this form, so $r_n(T)$ depends only on these values.}

\begin{center}
\begin{tikzpicture}[
  x=.01\linewidth,y=1pt,
  roadbox/.style={draw=black,line width=.5pt,align=center,font=\small,
    inner xsep=2pt,inner ysep=4pt,minimum width=.312\linewidth,minimum height=27pt},
  edgeproof/.style={->,>=stealth,draw=black,line width=.55pt}]
\node[roadbox] (projection) at (16,0)
  {\textcolor{FireBrick}{\textbf{Lemma~\ref{lem:iso_proj_exp}}}\\Weighted projection error};
\node[roadbox] (gram) at (50,0)
  {\textcolor{FireBrick}{\textbf{Lemma~\ref{lem:iso_inv_gram}}}\\Inverse-Gram moments};
\node[roadbox] (residual) at (84,0)
  {\textcolor{FireBrick}{\textbf{\crev{Lemma}~\ref{thm:iso_residual}}}\\\crev{Uniform} residual risk gap};
\node[roadbox,minimum width=.652\linewidth] (cost) at (33,-46)
  {\textcolor{FireBrick}{\textbf{Lemma~\ref{lem:iso_value_exp}}}\\Spectral cost and remainder after Gram averaging};
\node[roadbox,minimum height=48pt] (interior) at (16,-102)
  {\textcolor{FireBrick}{\textbf{Regime 1: Interior}}\\$\lambda_d\ge\alpha$\\Strict convexity\\(\crev{Lemma}~\ref{thm:iso_interior})};
\node[roadbox,minimum height=48pt] (large) at (50,-102)
  {\textcolor{FireBrick}{\textbf{Regime 2: Intermediate}}\\$Lv\le\lambda_d<\alpha$\\The reciprocal term\\dominates the remainder};
\node[roadbox,minimum height=48pt] (finite) at (84,-102)
  {\textcolor{FireBrick}{\textbf{Regime 3: Noise scale}}\\$\lambda_d<Lv$\\$\frac{r_n(T)}{v}$ exceeds \crev{$d(m+p-d)$}\\by a fixed margin};
\node[roadbox,minimum width=.90\linewidth] (result) at (50,-159)
  {\textcolor{FireBrick}{\textbf{Proposition~\ref{thm:iso_expected_risk}}}\\One $N$ for all \crev{nonnegative} spectra of trace $\tau$. For $n\ge N$, only the flat spectrum minimizes risk.};
\draw[edgeproof] (projection.south) -- (projection.south |- cost.north);
\draw[edgeproof] (gram.south) -- (gram.south |- cost.north);
\draw[edgeproof] (residual) -- (finite);
\draw[edgeproof] (cost.south -| interior.north) -- (interior.north);
\draw[edgeproof] (cost.south -| large.north) -- (large.north);
\foreach \branch in {interior,large,finite}
  \draw[edgeproof] (\branch.south) -- (\branch.south |- result.north);
\end{tikzpicture}
\end{center}

\paragraph{Proof Roadmap.}
\crev{By~\eqref{eq:iso_rn}, \cref{thm:iso_expected_risk} makes two claims about $r_n(T)$. The first is the expansion~\eqref{eq:iso_gap} at every $T$ of rank $d$. The second is that for every $n\ge N$ the excess risk is minimal exactly at the flat spectrum.}

\crev{For the first claim we compute $r_n(T)$ from~\eqref{eq:iso_rep}, which is an expectation over the noise $G$ and the sample Gram $Q_n$. \Cref{lem:iso_proj_exp} takes the expectation over $G$ for a fixed $Q_n$ and expands it in powers of $v$. \Cref{lem:iso_inv_gram,lem:iso_value_exp} then take the expectation over $Q_n$ and obtain~\eqref{eq:iso_gap}.}

\crev{For the second claim we compare $r_n(T)$ with $r_n(T_{\mathrm{flat}})$ at every spectrum. The expansion~\eqref{eq:iso_gap} gives $r_n(T)>r_n(T_{\mathrm{flat}})$ except when the spectrum is close to flat or the weakest signal $\lambda_d$ is on the scale of the noise, where the remainder can decide the comparison. We therefore treat three regimes of $\lambda_d$, with a small constant $\alpha$ and a large constant $L$:}
\begin{itemize}
\item \crev{\emph{Regime 1, $\lambda_d\ge\alpha$.} The spectrum can be close to flat, so we compare the curvature of the risk (\cref{thm:iso_interior}).}
\item \crev{\emph{Regime 2, $Lv\le\lambda_d<\alpha$.} The remainder is too small to change the comparison, so~\eqref{eq:iso_gap} gives $r_n(T)>r_n(T_{\mathrm{flat}})$.}
\item \crev{\emph{Regime 3, $\lambda_d<Lv$.} The weakest signal is on the scale of the noise, so we bound the risk directly (\cref{thm:iso_residual}).}
\end{itemize}
\crev{Each regime gives $r_n(T)>r_n(T_{\mathrm{flat}})$ for every nonflat spectrum in it once $n$ exceeds a threshold that depends only on $(d,K,D_x,\tau,\sigma)$. Taking $N$ as the largest of the three thresholds proves the second claim.}

\subsubsection{Expand the Weighted Projection Error}
\label{pf:iso_curvature}
\crev{In this section we take the expectation over $G$ in~\eqref{eq:iso_rep} for a fixed $Q_n$.}
\crev{With the signal $M:=TQ_n^{\frac{1}{2}}$ and the weight $\Omega:=Q_n^{-1}$, \eqref{eq:iso_rep} reads}
\begin{crevedit}
\begin{align}
r_n(T)=\E[\|([M+\sqrt vG]_d-M)\Omega^{\frac{1}{2}}\|_F^2],
\label{eq:iso_rep_weighted}
\end{align}
\end{crevedit}%
\crev{where $[M+\sqrt vG]_d-M$ is the truncation error. We also name the multiplication by $\Omega^{\frac{1}{2}}=Q_n^{-\frac{1}{2}}$ unwhitening.}
\crev{\Cref{lem:iso_proj_exp} expands~\eqref{eq:iso_rep_weighted} up to order $v^2$.}
\crev{Part~1 \grev{of the lemma is about the truncation error for any} perturbation $H\in\R^{m\times p}$ \grev{in place of $\sqrt vG$:}}
\begin{align}
[M+H]_d-M
=\crev{\mathcal P_M(H)}
+\crev{\mathcal Q_M(H)}
+J_M(H),
\label{eq:bal_proj}
\end{align}
\crev{where $\mathcal P_M(H)$ is linear in $H$, $\mathcal Q_M(H)$ is quadratic in $H$, and $J_M(H)$ is a remainder of third order.}
\crev{Part~2 \grev{uses} $H=\sqrt vG$\grev{,} takes the expectation in~\eqref{eq:iso_rep_weighted} \grev{and gives}~\eqref{eq:iso_weighted_exp} with the coefficients~\eqref{eq:iso_PsiPhi}.}

\begin{wholeblock}
\begin{lemma}[\crev{Second-order expansion of the truncation error}]
\leavevmode\label{lem:iso_proj_exp}%
Let $M\in\R^{m\times p}$ have rank $d<\min(m,p)$ and compact SVD $M=USV^\top$, with $h:=\sigma_d(M)>0$. \crev{There is a constant $C$ that depends only on $m$, $p$ and $d$ such that:}
\begin{enumerate}
\item \emph{Error matrix.} \crev{Every} perturbation \crev{$H\in\R^{m\times p}$} satisfies\crev{~\eqref{eq:bal_proj} with the tangent projection}
\begin{align}
\mathcal P_M(H):=UU^\top H+HVV^\top-UU^\top HVV^\top,
\label{eq:bal_tangent}
\end{align}
\crev{a term $\mathcal Q_M(H)$ that is quadratic in $H$, and remainders that satisfy}
\begin{align}
\|J_M(H)\|_F\le C\frac{\|H\|_F^3}{h^2},\quad
\|[M+H]_d-M-\mathcal P_M(H)\|_F\le C\frac{\|H\|_F^2}{h}.
\label{eq:iso_rem}
\end{align}
\item \emph{Expected weighted loss.}
\crev{Let $G$ have independent standard Gaussian entries and let $\Omega\succ0$ in $\R^{p\times p}$ be deterministic.}
\crev{For every $v>0$,}
\begin{align}
|\E[\|([M+\sqrt vG]_d-M)\Omega^{\frac{1}{2}}\|_F^2]
-v\Psi(M,\Omega)-v^2\Phi(M,\Omega)|
\le C\|\Omega\|_{\mathrm{op}}\frac{v^3}{h^4},
\label{eq:iso_weighted_exp}
\end{align}
\crev{where, with $a_\perp:=m-d$ and $b_\perp:=p-d$,}
\begin{align}
\begin{alignedat}{2}
&\Psi(M,\Omega):=d\Tr\Omega
+a_\perp\Tr{(\Omega VV^\top)},\\
&\Phi(M,\Omega):=a_\perp[
 b_\perp\Tr{(\Omega VS^{-2}V^\top)}
+2\Tr\{\Omega(I-VV^\top)\}\Tr S^{-2}].
\end{alignedat}
\label{eq:iso_PsiPhi}
\end{align}
\end{enumerate}
\end{lemma}
\end{wholeblock}

\begin{proof}
\leavevmode
\crev{Let $\Pi(X):=[X]_d$. Step~1 bounds the derivatives of $\Pi$ near $M$ for Taylor's formula in Steps~2 and~4. Step~2 shows that the linear term of $[M+H]_d-M$ is the tangent projection~\eqref{eq:bal_tangent} and computes the quadratic term $\mathcal Q_M(H)$. Step~3 computes the coefficients~\eqref{eq:iso_PsiPhi} of Part~2. Step~4 bounds the remainders in Part~1 and the error in~\eqref{eq:iso_weighted_exp}.}
\paragraph{\crev{Step 1: Bound the Derivatives of the Truncation.}}
\begin{crevedit}
We need a formula for the truncation $\Pi$ that we can differentiate. For a fixed $X\in\R^{m\times p}$ let $\mathcal D(X)$ be the symmetric matrix
\begin{align*}
\mathcal D(X):=\begin{bmatrix}0&X\\X^\top&0\end{bmatrix}\in\R^{(m+p)\times(m+p)}.
\end{align*}
Let $\mathcal D(X)=\sum_\mu\mu P_\mu$ be its spectral decomposition and let $X=\sum_i\sigma_i(X)u_iv_i^\top$ be an SVD. For $\|X-M\|_F<\frac{h}{4}$,
\begin{align}
&\mathcal D(X)\begin{bmatrix}u_i\\\pm v_i\end{bmatrix}
=\pm\sigma_i(X)\begin{bmatrix}u_i\\\pm v_i\end{bmatrix},
\annot{$Xv_i=\sigma_i(X)u_i$ and $X^\top u_i=\sigma_i(X)v_i$}\\*
&\sigma_d(X)>\frac{3h}{4},\quad\sigma_{d+1}(X)<\frac{h}{4}.
\annoteq{Weyl's inequality~\citep[Proposition~1]{vu2021perturbation}}
\label{eq:iso_weyl}
\end{align}
For a complex number $z$ on the circle $|z|=\frac{h}{2}$ let $R_X(z):=(zI-\mathcal D(X))^{-1}$. We integrate $zR_X(z)$ over this circle:
\begin{align}
\frac{1}{2\pi\mathrm i}\oint_{|z|=\frac{h}{2}}zR_X(z)\,dz
= & ~\sum_{|\mu|<\frac{h}{2}}\mu P_\mu
\annot{Cauchy's integral formula with $R_X(z)=\sum_\mu\frac{P_\mu}{z-\mu}$}\\*
= & ~\sum_{i>d}\sigma_i(X)\mathcal D(u_iv_i^\top)
\annot{The enclosed eigenvalues are $\pm\sigma_i(X)$, $i>d$, and $0$}\\*
= & ~\mathcal D(X-\Pi(X)).
\annoteq{$\Pi(X)=\sum_{i\le d}\sigma_i(X)u_iv_i^\top$}
\label{eq:iso_contour}
\end{align}
We differentiate~\eqref{eq:iso_contour} $j\ge2$ times in a direction $H$:
\begin{align}
& ~\nabla R_X(z)[H]=R_X(z)\mathcal D(H)R_X(z)
\annot{Differentiate $(zI-\mathcal D(X))R_X(z)=I$}\\*
\implies & ~\mathcal D(\nabla^j\Pi(X)[H,\ldots,H])=-\frac{j!}{2\pi\mathrm i}\oint_{|z|=\frac{h}{2}}z(R_X(z)\mathcal D(H))^jR_X(z)\,dz.
\label{eq:iso_dR}
\end{align}
We take Frobenius norms for $|z|=\frac{h}{2}$ with $C_j:=j!\,5^j$:
\begin{align}
& ~\|R_X(z)\|_{\mathrm{op}}
=\max_\mu\frac{1}{|z-\mu|}\le\frac{4}{h},
\annot{$|\mu|<\frac{h}{4}$ or $|\mu|>\frac{3h}{4}$ by~\eqref{eq:iso_weyl}}\\*
\implies & ~\|\nabla^j\Pi(X)[H,\ldots,H]\|_F
\le j!\,4^jh^{1-j}\|H\|_F^j\quad\text{for }j\ge2,
\annot{Bound the integral in~\eqref{eq:iso_dR}}\\*
& ~\|\nabla\Pi(X)[H]\|_F
\le\|H\|_F+4\|H\|_F
\annot{For $j=1$, $\mathcal D(X)$ contributes $\mathcal D(H)$}\\*
\implies & ~\|\nabla^j\Pi(X)[H,\ldots,H]\|_F
\le C_jh^{1-j}\|H\|_F^j\notag\\*
& ~\text{for every }j\ge1,\ H\in\R^{m\times p}\text{ and }\|X-M\|_F<\frac{h}{4}.
\label{eq:iso_deriv}
\end{align}
\par\end{crevedit}

\paragraph{\crev{Step 2: Read Off the Linear and Quadratic Terms.}}
\begin{crevedit}
We need the terms of degree one and two in $H$ of $[M+H]_d-M$ for the split~\eqref{eq:bal_proj}. Let $M^\dagger:=US^{-1}V^\top$, $P_U^\perp:=I_m-UU^\top$ and $P_V^\perp:=I_p-VV^\top$. Because $M$ has rank $d$, \citet[Theorem~2]{vu2021perturbation} expand $[M+H]_d$ to second order in $H$:
\begin{align}
[M+H]_d
= & ~M+H-P_U^\perp HP_V^\perp\notag\\*
& ~+M^\dagger H^\top P_U^\perp HP_V^\perp
+P_U^\perp HP_V^\perp H^\top M^\dagger
+P_U^\perp H(M^\dagger)^\top HP_V^\perp
+O(\|H\|_F^3).
\label{eq:iso_vu}
\end{align}
We let $\mathcal Q_M(H)$ be the sum of the three quadratic terms in~\eqref{eq:iso_vu}. We compare~\eqref{eq:iso_vu} with Taylor's formula for $\Pi$ at $M$:
\begin{align}
\Pi(M+H)
= & ~M+\nabla\Pi(M)[H]+\frac{1}{2}\nabla^2\Pi(M)[H,H]+O(\|H\|_F^3)
\annot{Taylor's formula with~\eqref{eq:iso_deriv}}\\*
= & ~M+\mathcal P_M(H)+\mathcal Q_M(H)+O(\|H\|_F^3)
\annot{Use~\eqref{eq:iso_vu} and $H-P_U^\perp HP_V^\perp=\mathcal P_M(H)$ by~\eqref{eq:bal_tangent}}\\*
\implies & ~\nabla\Pi(M)[H]=\mathcal P_M(H),\quad
\frac{1}{2}\nabla^2\Pi(M)[H,H]=\mathcal Q_M(H).
\annoteq{Compare degrees}
\label{eq:iso_taylor_terms}
\end{align}
By~\eqref{eq:iso_taylor_terms} the term $J_M(H)$ in~\eqref{eq:bal_proj} is the remainder of Taylor's formula for $\Pi$ at $M$ after the quadratic term. Step~4 bounds it.

Step~3 and \cref{sec:soft_balancing} use $\mathcal P_M(H)$ and $\mathcal Q_M(H)$ in blocks. Let $U_\perp\in\R^{m\times a_\perp}$ and $V_\perp\in\R^{p\times b_\perp}$ complete $U$ and $V$ to orthogonal matrices. We write every $X\in\R^{m\times p}$ in the blocks of $[U,U_\perp]^\top X[V,V_\perp]$:
\begin{align*}
M=\begin{bmatrix}S&0\\0&0\end{bmatrix},\quad
H=\begin{bmatrix}A&B\\C&D\end{bmatrix}
\quad\text{with }A\in\R^{d\times d}\text{ and }D\in\R^{a_\perp\times b_\perp}.
\end{align*}
Then $\mathcal P_M(H)$ in~\eqref{eq:bal_tangent} and $\mathcal Q_M(H)$ are
\begin{align}
\mathcal P_M(H)=\begin{bmatrix}A&B\\C&0\end{bmatrix},\quad
\mathcal Q_M(H)=\begin{bmatrix}0&S^{-1}C^\top D\\DB^\top S^{-1}&CS^{-1}B\end{bmatrix}.
\label{eq:iso_QM}
\end{align}
\par\end{crevedit}

\crev{Step~3 and \cref{sec:soft_balancing} use that $\mathcal Q_M(\sqrt vG)$ has mean zero. We insert $H=\sqrt vG$ into~\eqref{eq:iso_QM} and take the expectation:}
\begin{crevedit}
\begin{align}
\E[\mathcal Q_M(\sqrt vG)]=0.
\annoteq{Each block of $\mathcal Q_M$ is a product of two independent mean-zero blocks of $[U,U_\perp]^\top\sqrt vG[V,V_\perp]$}
\label{eq:iso_Qmean}
\end{align}
\par\end{crevedit}

\paragraph{Step \crev{3}: Compute the Weighted Coefficients.}
\crev{We need the coefficients $\Psi$ and $\Phi$ in~\eqref{eq:iso_PsiPhi}. Let $H=\sqrt vG$. The expectation in~\eqref{eq:iso_weighted_exp} is a trace against $\Omega$:}
\begin{crevedit}
\begin{align}
\E[\|([M+H]_d-M)\Omega^{\frac{1}{2}}\|_F^2]
=\Tr\{\Omega\,\E[([M+H]_d-M)^\top([M+H]_d-M)]\}.
\label{eq:iso_trace}
\end{align}
\end{crevedit}%
\crev{We compute the terms of order $v$ and $v^2$ of the matrix $\E[([M+H]_d-M)^\top([M+H]_d-M)]$ in~\eqref{eq:iso_trace} in the blocks of~\eqref{eq:iso_QM}. Let $J_3(H):=\frac{1}{6}\nabla^3\Pi(M)[H,H,H]$. By~\eqref{eq:iso_taylor_terms} the terms of $([M+H]_d-M)^\top([M+H]_d-M)$ of degree at most four in $H$ are}
\begin{crevedit}
\begin{align}
&\text{degree 2:}\quad\mathcal P_M(H)^\top\mathcal P_M(H),
\label{eq:iso_deg2}\\*
&\text{degree 3:}\quad\mathcal P_M(H)^\top\mathcal Q_M(H)+\mathcal Q_M(H)^\top\mathcal P_M(H),
\label{eq:iso_deg3}\\*
&\text{degree 4:}\quad\mathcal Q_M(H)^\top\mathcal Q_M(H)+\mathcal P_M(H)^\top J_3(H)+J_3(H)^\top\mathcal P_M(H).
\label{eq:iso_deg4}
\end{align}
\end{crevedit}%
\crev{The mean of~\eqref{eq:iso_deg3} is zero because its degree in $G$ is odd. The term of order $v$ is the mean of~\eqref{eq:iso_deg2}. The term of order $v^2$ is the mean of~\eqref{eq:iso_deg4}. We will use the identity}
\begin{crevedit}
\begin{align}
\E[W^\top XW]=v\Tr{(X)}I.
\annoteq{$W$ has independent $N(0,v)$ entries and $X$ is a fixed square matrix}
\label{eq:iso_wxw}
\end{align}
\end{crevedit}%
\crev{The linear term $\mathcal P_M(H)$ gives}
\begin{crevedit}
\begin{align}
\E[\mathcal P_M(H)^\top\mathcal P_M(H)]
= & ~v\operatorname{diag}(mI_d,dI_{b_\perp}).
\annoteq{Insert~\eqref{eq:iso_QM} and use~\eqref{eq:iso_wxw} with $X=I$}
\label{eq:iso_PP}
\end{align}
\par\end{crevedit}

\begin{crevedit}
The quadratic term $\mathcal Q_M(H)$ in~\eqref{eq:iso_QM} gives
\begin{align}
& ~\E[\mathcal Q_M(H)^\top\mathcal Q_M(H)]\notag\\*
= & ~\E\begin{bmatrix}a_\perp vS^{-1}BB^\top S^{-1}&0\\0&v\Tr{(CS^{-2}C^\top)}I_{b_\perp}+B^\top S^{-1}C^\top CS^{-1}B\end{bmatrix}
\annot{Average $D$ with~\eqref{eq:iso_wxw}}\\*
= & ~v^2\operatorname{diag}(a_\perp b_\perp S^{-2},2a_\perp\Tr{(S^{-2})}I_{b_\perp}).
\annoteq{Average $B$ and $C$ with~\eqref{eq:iso_wxw}}
\label{eq:iso_QQ}
\end{align}
\end{crevedit}%
\begin{crevedit}
The last two terms of~\eqref{eq:iso_deg4} contribute $2\E[\langle\mathcal P_M(H)\Omega,J_3(H)\rangle_F]$ to the trace~\eqref{eq:iso_trace}. Below we show that this expectation is zero.

Let $(E_a)$ be an orthonormal basis of $\R^{m\times p}$ whose first $k:=d(m+p-d)$ elements span the range of $\mathcal P_M$, and let
\begin{align*}
\Lambda(X):=\sum_a\nabla^2\Pi(X)[E_a,E_a]=\E[\nabla^2\Pi(X)[G,G]].
\end{align*}
Then
\begin{align*}
& ~\mathcal P_M(E_a)=0\quad\text{for }a>k,
\annot{$E_a$ is orthogonal to the range of $\mathcal P_M$}\\*
& ~\nabla\Pi(M)[E_a]=\mathcal P_M(E_a)=E_a\quad\text{for }a\le k,
\annot{Use~\eqref{eq:iso_taylor_terms}. $E_a$ is in the range of $\mathcal P_M$}\\*
& ~\Lambda(X)=0\quad\text{for every rank-$d$ $X$ in the ball of~\eqref{eq:iso_deriv}}
\annot{Use~\eqref{eq:iso_taylor_terms} and~\eqref{eq:iso_Qmean} with $X$ in place of $M$}\\*
\implies & ~\nabla\Lambda(M)[E_a]=0\quad\text{for }a\le k.
\annot{Differentiate $\Lambda(\Pi(M+tE_a))=0$ at $t=0$}
\end{align*}

The entries $g_a$ of $G$ in this basis satisfy~\citep{isserlis1918formula}
\begin{align}
\E[g_ag_bg_cg_e]=\delta_{ab}\delta_{ce}+\delta_{ac}\delta_{be}+\delta_{ae}\delta_{bc}.
\label{eq:iso_isserlis}
\end{align}
We expand $G=\sum_ag_aE_a$ and insert~\eqref{eq:iso_isserlis}:
\begin{align}
& ~\E[\langle\mathcal P_M(G)\Omega,\nabla^3\Pi(M)[G,G,G]\rangle_F]\notag\\*
= & ~3\sum_{a,c}\langle\mathcal P_M(E_a)\Omega,\nabla^3\Pi(M)[E_a,E_c,E_c]\rangle_F
\annot{$\nabla^3\Pi(M)$ is symmetric}\\*
= & ~3\sum_a\langle\mathcal P_M(E_a)\Omega,\nabla\Lambda(M)[E_a]\rangle_F
\annot{Sum over $c$ and differentiate $\Lambda$}\\*
= & ~0.
\annoteq{One factor vanishes for every $a$}
\label{eq:iso_cubic}
\end{align}
\par\end{crevedit}

\crev{We take the trace against $\Omega$ in~\eqref{eq:iso_trace} and compare with~\eqref{eq:iso_PsiPhi}:}
\begin{crevedit}
\begin{align}
&\text{coefficient of }v:\quad
\Tr\{\Omega(mVV^\top+d(I-VV^\top))\}=\Psi(M,\Omega),
\annoteq{Insert~\eqref{eq:iso_PP}, $V_\perp V_\perp^\top=I-VV^\top$ and $m-d=a_\perp$}
\label{eq:iso_coef_v}\\*
&\text{coefficient of }v^2:\quad
\Tr\{\Omega(a_\perp b_\perp VS^{-2}V^\top+2a_\perp\Tr{(S^{-2})}(I-VV^\top))\}=\Phi(M,\Omega).
\annoteq{Insert~\eqref{eq:iso_QQ} and~\eqref{eq:iso_cubic}}
\label{eq:iso_coef_v2}
\end{align}
\par\end{crevedit}

\paragraph{Step \crev{4}: Control the Remainders for Every Perturbation.} \crev{We need the two bounds~\eqref{eq:iso_rem} for every $H$ and the error bound in~\eqref{eq:iso_weighted_exp}.}
\begin{crevedit}
We bound every Taylor remainder with one estimate. Let $F$ be a map on $\R^{m\times p}$ and let $q\ge a\ge1$ be integers. Suppose that for some $\kappa>0$
\begin{align}
\|\nabla^sF(H)\|\le\kappa h^{a-s}\quad\text{for }s\le q\text{ and }\|H\|_F<\frac{h}{4},\qquad
\|F(H)\|\le\kappa\|H\|_F^a\quad\text{for every }H.
\label{eq:iso_taylor_hyp}
\end{align}
Then the Taylor polynomial $P$ of $F$ at zero of degree $q-1$ satisfies, with a constant $C$ that depends only on $q$,
\begin{align}
\|F(H)-P(H)\|\le C\kappa h^{a-q}\|H\|_F^q\quad\text{for every }H.
\label{eq:iso_taylor_all}
\end{align}
For $\|H\|_F\le\frac{h}{8}$ this is Taylor's formula. For $\|H\|_F>\frac{h}{8}$,
\begin{align*}
\|F(H)-P(H)\|
\le & ~\kappa\|H\|_F^a+\kappa\sum_{s<q}h^{a-s}\|H\|_F^s
\annot{Use both bounds in~\eqref{eq:iso_taylor_hyp}}\\*
\le & ~C\kappa h^{a-q}\|H\|_F^q.
\annot{Use $1<\frac{8\|H\|_F}{h}$ in every term}
\end{align*}

\emph{Error matrix.} Let $F(H):=[M+H]_d-M$. The first bound in~\eqref{eq:iso_taylor_hyp} holds with $a=1$ by~\eqref{eq:iso_deriv}, and the second holds because
\begin{align}
\|[M+H]_d-M\|_F
\le\|[M+H]_d-(M+H)\|_F+\|H\|_F
\le2\|H\|_F.
\annoteq{$M$ has rank $d$}
\label{eq:iso_feas}
\end{align}
By~\eqref{eq:iso_taylor_terms} the Taylor polynomials of degree one and two are $\mathcal P_M(H)$ and $\mathcal P_M(H)+\mathcal Q_M(H)$. The estimate~\eqref{eq:iso_taylor_all} with $q=2$ and $q=3$ gives the two bounds in~\eqref{eq:iso_rem}.

\emph{Weighted loss.} Let $\ell(H):=\|([M+H]_d-M)\Omega^{\frac{1}{2}}\|_F^2$ and let $\ell_j(H)$ be the term of degree $j$ of its Taylor expansion at $H=0$. By the product rule with~\eqref{eq:iso_deriv} and~\eqref{eq:iso_feas}, the loss satisfies~\eqref{eq:iso_taylor_hyp} with $a=2$ and $\kappa=C\|\Omega\|_{\mathrm{op}}$. Hence $\ell_0=\ell_1=0$, and~\eqref{eq:iso_taylor_all} with $q=6$ gives
\begin{align}
|\ell(H)-\sum_{j=2}^5\ell_j(H)|
\le C\|\Omega\|_{\mathrm{op}}\frac{\|H\|_F^6}{h^4}
\quad\text{for every }H.
\label{eq:iso_loss_rem}
\end{align}
For $H=\sqrt vG$ the terms $\ell_3$ and $\ell_5$ have mean zero. We take the expectation of~\eqref{eq:iso_loss_rem}:
\end{crevedit}
\begin{crevedit}
\begin{align*}
& ~|\E[\|([M+\sqrt vG]_d-M)\Omega^{\frac{1}{2}}\|_F^2]-v\Psi(M,\Omega)-v^2\Phi(M,\Omega)|\\*
\le & ~C\|\Omega\|_{\mathrm{op}}h^{-4}\E[\|\sqrt vG\|_F^6]
\annot{Insert $\E[\ell_2(\sqrt vG)]=v\Psi$ and $\E[\ell_4(\sqrt vG)]=v^2\Phi$ from~\eqref{eq:iso_coef_v} and~\eqref{eq:iso_coef_v2}}\\*
= & ~C\|\Omega\|_{\mathrm{op}}h^{-4}v^3mp(mp+2)(mp+4).
\annot{$\|G\|_F^2$ has the $\chi^2_{mp}$ distribution}
\end{align*}
\end{crevedit}%
\crev{This gives~\eqref{eq:iso_weighted_exp} and} completes the proof.
\end{proof}

\subsubsection{Average the Gram}
\label{pf:iso_gram}\label{pf:iso_expansion}
\crev{In this section we take the expectation of the expansion~\eqref{eq:iso_weighted_exp} over $Q_n$ in two lemmas:}
\begin{itemize}
\item \crev{\Cref{lem:iso_inv_gram} gives the inverse moments of $Q_n$ that the coefficients~\eqref{eq:iso_PsiPhi} contain at $M=TQ_n^{\frac{1}{2}}$ and $\Omega=Q_n^{-1}$.}
\item \crev{\Cref{lem:iso_value_exp} inserts these moments into~\eqref{eq:iso_weighted_exp} and expands $r_n(T)$ in~\eqref{eq:iso_value_exp}.}
\end{itemize}
\crev{After \cref{lem:iso_value_exp} we insert~\eqref{eq:iso_value_exp} into~\eqref{eq:iso_rn} and obtain the first claim~\eqref{eq:iso_gap} of \cref{thm:iso_expected_risk}.}

\begin{wholeblock}
\begin{lemma}[\crev{Inverse moments of the sample Gram matrix}]
\leavevmode\label{lem:iso_inv_gram}%
\crev{Let $Z\in\R^{n\times p}$ have independent $N(0,1)$ entries and let $Q_n:=\frac{1}{n}Z^\top Z$. Let $V\in\R^{p\times d}$ have orthonormal columns, $M_0:=V^\top Q_nV$ and $\delta_Q:=\Tr Q_n^{-1}-\Tr M_0^{-1}$. For $n>p+1$,}
\begin{align}
\E[\Tr Q_n^{-1}]=\frac{np}{n-p-1},\quad
\E[\Tr M_0^{-1}]=\frac{nd}{n-d-1}.
\label{eq:iso_inv_moments}
\end{align}
\crev{As $n$ grows,}
\begin{crevedit}
\begin{align}
\E[b_\perp\Tr M_0^{-2}+2\delta_Q\Tr M_0^{-1}]=3b_\perp d+O(n^{-1}).
\label{eq:iso_inv_second}
\end{align}
\end{crevedit}%
For every integer $\crev{w}\ge1$ and $n>p+2\crev{w}-1$,
\begin{align}
\E[\|Q_n^{-1}\|_{\mathrm{op}}^{\crev{w}}]
\le\frac{n^{\crev{w}}p^{\crev{w}}}{\prod_{j=1}^{\crev{w}}(n-p-(2j-1))}.
\label{eq:iso_inv_op}
\end{align}
\end{lemma}
\end{wholeblock}

\begin{proof}
\leavevmode
\begin{crevedit}
For $X\in\R^{N\times q}$ with independent $N(0,1)$ entries and $N>q+1$, the inverse Wishart matrix has the mean~\citep{vonrosen1988moments}
\begin{align*}
\E[(X^\top X)^{-1}]=\frac{I_q}{N-q-1}.
\end{align*}
We insert $X=Z$ and $X=ZV$, which has independent $N(0,1)$ entries because $V^\top V=I_d$:
\begin{align}
\E[Q_n^{-1}]=\frac{n}{n-p-1}I_p,\quad
\E[M_0^{-1}]=\frac{n}{n-d-1}I_d.
\label{eq:iso_iw}
\end{align}
Taking traces gives~\eqref{eq:iso_inv_moments}.
\end{crevedit}

\crev{For~\eqref{eq:iso_inv_op}, each diagonal entry of $Q_n^{-1}$ is $n$ times the reciprocal of a Schur complement of $Z^\top Z$, which has the $\chi^2_{n-p+1}$ distribution~\citep[Theorem~3.2.10]{muirhead1982aspects}.} For $n>p+2\crev{w}-1$,
\begin{align*}
\E[\|Q_n^{-1}\|_{\mathrm{op}}^{\crev{w}}]
\le & ~p^{\crev{w}-1}\sum_i\E[(Q_n^{-1})_{ii}^{\crev{w}}]
\annot{Bound by the trace and apply convexity}\\*
= & ~\frac{n^{\crev{w}}p^{\crev{w}}}{\prod_{j=1}^{\crev{w}}(n-p-(2j-1))}.
\annot{Integrate the reciprocal chi-square density}
\end{align*}

\begin{crevedit}
For~\eqref{eq:iso_inv_second} let $E_Q:=Q_n^{-1}-I_p$ and $E_M:=M_0^{-1}-I_d$, so that $\delta_Q=b_\perp+\Tr E_Q-\Tr E_M$. We expand
\begin{align}
& ~b_\perp\Tr M_0^{-2}+2\delta_Q\Tr M_0^{-1}\notag\\*
= & ~3b_\perp d+[4b_\perp\Tr E_M+2d(\Tr E_Q-\Tr E_M)]\notag\\*
& ~+[b_\perp\Tr E_M^2+2(\Tr E_Q-\Tr E_M)\Tr E_M].
\label{eq:iso_second_split}
\end{align}
The first bracket is linear in $(E_Q,E_M)$ and has mean $O(n^{-1})$ by~\eqref{eq:iso_iw}. The second bracket is quadratic. We bound its mean:
\begin{align*}
& ~\|E_Q\|_{\mathrm{op}}\le\|Q_n^{-1}\|_{\mathrm{op}}\|Q_n-I_p\|_{\mathrm{op}},\quad
\|E_M\|_{\mathrm{op}}\le\|Q_n^{-1}\|_{\mathrm{op}}\|Q_n-I_p\|_{\mathrm{op}}
\annot{$\|M_0^{-1}\|_{\mathrm{op}}\le\|Q_n^{-1}\|_{\mathrm{op}}$ and $M_0-I_d=V^\top(Q_n-I_p)V$}\\*
\implies & ~|\E[b_\perp\Tr E_M^2+2(\Tr E_Q-\Tr E_M)\Tr E_M]|\\*
\le & ~C\,\E[\|Q_n^{-1}\|_{\mathrm{op}}^4]^{\frac{1}{2}}\,\E[\|Q_n-I_p\|_{\mathrm{op}}^4]^{\frac{1}{2}}
\annot{Cauchy-Schwarz}\\*
= & ~O(n^{-1}).
\annot{Use~\eqref{eq:iso_inv_op} with $w=4$ and $\E[\|Q_n-I_p\|_{\mathrm{op}}^4]=O(n^{-2})$}
\end{align*}
\end{crevedit}%
\crev{Taking the expectation of~\eqref{eq:iso_second_split} gives~\eqref{eq:iso_inv_second}.}
This completes the proof.
\end{proof}

\crev{The expansion of $r_n(T)$ in \cref{lem:iso_value_exp} uses the two constants}
\begin{align}
A_n:=\sigma^2(\frac{dp}{n-p-1}+\frac{a_\perp d}{n-d-1}),\quad
c_n:=\crev{\frac{a_\perp}{d}\E[b_\perp\Tr M_0^{-2}+2\delta_Q\Tr M_0^{-1}]}.
\label{eq:iso_An_cn}
\end{align}
\crev{The distribution of $Q_n$ does not change under rotations of $\R^p$, so $c_n$ does not depend on $V$.} As $n$ grows, $nA_n$ tends to \crev{$d(m+p-d)\sigma^2$} and \crev{$c_n=3a_\perp b_\perp+O(n^{-1})$ by~\eqref{eq:iso_inv_second}}.

\begin{wholeblock}
\begin{lemma}[\crev{Expansion of the risk $r_n(T)$}]
\leavevmode\label{lem:iso_value_exp}%
\crev{In the setting of \cref{thm:iso_expected_risk}, let $T$ have rank $d$.}
\crev{There is a constant $C$ that depends only on $m$, $p$ and $d$ such that for every $n>p+5$, with $A_n$ and $c_n$ from~\eqref{eq:iso_An_cn},}
\begin{align}
|r_n(T)-A_n-v^2c_n\sum_i\lambda_i^{-1}|
\le\crev{C\frac{v^3}{\lambda_d^2}}.
\label{eq:iso_value_exp}
\end{align}
\end{lemma}
\end{wholeblock}

\begin{proof}
\leavevmode
\crev{We condition} on $Q_n$ and apply \cref{lem:iso_proj_exp} with $M=TQ_n^{\frac{1}{2}}$ and $\Omega=Q_n^{-1}$. For \crev{a compact SVD} $T=USV^\top$ \crev{let} $M_0:=V^\top Q_nV$.
\crev{In~\eqref{eq:iso_PsiPhi} the singular vectors and singular values of $M$ enter only through the projection onto the row space of $M$ and the pseudoinverse of $M^\top M$. For $M=TQ_n^{\frac{1}{2}}$ these are}
\begin{align}
\begin{alignedat}{2}
&P_{\operatorname{row}(M)}=Q_n^{\frac{1}{2}}VM_0^{-1}V^\top Q_n^{\frac{1}{2}},\\
&(M^\top M)^\dagger=Q_n^{\frac{1}{2}}VM_0^{-1}S^{-2}M_0^{-1}V^\top Q_n^{\frac{1}{2}}.
\end{alignedat}
\label{eq:iso_rowproj}
\end{align}
\crev{Inserting~\eqref{eq:iso_rowproj} and $\Omega=Q_n^{-1}$ into~\eqref{eq:iso_PsiPhi} gives}
\begin{align}
\begin{alignedat}{2}
&\Psi(Q_n)=d\Tr Q_n^{-1}+a_\perp\Tr M_0^{-1},\\
&\Phi(Q_n,T)=a_\perp[b_\perp\Tr{(S^{-2}M_0^{-2})}+2\delta_Q\Tr{(S^{-2}M_0^{-1})}].
\end{alignedat}
\label{eq:iso_PsiPhi_Q}
\end{align}
The \crev{two formulas} in~\eqref{eq:iso_inv_moments} give
\begin{align}
v\E[\Psi(Q_n)]=A_n.
\label{eq:iso_EPsi}
\end{align}

\crev{For $\E[\Phi(Q_n,T)]$ we use that the distribution of $(M_0,\delta_Q)$ does not change when $V$ is replaced by $VO$ with $O\in O(d)$, which replaces $M_0$ by $O^\top M_0O$. The matrices $\E[M_0^{-2}]$ and $\E[\delta_QM_0^{-1}]$ therefore commute with every $O$ and are multiples of $I_d$. Hence}
\begin{align}
\E[\Phi(Q_n,T)]
= & ~\frac{a_\perp\Tr S^{-2}}{d}\crev{\E[b_\perp\Tr M_0^{-2}+2\delta_Q\Tr M_0^{-1}]}\notag\\*
= & ~c_n\sum_i\lambda_i^{-1}.
\annoteq{Use~\eqref{eq:iso_An_cn} \crev{and $\Tr S^{-2}=\sum_i\lambda_i^{-1}$}}
\label{eq:iso_EPhi}
\end{align}
\crev{Every $T$ in the setting of \cref{thm:iso_expected_risk} satisfies}
\begin{crevedit}
\begin{align}
\frac{\lambda_d}{\|Q_n^{-1}\|_{\mathrm{op}}}
\le\sigma_d(TQ_n^{\frac{1}{2}})^2
\le\lambda_d\|Q_n\|_{\mathrm{op}}.
\annoteq{$\sigma_d(XY)\le\sigma_d(X)\|Y\|_{\mathrm{op}}$ and $\sigma_d(T)^2=\lambda_d$}
\label{eq:iso_sigd}
\end{align}
\end{crevedit}%
\crev{The right side of~\eqref{eq:iso_weighted_exp} at $M=TQ_n^{\frac{1}{2}}$ and $\Omega=Q_n^{-1}$ has the expectation}
\begin{crevedit}
\begin{align*}
Cv^3\E[\frac{\|Q_n^{-1}\|_{\mathrm{op}}}{\sigma_d(M)^4}]
\le & ~C\frac{v^3}{\lambda_d^2}\E[\|Q_n^{-1}\|_{\mathrm{op}}^3]
\annot{First bound in~\eqref{eq:iso_sigd}}\\*
\le & ~C'\frac{v^3}{\lambda_d^2}.
\annot{The right side of~\eqref{eq:iso_inv_op} with $w=3$ decreases in $n$}
\end{align*}
\end{crevedit}%
\crev{Taking the expectation of~\eqref{eq:iso_weighted_exp} over $Q_n$ with~\eqref{eq:iso_EPsi} and~\eqref{eq:iso_EPhi} gives~\eqref{eq:iso_value_exp} with $C'$ in place of $C$ and} completes the proof.
\end{proof}

\crev{We insert~\eqref{eq:iso_value_exp} into~\eqref{eq:iso_rn} for a fixed spectrum with $\lambda_d>0$:}
\begin{crevedit}
\begin{align*}
\mathbb E_{\mathcal S}[\mathcal R_K(\widehat B_d)]-\mathcal R_K^\star(d)
=\frac{A_n}{K}+\frac{\sigma^4c_n}{n^2K}\sum_{i=1}^d\lambda_i^{-1}+O(n^{-3}).
\annot{$v=\frac{\sigma^2}{n}$}
\end{align*}
Substituting $c_n=3a_\perp b_\perp+O(n^{-1})$, $a_\perp=d(K-1)$, $b_\perp=D_x-d$ and $\lambda_i=\lambda_i(H_K)$ by~\eqref{eq:predictor_side_gram} gives
\begin{align}
\boxed{\mathbb E_{\mathcal S}[\mathcal R_K(\widehat B_d)]-\mathcal R_K^\star(d)=\frac{3d(K-1)(D_x-d)\sigma^4}{n^2K}\sum_{i=1}^d\frac{1}{\lambda_i(H_K)}+\frac{A_n}{K}+O(n^{-3}).}
\label{eq:iso_first_claim}
\end{align}
This is the first claim~\eqref{eq:iso_gap} of \cref{thm:iso_expected_risk}.
\end{crevedit}

\subsubsection{\texorpdfstring{\crev{Control the Interior}}{Control the Interior}}
\label{pf:iso_interior_proof}
\crev{This section proves the second claim of \cref{thm:iso_expected_risk} in Regime~1 ($\lambda_d\ge\alpha$). We bound the second derivatives of the error of the expansion~\eqref{eq:iso_value_exp} in the spectrum. Then $r_n$ is strictly convex for large $n$ and has its minimum at the flat spectrum (\cref{thm:iso_interior}).}

\begin{wholeblock}
\begin{lemma}[\crev{The flat spectrum is the unique minimizer when $\lambda_d\ge\alpha$}]
\leavevmode\label{thm:iso_interior}%
\crev{In the setting of \cref{thm:iso_expected_risk}, write $r_n(\lambda)$ for $r_n(T)$ at any $T$ with spectrum $\lambda=(\lambda_1,\ldots,\lambda_d)$. Fix $0<\alpha<\frac{\tau}{d}$ and let $\lambda_{\mathrm{flat}}:=(\frac{\tau}{d},\ldots,\frac{\tau}{d})$.}
\crev{There is a finite $N$ depending only on $m,p,d,\tau,\sigma,\alpha$ such that for every $n\ge N$ the unique minimizer of $r_n$ over the truncated simplex $\{\lambda:\lambda_i\ge\alpha\text{ for all }i,\ \sum_i\lambda_i=\tau\}$ is $\lambda_{\mathrm{flat}}$.}
\end{lemma}
\end{wholeblock}

\begin{proof}
\leavevmode
\begin{crevedit}
We prove that for some finite $C,N$ depending only on $m,p,d,\tau,\sigma,\alpha$, every $n\ge N$ and every $\lambda$ in the truncated simplex satisfy
\begin{align}
r_n(\lambda)=A_n+v^2c_n\sum_{i=1}^d\lambda_i^{-1}+e_n(\lambda),\quad
\text{where}\quad \|\nabla^2e_n(\lambda)\|_{\mathrm{op}}\le Cn^{-3}.
\label{eq:iso_expansion}
\end{align}
Here $\nabla^2$ is the Hessian in $\lambda\in(0,\infty)^d$.
\end{crevedit}

\crev{Step~1 bounds the remainder of the expansion~\eqref{eq:iso_weighted_exp} and its derivatives of order at most two. Step~2 takes the expectation over $Q_n$ and proves~\eqref{eq:iso_expansion}. Step~3 shows with~\eqref{eq:iso_expansion} that $r_n$ is strictly convex on the truncated simplex and has its minimum at $\lambda_{\mathrm{flat}}$.}
\paragraph{\crev{Step 1: Expand the Gaussian Average of the Loss with Two Derivatives.}}
\begin{crevedit}
We need the expansion~\eqref{eq:iso_weighted_exp} together with its derivatives of order at most two in $M$. Fix $\Omega\succ0$ and a rank-$d$ matrix $M$ with $h=\sigma_d(M)$. For an input $X$ and a signal $N$ let
\begin{align*}
f(X,N):=\|(\Pi(X)-N)\Omega^{\frac{1}{2}}\|_F^2,\quad
\bar f_v(Y,N):=\E[f(Y+\sqrt vG,N)].
\end{align*}
The expected loss in~\eqref{eq:iso_weighted_exp} is $\bar f_v(M,M)$, and we take the derivatives in $Y$ and $N$. Let $\Delta$ be the Laplacian in the first argument, the sum of second derivatives over the entries of $X$. Let $\mathcal R:=\bar f_v-f-\frac{v}{2}\Delta f-\frac{v^2}{8}\Delta^2f$. For $j+\ell\le2$ we claim that at $Y=N=M$
\begin{align}
\|\nabla_Y^j\nabla_N^\ell\mathcal R\|
\le C\|\Omega\|_{\mathrm{op}}\frac{v^3}{h^{4+j+\ell}}.
\label{eq:iso_smooth}
\end{align}
We prove~\eqref{eq:iso_smooth} in three parts.

\emph{Bounds on the loss.} The loss $f$ is quadratic in $N$. For $\ell=2$ its derivative does not depend on $X$ and the left side of~\eqref{eq:iso_smooth} is zero. For $\ell\le1$ let $g:=\nabla_N^\ell f(\cdot,M)$ and $a:=2-\ell$. The function $g$ has degree $a$ in $\Pi(X)-M$. Near $M$ we bound its derivatives by~\eqref{eq:iso_deriv}. Far from $M$ we use~\eqref{eq:iso_feas}:
\begin{align}
&\|\nabla^sg(M+H)\|\le C\|\Omega\|_{\mathrm{op}}h^{a-s}\quad\text{for }s\le8\text{ and }\|H\|_F<\frac{h}{4},\label{eq:iso_g_near}\\*
&\|g(M+H)\|\le4\|\Omega\|_{\mathrm{op}}\|H\|_F^a\quad\text{for every }H.\label{eq:iso_g_far}
\end{align}
\emph{Taylor polynomial.} Let $P$ be the Taylor polynomial of $g$ at $M$ of degree $5+j$. By~\eqref{eq:iso_g_near} and~\eqref{eq:iso_g_far} the map $H\mapsto g(M+H)$ satisfies~\eqref{eq:iso_taylor_hyp}, and~\eqref{eq:iso_taylor_all} with $q=6+j$ gives
\begin{align}
\|g(M+H)-P(H)\|\le C\|\Omega\|_{\mathrm{op}}h^{a-6-j}\|H\|_F^{6+j}
\quad\text{for every }H.
\label{eq:iso_gP}
\end{align}
\emph{Exact average.} We use two identities for the Gaussian average of a function $\varphi$ on $\R^{m\times p}$:
\begin{align}
& ~\nabla_Y^j\E[\varphi(Y+\sqrt vG)]=v^{-\frac{j}{2}}\E[\varphi(Y+\sqrt vG)\,q_j(G)],
\annoteq{Differentiate the Gaussian density}
\label{eq:iso_gauss_deriv}\\*
& ~\E[\varphi(Y+\sqrt vG)]=\sum_{t\ge0}\frac{v^t}{2^tt!}\Delta^t\varphi(Y),
\annoteq{Expand $\varphi$ at $Y$ and average with~\citep{isserlis1918formula}}
\label{eq:iso_gauss_poly}
\end{align}
where $q_j(G)$ is a polynomial of degree $j$ in $G$. The identity~\eqref{eq:iso_gauss_deriv} holds for every $\varphi$ of polynomial growth and~\eqref{eq:iso_gauss_poly} holds for every polynomial $\varphi$. We apply~\eqref{eq:iso_gauss_deriv} to $g$ at $Y=M$, insert~\eqref{eq:iso_gP} and apply both identities to $P$ at zero:
\begin{align*}
& ~\nabla_Y^j\E[g(Y+\sqrt vG)]\big|_{Y=M}\\*
= & ~v^{-\frac{j}{2}}\E[g(M+\sqrt vG)\,q_j(G)]
\annot{Use~\eqref{eq:iso_gauss_deriv} for $g$}\\*
= & ~v^{-\frac{j}{2}}\E[P(\sqrt vG)\,q_j(G)]+O(\|\Omega\|_{\mathrm{op}}h^{a-6-j}v^3)
\annot{Insert~\eqref{eq:iso_gP}}\\*
= & ~\nabla^j\sum_{t\ge0}\frac{v^t}{2^tt!}\Delta^tP(0)+O(\|\Omega\|_{\mathrm{op}}h^{a-6-j}v^3)
\annot{Use~\eqref{eq:iso_gauss_deriv} and~\eqref{eq:iso_gauss_poly} for $P$}\\*
= & ~\nabla^j\sum_{t=0}^{2}\frac{v^t}{2^tt!}\Delta^tg(M)+O(\|\Omega\|_{\mathrm{op}}h^{a-6-j}v^3).
\annot{$P$ has degree $5+j$ and the derivatives of $g$ at $M$}
\end{align*}
This proves~\eqref{eq:iso_smooth} because $a-6-j=-4-j-\ell$.
\end{crevedit}

\paragraph{Step 2: Integrate the Remainder and Its Derivatives.}
\begin{crevedit}
We need the bound on $\nabla^2e_n$ in~\eqref{eq:iso_expansion}. Fix $U,V$ and let $T(\lambda):=U\operatorname{diag}(\sqrt{\lambda_i})V^\top$ for $\lambda$ in the box $\{\lambda:\frac{\alpha}{2}<\lambda_i<2\tau\text{ for all }i\}$. The box contains the truncated simplex. Let $M(\lambda):=T(\lambda)Q_n^{\frac{1}{2}}$ and $\Omega=Q_n^{-1}$, so that $r_n(\lambda)=\E[\bar f_v(M(\lambda),M(\lambda))]$ by~\eqref{eq:iso_rep}.

We express $e_n(\lambda)$ through $\mathcal R$ at $Y=N=M(\lambda)$:
\begin{align}
\E[\mathcal R(M(\lambda),M(\lambda))]
= & ~r_n(\lambda)-\E[\frac{v}{2}\Delta f+\frac{v^2}{8}\Delta^2f]
\annot{$f(M,M)=0$ for every $M$}\\*
= & ~r_n(\lambda)-\E[v\Psi+v^2\Phi]
\annot{Compare the coefficients of $v$ and $v^2$ in~\eqref{eq:iso_weighted_exp} and~\eqref{eq:iso_smooth}}\\*
= & ~r_n(\lambda)-A_n-v^2c_n\sum_i\lambda_i^{-1}
\annot{Insert~\eqref{eq:iso_EPsi} and~\eqref{eq:iso_EPhi}}\\*
= & ~e_n(\lambda).
\annoteq{Definition of $e_n$ in~\eqref{eq:iso_expansion}}
\label{eq:iso_en}
\end{align}

For every $\lambda$ in the box and every invertible $Q_n$, \eqref{eq:iso_sigd} at $T(\lambda)$ and the derivatives of $\sqrt{\lambda_i}$ give
\begin{align}
\sigma_d(M(\lambda))^2\ge\frac{\alpha}{2}\|Q_n^{-1}\|_{\mathrm{op}}^{-1},\quad
\|\partial_\lambda^\gamma M(\lambda)\|_F\le C\|Q_n\|_{\mathrm{op}}^{\frac{1}{2}}\quad\text{for }1\le|\gamma|\le2.
\label{eq:iso_Mlambda}
\end{align}
The chain rule with~\eqref{eq:iso_smooth} and~\eqref{eq:iso_Mlambda} gives
\begin{align}
\max_{|\gamma|\le2}|\partial_\lambda^\gamma\mathcal R(M(\lambda),M(\lambda))|
\le & ~Cv^3\|Q_n^{-1}\|_{\mathrm{op}}(1+\|Q_n\|_{\mathrm{op}})\sum_{j+\ell\le2}\sigma_d(M(\lambda))^{-4-j-\ell}
\annot{Chain rule with $\|\Omega\|_{\mathrm{op}}=\|Q_n^{-1}\|_{\mathrm{op}}$}\\*
\le & ~C'v^3(1+\|Q_n\|_{\mathrm{op}})(1+\|Q_n^{-1}\|_{\mathrm{op}}^4).
\annoteq{Insert the first bound in~\eqref{eq:iso_Mlambda}}
\label{eq:iso_dR_lambda}
\end{align}
We take the expectation of~\eqref{eq:iso_dR_lambda} for $n>p+15$ and every $\lambda$ in the box:
\begin{align*}
& ~\E[\|Q_n\|_{\mathrm{op}}^2]\le\E[(\Tr Q_n)^2]=p^2+\frac{2p}{n},
\annot{$n\Tr Q_n$ has the $\chi^2_{np}$ distribution}\\*
& ~\sup_{n>p+15}\E[\|Q_n^{-1}\|_{\mathrm{op}}^8]<\infty
\annot{The right side of~\eqref{eq:iso_inv_op} with $w=8$ decreases in $n$}\\*
\implies & ~\E[\max_{|\gamma|\le2}|\partial_\lambda^\gamma\mathcal R(M(\lambda),M(\lambda))|]\le C''v^3
\annot{Apply Cauchy-Schwarz to~\eqref{eq:iso_dR_lambda}}\\*
\implies & ~\|\nabla^2e_n(\lambda)\|_{\mathrm{op}}\le dC''v^3.
\annot{Differentiate~\eqref{eq:iso_en} twice by dominated convergence}
\end{align*}
\end{crevedit}%
This proves the $O(n^{-3})$ bound in~\eqref{eq:iso_expansion} \crev{because $v=\frac{\sigma^2}{n}$}.

\paragraph{Step 3: Use Curvature to Locate the Minimum.}
\crev{We need that $\lambda_{\mathrm{flat}}$ is the unique minimizer of $r_n$ on the truncated simplex. By~\eqref{eq:iso_expansion} and $0<\lambda_i\le\tau$, the Hessian of $r_n$ on the truncated simplex satisfies}
\begin{align*}
\nabla^2r_n(\lambda)
\succeq & ~(\frac{2v^2c_n}{\tau^3}-Cn^{-3})I_d.
\end{align*}
\crev{The right side is positive definite for all sufficiently large $n$ because $v^2c_n$ is of order $n^{-2}$. Hence $r_n$ is strictly convex on the truncated simplex.}

\crev{The function $r_n$ is symmetric in $\lambda$. Its gradient at $\lambda_{\mathrm{flat}}$ therefore has equal entries and vanishes in every direction that keeps $\sum_i\lambda_i=\tau$.}
\crev{Strict convexity makes $\lambda_{\mathrm{flat}}$ the unique minimizer.}
This completes the proof.
\end{proof}

\subsubsection{\texorpdfstring{\crev{Eigenvalues on the Noise Scale}}{Eigenvalues on the Noise Scale}}
\label{pf:iso_boundary}
\crev{This section proves the lower bound that Regime~3 ($\lambda_d<Lv$) of the proof of \cref{thm:iso_expected_risk} uses.}
\crev{We divide~\eqref{eq:iso_rep} by $v$. The result contains the truncation error of $\frac{1}{\sqrt v}TQ_n^{\frac{1}{2}}+G$ at rank $d$, and the $d$-th singular value of $\frac{1}{\sqrt v}TQ_n^{\frac{1}{2}}$ is bounded in Regime~3.}
\crev{\Cref{thm:iso_residual} bounds this truncation error below.}

For a deterministic \crev{matrix} $M\crev{\in\R^{m\times p}}$ \crev{and} a standard Gaussian matrix \crev{$G\in\R^{m\times p}$, let}
\begin{align}
\crev{R_d(M):=\E[\|[M+G]_d-M\|_F^2]}.
\label{eq:iso_hq}
\end{align}
\begin{wholeblock}
\begin{lemma}[\crev{The risk $R_d(M)$ exceeds $d(m+p-d)$ by a uniform margin when $\sigma_d(M)\le L$}]
\leavevmode\label{thm:iso_residual}%
Let $1\le\crev{d}<\min(\crev{m,p})$ \crev{and $L\ge0$. There is $\delta_L>0$, depending only on $m$, $p$, $d$ and $L$, such that} for every $M\in\R^{\crev{m\times p}}$ of rank at most \crev{$d$} \crev{with $\sigma_d(M)\le L$,}
\begin{align}
\crev{R_d(M)\ge d(m+p-d)+\delta_L}.
\label{eq:iso_strict}
\end{align}
\end{lemma}
\end{wholeblock}

\begin{proof}
\leavevmode\par\nobreak\vspace{1.5ex plus 0.5ex minus 0.2ex}\csname @nobreaktrue\endcsname
\begin{crevedit}
\paragraph{Step 1: Split the Risk at the Discarded Part.}
We need $R_d(M)$ in terms of the part of $M+G$ that the truncation discards. Let $Y:=M+G$ and $D(X):=X-[X]_d$.

We expand $R_d(M)$ in~\eqref{eq:iso_hq}:
\begin{align}
& ~R_d(M)-d(m+p-d)\notag\\*
= & ~a_\perp b_\perp-\E[\|D(Y)\|_F^2]+2\E[\langle M,D(Y)\rangle_F].
\annoteq{Use $\langle[Y]_d,D(Y)\rangle_F=0$}
\label{eq:iso_Rq_split}
\end{align}
Steps~2 and~3 bound the right side of~\eqref{eq:iso_Rq_split} below.

\paragraph{Step 2: Flip the Sign of the Discarded Part.}
We need $\E[\langle M,D(Y)\rangle_F]\ge0$ for every $M$. Let $X\in\R^{m\times p}$ be a standard Gaussian matrix with singular value decomposition $X=\sum_is_iu_iv_i^\top$ and let $F_X:=2\sum_{i\le d}u_iu_i^\top-I$. Let $\Theta$ be a Haar orthogonal $m\times m$ matrix independent of $X$. We write $\overset{d}{=}$ for equality in distribution. The pair $([X]_d,D(X))$ keeps its distribution when $D(X)$ changes sign:
\begin{align}
([X]_d,D(X))
\overset{d}{=} & ~([\Theta X]_d,D(\Theta X))
\annot{$\Theta X$ has the distribution of $X$}\\*
\overset{d}{=} & ~([\Theta F_XX]_d,D(\Theta F_XX))
\annot{Given $X$, the matrix $\Theta F_X$ is Haar like $\Theta$}\\*
= & ~([\Theta X]_d,-D(\Theta X))
\annot{$F_XX=[X]_d-D(X)$}\\*
\overset{d}{=} & ~([X]_d,-D(X)).
\annoteq{$\Theta X$ has the distribution of $X$}
\label{eq:iso_flip}
\end{align}
We change measure from $Y$ to $X$ with $\xi:=\langle M,[X]_d\rangle_F$ and $\eta:=\langle M,D(X)\rangle_F$:
\begin{align}
\E[\langle M,D(Y)\rangle_F]
= & ~e^{-\frac{1}{2}\|M\|_F^2}\E[\eta e^{\xi+\eta}]
\annot{$Y$ has density $\exp(\xi+\eta-\frac{1}{2}\|M\|_F^2)$ relative to $X$}\\*
= & ~e^{-\frac{1}{2}\|M\|_F^2}\E[e^\xi\eta\sinh\eta]\ge0.
\annoteq{Average with $(\xi,-\eta)$ by~\eqref{eq:iso_flip}}
\label{eq:iso_cross}
\end{align}
\par\end{crevedit}

\paragraph{\crev{Step 3: Bound the Discarded Energy Uniformly over $\sigma_d(M)\le L$.}}
\begin{crevedit}
We need $\E[\|D(Y)\|_F^2]\le a_\perp b_\perp-\delta_L$ when $\operatorname{rank}M\le d$ and $\sigma_d(M)\le L$. We rotate the input coordinates to a right singular basis of $M$. Column $d$ of $M$ then has norm $\sigma_d(M)$ and the columns after it vanish. Let $Y_a$ hold the first $d-1$ columns of $Y$ and $Y_b$ the other $b_\perp+1$.

Let $P_a$ be the projection onto the column space of $Y_a$. Almost surely $I-P_a=WW^\top$ for some $W\in\R^{m\times(a_\perp+1)}$ with orthonormal columns. Let $H:=W^\top Y_b\in\R^{(a_\perp+1)\times(b_\perp+1)}$ and let $P_1$ be the projection onto the first column of $H$. We bound $\|D(Y)\|_F^2$ by the residual of the fit $P_aY+[0,W[H]_1]$ of rank at most $d$:
\begin{align}
\|D(Y)\|_F^2
\le & ~\|Y-P_aY-[0,W[H]_1]\|_F^2
\annot{$[Y]_d$ is the best fit of rank at most $d$}\\*
= & ~\|H-[H]_1\|_F^2
\annot{$(I-P_a)Y=[0,WH]$ and $W$ has orthonormal columns}\\*
= & ~\|(I-P_1)H\|_F^2-\Gamma(H).
\annoteq{$\Gamma(H):=\sigma_1(H)^2-\|P_1H\|_F^2\ge0$}
\label{eq:iso_fit}
\end{align}
Given $Y_a$, the matrix $H$ has the distribution of $Z_0+\mu e_1^\top$ with $Z_0$ standard Gaussian and $\mu:=W^\top Me_d$. We bound $\mu$ and take the expectation of the two terms of~\eqref{eq:iso_fit} given $Y_a$:
\begin{align}
& ~\|\mu\|\le\|Me_d\|=\sigma_d(M)\le L,
\annot{$W$ has orthonormal columns}\\
& ~\E[\|(I-P_1)H\|_F^2\mid Y_a]\notag\\*
= & ~a_\perp b_\perp,
\annoteq{$He_2,\ldots,He_{b_\perp+1}$ are standard Gaussian and independent of $P_1$}
\label{eq:iso_resid}\\
& ~\E[\Gamma(H)\mid Y_a]\notag\\*
= & ~e^{-\frac{1}{2}\|\mu\|^2}\E[\Gamma(Z_0)e^{\mu^\top Z_0e_1}]
\annot{$H$ has density $\exp(\mu^\top Z_0e_1-\frac{1}{2}\|\mu\|^2)$ relative to $Z_0$}\\*
= & ~e^{-\frac{1}{2}\|\mu\|^2}\E[\Gamma(Z_0)\cosh(\mu^\top Z_0e_1)]
\annot{Average with $-Z_0$ and use $\Gamma(-Z_0)=\Gamma(Z_0)$}\\*
\ge & ~e^{-\frac{1}{2}L^2}\E[\Gamma(Z_0)]
\annot{Use $\cosh\ge1$, $\Gamma\ge0$ and $\|\mu\|\le L$}\\*
=: & ~\delta_L.
\label{eq:iso_gain}
\end{align}
At the rectangular diagonal matrix with entries $1$ and $2$ we have $\Gamma=2^2-1^2=3$, which uses $a_\perp,b_\perp\ge1$. The function $\Gamma$ is continuous there, so $\Gamma>0$ on an open set and $\delta_L>0$.

We take the expectation of~\eqref{eq:iso_fit}:
\begin{align}
\E[\|D(Y)\|_F^2]\le a_\perp b_\perp-\delta_L.
\annoteq{Insert~\eqref{eq:iso_resid} and~\eqref{eq:iso_gain}}
\label{eq:iso_energy}
\end{align}
Inserting~\eqref{eq:iso_cross} and~\eqref{eq:iso_energy} into~\eqref{eq:iso_Rq_split} gives~\eqref{eq:iso_strict} and {\color{black}completes the proof.}
\end{crevedit}
\end{proof}

\subsubsection{\texorpdfstring{\crev{One Threshold for All Nonnegative Spectra}}{One Threshold for All Nonnegative Spectra}}
\label{pf:iso_threshold}
\begin{proof}[Proof of \cref{thm:iso_expected_risk}]
\leavevmode
\begin{crevedit}
We prove the second claim of \cref{thm:iso_expected_risk}. Let $T$ be nonflat of rank at most $d$ with $\sum_i\lambda_i=\tau$, and let $g_n(T):=r_n(T)-r_n(T_{\mathrm{flat}})$. Fix $0<\alpha<\frac{\tau}{2d^2}$. We choose a constant $L$ in Regime~2 and prove $g_n(T)>0$ in three regimes of $\lambda_d$.

\paragraph{Regime 1: $\lambda_d\ge\alpha$.}
The spectrum lies in the truncated simplex of \cref{thm:iso_interior}. Hence $g_n(T)>0$ for every $n\ge N$ of that lemma.

\paragraph{Regime 2: $Lv\le\lambda_d<\alpha$.}
Here $T$ has rank $d$, so~\eqref{eq:iso_value_exp} holds at $T$ and at $T_{\mathrm{flat}}$. Subtracting the two cancels $A_n$, and multiplying by $\frac{\lambda_d}{v^2}$ gives
\begin{align*}
\frac{\lambda_dg_n(T)}{v^2}
\ge & ~c_n\lambda_d(\sum_i\lambda_i^{-1}-\frac{d^2}{\tau})-C\frac{v}{\lambda_d}-C\frac{d^2}{\tau^2}v\lambda_d
\annot{The right side of~\eqref{eq:iso_value_exp} at $T$ and at $T_{\mathrm{flat}}$}\\*
\ge & ~\frac{c_n}{2}-\frac{C}{L}-C\frac{d^2}{\tau^2}v\alpha.
\annot{Use $\lambda_d\sum_i\lambda_i^{-1}\ge1$ and $Lv\le\lambda_d<\alpha<\frac{\tau}{2d^2}$}
\end{align*}
Fix $L$ with $\frac{C}{L}<a_\perp b_\perp$. The right side then exceeds $\frac{a_\perp b_\perp}{4}$ for all sufficiently large $n$ because $c_n$ tends to $3a_\perp b_\perp$ and $v$ tends to zero. Hence $g_n(T)>0$.

\paragraph{Regime 3: $\lambda_d<Lv$.}
This regime includes $\lambda_d=0$. We bound $r_n(T)$ below with \cref{thm:iso_residual}. Let $M_v:=\frac{1}{\sqrt v}TQ_n^{\frac{1}{2}}$ and let $\mathcal A$ be the event $\frac{1}{2}\le\|Q_n\|_{\mathrm{op}}\le2$. The matrix $M_v$ has rank at most $d$, and on $\mathcal A$ the second bound in~\eqref{eq:iso_sigd} gives $\sigma_d(M_v)^2\le\|Q_n\|_{\mathrm{op}}\frac{\lambda_d}{v}<2L$. Then
\begin{align}
\frac{r_n(T)}{v}
= & ~\E[\|([M_v+G]_d-M_v)Q_n^{-\frac{1}{2}}\|_F^2]
\annot{Divide~\eqref{eq:iso_rep} by $v$}\\*
\ge & ~\E[\frac{\|[M_v+G]_d-M_v\|_F^2}{\|Q_n\|_{\mathrm{op}}}]
\annot{The smallest eigenvalue of $Q_n^{-1}$ is $\|Q_n\|_{\mathrm{op}}^{-1}$}\\*
\ge & ~\E[\mathbf 1_{\mathcal A}\frac{R_d(M_v)}{\|Q_n\|_{\mathrm{op}}}]
\annot{Restrict to $\mathcal A$ and average over $G$ given $Q_n$}\\*
\ge & ~(k+\delta_{\sqrt{2L}})\E[\frac{\mathbf 1_{\mathcal A}}{\|Q_n\|_{\mathrm{op}}}].
\annoteq{Apply \cref{thm:iso_residual}, where $d(m+p-d)=k$}
\label{eq:iso_regime3}
\end{align}
The last expectation does not depend on $T$ and tends to one because $Q_n$ converges to $I_p$ in probability and the integrand is at most $2$. At flatness, $\frac{r_n(T_{\mathrm{flat}})}{v}$ tends to $k$ by~\eqref{eq:iso_value_exp} because $nA_n$ tends to $k\sigma^2$. Hence $g_n(T)>0$ for all sufficiently large $n$.

The three regimes cover every nonflat spectrum with $\sum_i\lambda_i=\tau$. Let $N(d,K,D_x,\tau,\sigma)$ be the largest of the three thresholds. Then
\begin{align}
r_n(T)>r_n(T_{\mathrm{flat}})\quad\text{for every nonflat spectrum with }\sum_i\lambda_i=\tau\text{ and every }n\ge N.
\label{eq:iso_second_claim}
\end{align}
\end{crevedit}%
\crev{Equation~\eqref{eq:iso_second_claim} is the second claim of \cref{thm:iso_expected_risk} by~\eqref{eq:iso_rn}.}
\crev{With the first claim~\eqref{eq:iso_first_claim} this} completes the proof.
\end{proof}

\begin{grevedit}
\paragraph{Risk above the isotropic minimum.}
\leavevmode\phantomsection\label{pf:iso_fixed_rates}%
\crev{In the setting of \cref{thm:iso_expected_risk}, fix $T$ of rank $s\le d$.}
The oracle risk remains $m\sigma^2/K$, so by~\eqref{eq:iso_rn} the expected excess risk differs from its value at isotropy by $(r_n(T)-r_n(T_{\mathrm{flat}}))/K$.
\crev{For $s=d$ we subtract~\eqref{eq:iso_value_exp} at $T_{\mathrm{flat}}$ from~\eqref{eq:iso_value_exp} at $T$. The term $A_n$ cancels, so}
\begin{crevedit}
\begin{align}
\lim_{n\to\infty}n^2\{r_n(T)-r_n(T_{\mathrm{flat}})\}
=3a_\perp b_\perp\sigma^4(\sum_i\lambda_i^{-1}-\frac{d^2}{\tau}).
\annoteq{$c_n\to3a_\perp b_\perp$, $n^2v^2=\sigma^4$ and $n^2v^3\to0$}
\label{eq:iso_limit}
\end{align}
\end{crevedit}%
\crev{Cauchy-Schwarz applied to $(\sqrt{\lambda_i})_i$ and $(\frac{1}{\sqrt{\lambda_i}})_i$ gives $\tau\sum_i\lambda_i^{-1}\ge d^2$, with equality only at flatness.}
For $s=d$ and a nonflat spectrum, multiplying this difference by $n^2$ gives a strictly positive finite limit by~\eqref{eq:iso_limit}.
\crev{For $s<d$ we have $\lambda_d=0$, so $T$ lies in Regime~3 of the proof of \cref{thm:iso_expected_risk}, with the constant $L$ fixed there.}
At isotropy, $r_n(T_{\mathrm{flat}})/v\to k$ by~\eqref{eq:iso_value_exp}. Hence
\begin{align*}
\liminf_{n\to\infty}n\,\frac{r_n(T)-r_n(T_{\mathrm{flat}})}{K}
\ge & ~\frac{\sigma^2}{K}\crev{\delta_{\sqrt{2L}}}
\annot{\crev{Use~\eqref{eq:iso_regime3}} and $v=\sigma^2/n$}\\
> & ~0.
\annot{Apply \cref{thm:iso_residual}}
\end{align*}
\begin{crevedit}
For the matching upper bound, \eqref{eq:iso_feas} for $TQ_n^{\frac{1}{2}}$ before unwhitening in~\eqref{eq:iso_rep} gives
\begin{align}
{\color{black}\|\widehat B_d-T\|_F^2
\le4v\|G\|_F^2\|Q_n^{-1}\|_{\mathrm{op}}.}
\label{eq:iso_feasible}
\end{align}
We take the expectation:
\begin{align*}
r_n(T)
\le & ~4v\E[\|G\|_F^2]\E[\|Q_n^{-1}\|_{\mathrm{op}}]
\annot{$G$ and $Q_n$ are independent}\\*
= & ~O(n^{-1}).
\annot{Use~\eqref{eq:iso_inv_op} with $w=1$ and $v=\frac{\sigma^2}{n}$}
\end{align*}
The difference from isotropy is therefore of order exactly $n^{-1}$.
\end{crevedit}
\end{grevedit}
}
\end{keepblue}
\begin{keepblue}{
\providecommand{\Tr}{\operatorname{Tr}}
\subsection{Soft Spectral Balancing on a Fixed Task}
\label{sec:soft_balancing}
{
\crev{\Cref{thm:predictive_isotropy_opt,thm:iso_expected_risk}} fix the learner and \crev{compare tasks}. \crev{Here we fix the task $T$ and compare two estimators, the ERM and the ERM after its spectrum is balanced. We show that balancing lowers the expected excess risk when $T$ is close to predictive isotropy (\cref{thm:soft_balancing}).}

\paragraph{The Task and the \crev{Two} Estimators.}
Fix a rank-$d$ task $T=T_K$ before sampling, with $d,K\ge2$, $m=Kd$, $p=D_x>d$ and $\sigma>0$. As in \cref{pf:iso_expected_risk}, \crev{$Y_i=TZ_i+\epsilon_i$} with mutually independent \crev{$Z_i\sim N(0,I_p)$} and $\epsilon_i\sim N(0,\sigma^2I_m)$.

\crev{Let} $\lambda_1,\dots,\lambda_d$ \crev{be} the positive eigenvalues of $T^\top T$ and $\tau:=\|T\|_F^2$ their sum. \crev{We compare two estimators of $T$:}
\begin{enumerate}
\item \textbf{Unmodified ERM.}
We use the \crev{ERM} $\widehat B:=\widehat B_d$ from~\eqref{eq:raw_context_rrr_solution}.

\item \textbf{Soft spectral balancing.}
We damp the larger \crev{singular values} more, then restore the original norm. \crev{Let} $v:=\frac{\sigma^2}{n}$ \crev{with known $\sigma^2$}. For $B\ne0$, let $r_B:=\|B\|_F^2$ and \crev{let} $B=U\operatorname{diag}(s_i)V^\top$ \crev{be} its compact SVD, with $s_i>0$. For fixed $c>0$ \crev{let} $t_B:=\frac{2cv}{r_B+v}$ and define $\widehat B_c^{\mathrm{bal}}:=\mathcal S_{c,v}(\widehat B)$ by
\begin{align}
\mathcal S_{c,v}(B):=\frac{\sqrt{r_B}}{\sqrt{\sum_i a_i^2}}\,U\operatorname{diag}(a_i)V^\top,\quad
\text{where}\quad a_i:=\frac{s_i}{\sqrt{1+\frac{t_Bs_i^2}{r_B}}}.
\label{eq:bal_operator}
\end{align}
\crev{Let} $\mathcal S_{c,v}(0):=0$. For $B\ne0$ we obtain the same result by normalizing $B(I_p+\frac{t_B}{r_B}B^\top B)^{-\frac{1}{2}}$ to norm $\sqrt{r_B}$.
\crev{This form does not depend on the choice of SVD when singular values coincide.}

\end{enumerate}

For any estimate $\widetilde B$, \crev{let} $\mathcal E_n(\widetilde B):=\E[\|\widetilde B-T\|_F^2]$ \crev{be} its coefficient risk. Subtracting the \crev{oracle risk $\mathcal R_K^\star(d)$} as in~\eqref{eq:iso_rn} gives the excess risk per target block:
\begin{align}
\E[\mathcal R_K(\widetilde B)]-\mathcal R_K^\star(d)
=\frac{\mathcal E_n(\widetilde B)}{K}.
\label{eq:bal_err}
\end{align}

}

\crev{\Cref{thm:soft_balancing} compares the coefficient risks of the two estimators at the strength $c_\ast$ in~\eqref{eq:bal_constants}.}

\begin{wholeblock}
\begin{theorem}[Fixed-task benefit of soft spectral balancing]
\leavevmode\label{thm:soft_balancing}%
\crev{With $k:=d(m+p-d)$ and $C_d:=d+1-\frac{2}{d}$, let}
\begin{crevedit}
\begin{align}
c_\ast:=\frac{(k-2)^2}{C_d},\quad
\zeta_0:=\frac{(k-2)^2}{2c_\ast(k+2)+c_\ast^2}.
\label{eq:bal_constants}
\end{align}
\end{crevedit}%
For each fixed rank-$d$ task $T$ in the \crev{setting of \cref{thm:iso_expected_risk}} satisfying
\begin{align}
\zeta(T):=\sum_{i=1}^d(\frac{\lambda_i}{\tau}-\frac{1}{d})^2<\zeta_0,
\label{eq:bal_region}
\end{align}
there is a finite $N(T,d,K,p,\sigma)$ such that for all $n\ge N$, \crev{the coefficient risks $\mathcal E_n(\widetilde B)=\E[\|\widetilde B-T\|_F^2]$ of soft spectral balancing~\eqref{eq:bal_operator} and the ERM satisfy}
\begin{align}
\mathcal E_n(\widehat B_{c_\ast}^{\mathrm{bal}})
<\mathcal E_n(\widehat B).
\label{eq:bal_order}
\end{align}
\end{theorem}
\end{wholeblock}

\begin{proof}
\leavevmode
For \crev{the rule $F_v:=\mathcal S_{c,v}$}, \crev{let} $E_n:=\widehat B-T$ \crev{be} the fitting error and $\Delta_n:=F_v(\widehat B)-\widehat B$ the change in the fit. Expanding the error of the corrected fit around $E_n$ gives
\begin{align}
\mathcal E_n(F_v(\widehat B))-\mathcal E_n(\widehat B)
= & ~2\E[\langle E_n,\Delta_n\rangle_F]+\E[\|\Delta_n\|_F^2].
\label{eq:bal_split}
\end{align}
\crev{We compute the right side of~\eqref{eq:bal_split} to order $v^2$ in four steps:}
\begin{itemize}
\item \crev{Step~1 proves the three facts~\eqref{eq:bal_mom}, \eqref{eq:bal_mean} and~\eqref{eq:bal_limit} about $E_n$ that Step~2 uses.}
\item \crev{Step~2 writes the rule as $F_v(B)=B-v\alpha(B)+O(v^2)$ and expresses the right side of~\eqref{eq:bal_split} through $\alpha(T)$ and $D\alpha(T)$ in~\eqref{eq:bal_local}.}
\item \crev{Step~3 finds $\alpha$ for balancing, evaluates~\eqref{eq:bal_local} and obtains~\eqref{eq:bal_signed}.}
\item \crev{Step~4 shows that the coefficient of $v^2$ in~\eqref{eq:bal_signed} is negative at $c=c_\ast$ when~\eqref{eq:bal_region} holds.}
\end{itemize}
\paragraph{Step 1: Obtain the Error Moments in the Test Metric.}
\crev{We need three facts about the error $E_n$: a bound on its moments~\eqref{eq:bal_mom}, a bound on its mean~\eqref{eq:bal_mean} and the limit of $\frac{E_n}{\sqrt v}$~\eqref{eq:bal_limit}.}

By~\eqref{eq:iso_rep},
\begin{align}
E_n
= & ~([TQ_n^{\frac{1}{2}}+\sqrt vG]_d-TQ_n^{\frac{1}{2}})Q_n^{-\frac{1}{2}}.
\annoteq{Undo the sample whitening}
\label{eq:bal_En}
\end{align}

\emph{Moments.} \crev{By~\eqref{eq:iso_feasible} and the independence of $G$ and $Q_n$, for each fixed integer $j\ge1$,}
\begin{align}
\E[\|E_n\|_F^j]
\le & ~2^jv^{\frac{j}{2}}\E[\|G\|_F^j]\,
\E[\|Q_n^{-1}\|_{\mathrm{op}}^{\frac{j}{2}}]
\annot{\crev{Raise~\eqref{eq:iso_feasible} to the power $\frac{j}{2}$}}\\*
= & ~\crev{O(v^{\frac{j}{2}}).}
\annoteq{\crev{Use~\eqref{eq:iso_inv_op} with an integer $w\ge\frac{j}{2}$ for large $n$}}
\label{eq:bal_mom}
\end{align}

\emph{Mean.} \crev{We} condition on $Q_n$ and apply~\eqref{eq:bal_proj} with $M=TQ_n^{\frac{1}{2}}$ and $H=\sqrt vG$. \crev{Given $Q_n$, the matrix $M$ is fixed and $H$ is a centered Gaussian matrix:}
\begin{crevedit}
\begin{align*}
& ~\E[E_n\mid Q_n]\\*
= & ~\E[\mathcal P_M(H)+\mathcal Q_M(H)+J_M(H)\mid Q_n]\,Q_n^{-\frac{1}{2}}
\annot{Insert~\eqref{eq:bal_proj} in~\eqref{eq:bal_En}}\\*
= & ~\E[J_M(H)\mid Q_n]\,Q_n^{-\frac{1}{2}}.
\annot{$\mathcal P_M(H)$ is linear in $H$ and $\E[\mathcal Q_M(H)]=0$ by~\eqref{eq:iso_Qmean}}
\end{align*}
\end{crevedit}%

\crev{Let} $\lambda_+:=\min_i\lambda_i>0$. \crev{By~\eqref{eq:iso_sigd},} $\sigma_d(M)^2\ge\frac{\lambda_+}{\|Q_n^{-1}\|_{\mathrm{op}}}$. The \crev{bound on $J_M(H)$ in \cref{lem:iso_proj_exp}} now gives
\begin{align}
\|\E[E_n]\|_F
\le & ~\frac{Cv^{\frac{3}{2}}\E[\|G\|_F^3]}{\lambda_+}
\E[\|Q_n^{-1}\|_{\mathrm{op}}^{\frac{3}{2}}]
\annot{Apply the cubic remainder after unwhitening}\\*
= & ~\crev{O(v^{\frac{3}{2}}).}
\annoteq{\crev{Use \cref{lem:iso_inv_gram}}}
\label{eq:bal_mean}
\end{align}

\emph{Limit.} \crev{We keep the linear term of~\eqref{eq:bal_proj} and let $R_n$ be the remainder in}
\begin{align*}
E_n=\sqrt v\,\crev{L_n}+R_n\crev{,\quad L_n:=}\mathcal P_{TQ_n^{\frac{1}{2}}}(G)Q_n^{-\frac{1}{2}}.
\end{align*}
After unwhitening, the \crev{second bound in Part~1 of} \cref{lem:iso_proj_exp} gives
\begin{align*}
\|R_n\|_F
\le & ~\frac{Cv\|G\|_F^2\|Q_n^{-1}\|_{\mathrm{op}}}{\sqrt{\lambda_+}}.
\annot{Insert the signal bound and unwhiten}
\end{align*}
\crev{Squaring and taking expectations gives}
\begin{align}
\E[\|R_n\|_F^2]
\le & ~\crev{\frac{C^2v^2}{\lambda_+}\E[\|G\|_F^4]\,\E[\|Q_n^{-1}\|_{\mathrm{op}}^2]}
\annot{\crev{$G$ and $Q_n$ are independent}}\\*
= & ~O(v^2).
\annoteq{\crev{Use~\eqref{eq:iso_inv_op}}}
\label{eq:bal_linear}
\end{align}

\crev{We use the same $G$ for every $n$. The linear term $L_n$ has two properties:}
\begin{itemize}
\item \crev{$L_n$ converges to $\mathcal P_T(G)$ in probability, because $Q_n$ converges to $I_p$ and the projections $UU^\top$ and $VV^\top$ of $M=TQ_n^{\frac{1}{2}}$ in~\eqref{eq:bal_tangent} converge to those of $T$.}
\item \crev{$\E[\|L_n\|_F^4]\le\E[\|G\|_F^4]\,\E[\|Q_n^{-1}\|_{\mathrm{op}}^2]$, because $\|\mathcal P_M(H)\|_F\le\|H\|_F$ and $G$ is independent of $Q_n$. The right side is bounded by~\eqref{eq:iso_inv_op}.}
\end{itemize}
\crev{Convergence in probability with bounded fourth moments gives convergence in mean square. Hence}

\begin{crevedit}
\begin{align}
\E[\|\frac{E_n}{\sqrt v}-\mathcal P_T(G)\|_F^2]
\le & ~2\E[\|L_n-\mathcal P_T(G)\|_F^2]+\frac{2}{v}\E[\|R_n\|_F^2]
\annot{Insert $E_n=\sqrt v\,L_n+R_n$}\\*
\to & ~0.
\annoteq{Use~\eqref{eq:bal_linear}}
\label{eq:bal_limit}
\end{align}
\par\end{crevedit}

The constants \crev{in~\eqref{eq:bal_mom} and~\eqref{eq:bal_mean}} may depend on $T$, the dimensions and $j$.

\paragraph{Step 2: Contract the Local Correction with the Tangent Covariance.}
\crev{We \grev{compute} the right side of~\eqref{eq:bal_split} \grev{up} to order $v^2$.} \grev{Near $T$ the} rule \grev{has the form} $F_v(B)=B-v\alpha(B)+O(v^2)$, \grev{where the $O(v^2)$ is uniform and} $\alpha$ \grev{is} twice continuously differentiable.
\crev{We choose} $\rho>0$ \grev{such that on $\|B-T\|_F<\rho$} the expansion holds, $\|B\|_F$ \grev{is} bounded away from zero\grev{,} and $\alpha$ and its first two derivatives \grev{are} bounded.

\begin{crevedit}
Let $R_n^\alpha$ be the remainder in
\begin{align}
\Delta_n=-v\alpha(T)-vD\alpha(T)[E_n]+R_n^\alpha.
\label{eq:bal_Delta}
\end{align}
We bound $R_n^\alpha$ inside and outside the ball $\|E_n\|_F<\rho$:
\begin{align}
\|R_n^\alpha\|_F
\le & ~C_T(v^2+v\|E_n\|_F^2)
\annot{Expand $\alpha$ at $T$ for $\|E_n\|_F<\rho$}\\*
\|R_n^\alpha\|_F
\le & ~C_T(1+\|E_n\|_F)
\annot{Use $\|F_v(B)\|_F=\|B\|_F$ and $v\le1$ for $\|E_n\|_F\ge\rho$}\\*
\implies & ~\|R_n^\alpha\|_F\le C_T(v^2+\|E_n\|_F^4)
\annot{Use $2v\|E_n\|_F^2\le v^2+\|E_n\|_F^4$ and $\|E_n\|_F\ge\rho$}\\*
\implies & ~\E[\|R_n^\alpha\|_F^2]=O(v^4).
\annoteq{Square and use~\eqref{eq:bal_mom} with $j=8$}
\label{eq:bal_Ralpha}
\end{align}
\end{crevedit}

\begin{crevedit}
We insert~\eqref{eq:bal_Delta} into the two terms of~\eqref{eq:bal_split}:
\begin{align*}
\E[\|\Delta_n\|_F^2]
= & ~v^2\|\alpha(T)\|_F^2+O(v^{\frac{5}{2}}),
\annot{Use~\eqref{eq:bal_mom} and~\eqref{eq:bal_Ralpha}}\\
\E[\langle E_n,\Delta_n\rangle_F]
= & ~-v\langle\E[E_n],\alpha(T)\rangle_F
-v\E[\langle E_n,D\alpha(T)[E_n]\rangle_F]
+\E[\langle E_n,R_n^\alpha\rangle_F]\\*
= & ~-v\E[\langle E_n,D\alpha(T)[E_n]\rangle_F]+O(v^{\frac{5}{2}}).
\annot{Use~\eqref{eq:bal_mean}, \eqref{eq:bal_mom} and~\eqref{eq:bal_Ralpha}}
\end{align*}
\end{crevedit}

\crev{\grev{For} the remaining expectation \grev{we use} the limit~\eqref{eq:bal_limit}. The limit $\mathcal P_T(G)$ \grev{is} in the tangent space at $T$ \grev{(}the range of $\mathcal P_T$\grev{)}.} \grev{With} an orthonormal tangent basis $H_1,\ldots,H_k$, \crev{let}
\begin{align*}
&\operatorname{div}_T\alpha(T):=\sum_{j=1}^k\langle H_j,D\alpha(T)[H_j]\rangle_F.
\end{align*}
This trace of $\mathcal P_T D\alpha(T)$ on the tangent space is independent of the basis.
\crev{We extend} the tangent basis to an orthonormal basis \crev{$H_1,\ldots,H_{mp}$} of the matrix space. \crev{The coefficients of $G$ in this basis are independent $N(0,1)$ variables:}
\begin{crevedit}
\begin{align*}
\lim_{n\to\infty}\frac{\E[\langle E_n,D\alpha(T)[E_n]\rangle_F]}{v}
= & ~\E[\langle\mathcal P_T(G),D\alpha(T)[\mathcal P_T(G)]\rangle_F]
\annot{Use the limit~\eqref{eq:bal_limit}}\\*
= & ~\sum_{a=1}^{mp}\langle\mathcal P_T(H_a),D\alpha(T)[\mathcal P_T(H_a)]\rangle_F
\annot{Expand $G$ in the basis}\\*
= & ~\operatorname{div}_T\alpha(T).
\annot{$\mathcal P_T$ fixes $H_1,\ldots,H_k$ and annihilates the rest}
\end{align*}
\end{crevedit}%
\crev{Collecting the terms of order $v^2$ gives}
\begin{align}
\mathcal E_n(F_v(\widehat B))-\mathcal E_n(\widehat B)
=v^2\{\|\alpha(T)\|_F^2-2\operatorname{div}_T\alpha(T)\}+o(v^2).
\label{eq:bal_local}
\end{align}

\paragraph{Step 3: Evaluate the \crev{Correction Field}.}
\crev{\grev{For balancing, we find} $\alpha$ \grev{and then compute} $\|\alpha(T)\|_F^2$ and $\operatorname{div}_T\alpha(T)$ in~\eqref{eq:bal_local}. We \grev{start with the expansion of} $\mathcal S_{c,v}(B)$ to first order in $v$.}
For $B\ne0$, \crev{let} $\varrho(B):=\frac{\Tr\{(B^\top B)^2\}}{r_B}$. Before normalization, substituting $t_B=\frac{2cv}{r_B}+O(v^2)$ in~\eqref{eq:bal_operator} gives
\begin{align*}
a_i= & ~s_i-\frac{cv s_i^3}{r_B^2}+O(v^2).
\annot{Expand the inverse square root}
\end{align*}
The normalization \grev{uses} \crev{the sum of the $a_i^2$}:
\begin{align*}
\sum_i a_i^2= & ~r_B-\frac{2cv}{r_B}\varrho(B)+O(v^2).
\annot{Square and use $\sum_i s_i^4=r_B\varrho(B)$}
\end{align*}
Restoring the norm multiplies each \crev{singular value} by $1+\frac{cv\varrho(B)}{r_B^2}+O(v^2)$.
\crev{With $U\operatorname{diag}(s_i^3)V^\top=BB^\top B$ this gives}
\begin{align}
\mathcal S_{c,v}(B)=B-cv\,h(B)+O(v^2),\label{eq:bal_first_order}
\end{align}
where
\begin{align}
h(B):=\frac{BB^\top B-\varrho(B)B}{r_B^2}.\label{eq:bal_field}
\end{align}
The matrix \grev{form below}~\eqref{eq:bal_operator} is smooth near every nonzero $B$, even \grev{when some} singular values \grev{coincide}. \grev{So the} expansion is uniform near $T$\grev{, and we can use} Step~2 with $\alpha=c\,h$.

We now evaluate the two terms in~\eqref{eq:bal_local} at $T$. \crev{Let} $\pi_i:=\frac{\lambda_i}{\tau}$ \crev{be the share of direction $i$} and $u_j:=\sum_{i=1}^d\pi_i^j$.
In singular coordinates $h(T)$ is zero off the diagonal of the \crev{upper-left $d\times d$} block. Its diagonal entries there are $\frac{\sqrt{\lambda_i}(\lambda_i-\tau u_2)}{\tau^2}$, so
\begin{align}
\|h(T)\|_F^2
= & ~\frac{1}{\tau}\sum_i\pi_i(\pi_i-u_2)^2
\annot{Use $\lambda_i=\tau\pi_i$ and $\varrho(T)=\tau u_2$}\\*
= & ~\frac{V_T}{\tau},\qquad \crev{V_T:=u_3-u_2^2.}
\annoteq{Expand using $\sum_i\pi_i=1$ and $\sum_i\pi_i^2=u_2$}
\label{eq:bal_disp}
\end{align}

\crev{For the tangent trace let} $F(B):=BB^\top B$\crev{, so that $h(B)=\frac{F(B)}{r_B^2}-\frac{\varrho(B)}{r_B^2}B$}. Differentiating \crev{the} cubic term gives
\begin{align*}
DF(T)[H]
= & ~HT^\top T+TH^\top T+TT^\top H.
\annot{Differentiate each factor of $BB^\top B$}
\end{align*}
At $T=(S,0;0,0)$ the \crev{matrix units} $E_{ij}$ with $i\le d$ or $j\le d$ form a tangent basis. \crev{The trace of $DF(T)$ in this basis is}
\begin{crevedit}
\begin{align*}
\operatorname{div}_T F(T)
= & ~\sum_{i\le d\text{ or }j\le d}\langle E_{ij},DF(T)[E_{ij}]\rangle_F\\*
= & ~\sum_{i=1}^m\sum_{j=1}^p
\{(T^\top T)_{jj}+T_{ij}^2+(TT^\top)_{ii}\}
\annot{All three terms vanish for $i,j>d$}\\*
= & ~m\tau+\tau+p\tau.
\annot{Use $\|T\|_F^2=\tau$}
\end{align*}
\par\end{crevedit}
\begin{crevedit}
The factor $\frac{\varrho(B)}{r_B^2}$ has degree $-2$ in $B$ and $\mathcal P_T(T)=T$, so its derivative along $T$ is $-\frac{2\varrho(T)}{\tau^2}$. Differentiating the two terms of $h$ along the tangent basis gives
\begin{align}
\operatorname{div}_T h(T)
= & ~\frac{\operatorname{div}_T F(T)}{\tau^2}
-\frac{4\langle\mathcal P_T(T),F(T)\rangle_F}{\tau^3}
-\frac{(k-2)\varrho(T)}{\tau^2}
\annot{Product rule for both terms of $h$}\\*
= & ~\frac{m+p+1-4u_2-(k-2)u_2}{\tau}
\annot{Use $\langle T,F(T)\rangle_F=\tau\varrho(T)$ and $\varrho(T)=\tau u_2$}\\*
= & ~\frac{D_T}{\tau},\qquad D_T:=m+p+1-(k+2)u_2.
\label{eq:bal_div}
\end{align}
\par\end{crevedit}

For a fixed rank-$d$ task $T$ and fixed $c>0$, substitution \crev{of $\alpha=c\,h$, \eqref{eq:bal_disp} and~\eqref{eq:bal_div}} in~\eqref{eq:bal_local} gives
\begin{align}
&\mathcal E_n(\widehat B_c^{\mathrm{bal}})-\mathcal E_n(\widehat B)
=\frac{v^2}{\tau}\{c^2V_T-2cD_T\}+o(v^2).\label{eq:bal_signed}
\end{align}

\paragraph{Step 4: Choose \crev{the Strength} from Dimensions Alone.}
\crev{We need that the coefficient of $v^2$ in~\eqref{eq:bal_signed} is negative at $c=c_\ast$ when~\eqref{eq:bal_region} holds. We express $D_T$ in terms of $\zeta(T)$:}
\begin{align*}
D_T
= & ~m+p+1-\frac{k+2}{d}-(k+2)\zeta(T)\annot{Substitute $u_2=\frac{1}{d}+\zeta(T)$}\\*
= & ~C_d-(k+2)\zeta(T).
\annot{Use $k=d(m+p-d)$ and the definition of $C_d$}
\end{align*}
To bound \crev{$V_T$, we view it} as the variance of the values $\pi_i$ under weights $\pi_i$\crev{:}
\begin{align*}
V_T
= & ~\sum_i\pi_i(\pi_i-u_2)^2
\annot{Use the weighted variance from Step~3}\\*
\le & ~\sum_i\pi_i(\pi_i-\frac{1}{d})^2
\annot{The mean minimizes squared deviation}\\*
\le & ~\zeta(T).
\annot{Use $\pi_i\le1$ and \eqref{eq:bal_region}}
\end{align*}

\crev{We insert $D_T$ and the bound on $V_T$ in the coefficient of~\eqref{eq:bal_signed} at $c=c_\ast$:}
\begin{align*}
c_\ast^2V_T-2c_\ast D_T
= & ~c_\ast^2V_T-\crev{2}(k-2)^2+2c_\ast(k+2)\zeta(T)
\annot{Use $c_\ast C_d=(k-2)^2$}\\*
\le & ~-\crev{2}(k-2)^2+[c_\ast^2+2c_\ast(k+2)]\zeta(T)
\annot{Insert $V_T\le\zeta(T)$}\\*
< & ~0.
\annot{Apply $\zeta(T)<\zeta_0$ in \eqref{eq:bal_constants}}
\end{align*}
\crev{The comparison is} strict at order $v^2$. For this fixed $T$, take $N(T,d,K,p,\sigma)$ large enough that the $o(v^2)$ \crev{remainder preserves} the ordering~\eqref{eq:bal_order}.
This completes the proof.
\end{proof}

{

\vspace{4.4pt}
\paragraph{When Balancing Is Harmful.}
\crev{\Cref{thm:soft_balancing} needs a condition on the spectrum of $T$ because balancing raises the risk at some tasks. By~\eqref{eq:bal_signed}, for large $n$ balancing with a fixed $c>0$ has lower coefficient risk than the ERM when $cV_T<2D_T$ and higher when $cV_T>2D_T$. By~\eqref{eq:bal_div} we have $D_T<0$ when $u_2>\frac{m+p+1}{k+2}$, and then the second case holds for every $c>0$. This threshold is below one because $d\ge2$ and $m,p>d$.}

\paragraph{\crev{Relation to the Regularizer.}}
\crev{We relate balancing to the regularizer~\eqref{eq:predictive_isotropy_regularizer}.} To measure shape independently of scale, \crev{we} define for $B\ne0$
\begin{align}
\Upsilon_d(B):=\frac{\Tr\{(B^\top B)^2\}}{r_B^2}-\frac{1}{d}.
\label{eq:bal_conc}
\end{align}
\crev{Expanding the square in~\eqref{eq:bal_region} with $\sum_i\lambda_i=\tau$ gives $\zeta(T)=\Upsilon_d(T)$.}

\crev{Differentiating~\eqref{eq:bal_conc} gives}
\begin{align*}
\nabla\Upsilon_d(B)
= & ~\frac{4BB^\top B}{r_B^2}
-\frac{4\Tr\{(B^\top B)^2\}B}{r_B^3}
\annot{Use $\nabla r_B=2B$}\\*
= & ~4h(B)
\annot{Substitute $\varrho(B)$}\\*
\crev{\implies} & ~\crev{\mathcal S_{c,v}(B)=B-\frac{cv}{4}\nabla\Upsilon_d(B)+O(v^2).}
\annot{\crev{Insert $h(B)$ in~\eqref{eq:bal_first_order}}}
\end{align*}
\crev{Balancing is a gradient step on $\Upsilon_d$ to first order in $v$.}

\begin{crevedit}
The same score appears in the covariance penalty. Let $C_B$ be the $d\times d$ covariance of the prediction $BZ$ in the coordinates of its range, with eigenvalues $s_i^2$ padded with zeros to length $d$. Then
\begin{align*}
\|C_B-I_d\|_F^2
= & ~\sum_{i=1}^d(s_i^2-1)^2
\\
= & ~r_B^2\,\Upsilon_d(B)+\frac{(r_B-d)^2}{d}.
\annot{Split $s_i^2-1=(s_i^2-\frac{r_B}{d})+(\frac{r_B}{d}-1)$}
\end{align*}
At $r_B=d$, the covariance part of the moment-matching term~\eqref{eq:moment_matching} therefore equals $\Upsilon_d(B)$.
\end{crevedit}

\paragraph{Relation to Spectral Risk Calculus.}
The displacement and divergence in~\eqref{eq:bal_local} have counterparts in Stein's risk identity~\citep[Proposition~3.1, Section~4]{candes2013unbiased}. Spectral risk estimates also allow the change in one singular value to depend on the others~\citep[Sections~1.2 and~2]{bigot2017generalized}.

Here the estimator comes from a regression on a random design. The calculation differs from measuring fitted-response degrees of freedom in reduced-rank regression~\citep[Theorems~5.2-5.3]{mukherjee2015degrees} or shrinking a Gaussian mean under Schatten norms~\citep[Section~2]{li2024matrix}.
}
}
\end{keepblue}

\subsection{Proof of Gauge Invariance}
\label{pf:gauge_invariance}
\begin{proof}[Proof of \cref{lem:gauge_invariance}]
\red{Almost surely,}
\begin{align*}
  \red{F_G(\Lambda_G(Z))}
  = & ~\red{U_KS_K\,G^{-1}\bigl(G(V_K^\top\widetilde Z)\bigr)}\\
  = & ~\red{U_KS_KV_K^\top\widetilde Z}
  \annot{$G^{-1}$ inverts $G$ almost everywhere on the support of $V_K^\top\widetilde Z$}\\
  = & ~\red{T_K\widetilde Z=P_K,}
  \annot{Use the compact SVD $T_K=U_KS_KV_K^\top$}
\end{align*}
\red{which does not depend on $G$.}
\end{proof}

\subsection{Proof of Covariance Isotropy Subsumption}
\label{pf:thm_3.27_cov}
\begin{proof}[Proof of \cref{thm:subsumes_cov_isotropy}]
By \cref{lem:gauge_invariance}, $\Lambda_G(Z) = G V_K^\top \Sigma_{ZZ}^{-1/2} Z$, so
\begin{align*}
    \mathrm{Cov}(\Lambda_G(Z))
    = & ~G V_K^\top \Sigma_{ZZ}^{-1/2}\, \Sigma_{ZZ}\, \Sigma_{ZZ}^{-1/2} V_K G^\top
    \annot{$\operatorname{Cov}(Z)=\Sigma_{ZZ}$ because $\mathbb E[Z]=0$}\\
    = & ~G V_K^\top V_K G^\top\\
    = & ~G G^\top
    \annot{$V_K^\top V_K = I_d$ from the SVD}\\
    = & ~I_d.
    \annot{$G$ is orthogonal}
\end{align*}
\end{proof}

\subsection{Proof of Gaussian Isotropy Subsumption}
\label{pf:subsumes_gaussian_isotropy}
\begin{proof}[Proof of \cref{thm:subsumes_gaussian_isotropy}]
\color{markred}
We take $G^\star$ to be the optimal transport map from the distribution of $V_K^\top\widetilde Z$ to $N(0,I_d)$ and check that it is a gauge in the sense of \cref{lem:gauge_invariance}.

Let $\mu\coloneqq\mathcal L(V_K^\top\widetilde Z)$ and $\gamma\coloneqq N(0,I_d)$.
Brenier's theorem~\citep{villani2009optimal} needs $\mu$ to be absolutely continuous and $\mu,\gamma$ to have finite second moments. Absolute continuity holds by assumption, $\gamma$ is Gaussian, and
\begin{align*}
\mathbb E\bigl[V_K^\top\widetilde Z\widetilde Z^\top V_K\bigr]
= & ~V_K^\top\Sigma_{ZZ}^{-1/2}\,\mathbb E[ZZ^\top]\,\Sigma_{ZZ}^{-1/2}V_K
\annot{Use $\widetilde Z=\Sigma_{ZZ}^{-1/2}Z$}\\
= & ~V_K^\top V_K=I_d.
\annot{Use $\mathbb E[ZZ^\top]=\Sigma_{ZZ}$}
\end{align*}
The theorem then gives a convex function $\varphi$ whose gradient, defined $\mu$-almost everywhere, pushes $\mu$ forward to $\gamma$.
Let $G^\star\coloneqq\nabla\varphi$ where $\varphi$ is differentiable and $G^\star\coloneqq0$ elsewhere. This map is Borel measurable.

Since $\gamma$ is also absolutely continuous, the gradient of the convex conjugate $\varphi^*$ pushes $\gamma$ back to $\mu$ and inverts $G^\star$,
\begin{align*}
\nabla\varphi^*\bigl(G^\star(x)\bigr)=x
\qquad\text{for $\mu$-almost every } x.
\end{align*}
By \cref{lem:gauge_invariance}, $F_{G^\star}\circ\Lambda_{G^\star}$ then realizes $P_K$, and
\begin{align*}
\Lambda_{G^\star}(Z)=G^\star\bigl(V_K^\top\widetilde Z\bigr)\sim G^\star_\#\mu=\gamma=N(0,I_d).
\end{align*}
\end{proof}

\subsection{Proof of Linear Gaussian Gauge}
\label{pf:cor_3.24_linear}
\begin{proof}[Proof of \cref{cor:linear_gauss}]
If $Z\sim N(0,\Sigma_{ZZ})$, then $\widetilde Z=\Sigma_{ZZ}^{-1/2}Z\sim N(0,I_{D_x})$, and $\Lambda_IZ=V_K^\top\widetilde Z$ is Gaussian with mean zero and covariance
\begin{align*}
V_K^\top I_{D_x}V_K=I_d.
\annot{The rows of $V_K^\top$ are orthonormal}
\end{align*}
So $G^\star=I$ in \cref{thm:subsumes_gaussian_isotropy}, which gives the linear pair $(\Lambda_I,F_I)$.
\end{proof}

\subsection{\texorpdfstring{\green{Proof of Isotropy under Weight Decay}}{Proof of Isotropy under Weight Decay}}
\label{pf:weight_decay_isotropy}
\begin{proof}[Proof of \cref{prop:weight_decay_isotropy}]
\color{markgreen}
We first show that
\begin{align*}
\lambda_i\bigl(\mathrm{Cov}(AZ)\bigr)=\sigma_i(W\widetilde A),\qquad i=1,\dots,d.
\end{align*}
Let $M\coloneqq W\widetilde A$. The loss and $\mathcal R$ in~\eqref{eq:weight_decayed_erm} depend on $(W,\widetilde A)$ only through $M$, so the objective is
\begin{align*}
F(W\widetilde A)+\frac\beta2\bigl(\|W\|_F^2+\|\widetilde A\|_F^2\bigr),
\qquad
F(M)\coloneqq\frac{1}{nK}\sum_{i=1}^n\|Y_i-M\widetilde Z_i\|^2+\mathcal R(M).
\end{align*}
Let $G\coloneqq\nabla F(M)$. By the chain rule, a stationary point satisfies
\begin{align*}
G\widetilde A^\top+\beta W=0,\qquad W^\top G+\beta\widetilde A=0.
\end{align*}
Multiplying the first identity by $W^\top$ on the left and the second by $\widetilde A^\top$ on the right gives
\begin{align*}
W^\top G\widetilde A^\top+\beta W^\top W=0,\qquad W^\top G\widetilde A^\top+\beta\widetilde A\widetilde A^\top=0.
\end{align*}
Hence
\begin{align*}
W^\top W
= & ~\widetilde A\widetilde A^\top
\annot{Subtract the two identities and use $\beta>0$}\\
= & ~A\Sigma_{ZZ}A^\top
\annot{Use $\widetilde A=A\Sigma_{ZZ}^{1/2}$}\\
= & ~\mathrm{Cov}(AZ),
\annot{Use $\mathbb E[Z]=0$}
\end{align*}
and for $i=1,\dots,d$,
\begin{align*}
\sigma_i(M)^2
= & ~\lambda_i\bigl(\widetilde A^\top W^\top W\widetilde A\bigr)
=\lambda_i\bigl((\widetilde A^\top\widetilde A)^2\bigr)
\annot{Use $W^\top W=\widetilde A\widetilde A^\top$}\\
= & ~\lambda_i\bigl(\widetilde A^\top\widetilde A\bigr)^2
\annot{$\widetilde A^\top\widetilde A\succeq0$}\\
= & ~\lambda_i\bigl(\widetilde A\widetilde A^\top\bigr)^2
=\lambda_i\bigl(\mathrm{Cov}(AZ)\bigr)^2.
\annot{$\widetilde A^\top\widetilde A$ and $\widetilde A\widetilde A^\top$ share their nonzero eigenvalues}
\end{align*}
Taking square roots of these nonnegative numbers gives the claim, so
\begin{align*}
\mathrm{Cov}(AZ)=sI_d
\iff & ~\lambda_i\bigl(\mathrm{Cov}(AZ)\bigr)=s\text{ for all }i
\annot{$\mathrm{Cov}(AZ)$ is symmetric}\\
\iff & ~\sigma_i(W\widetilde A)=s\text{ for all }i.
\end{align*}

For the Gaussian claim, let $Q\coloneqq U^\top W$. The vector $U^\top WAZ$ lies in $\mathbb R^{\operatorname{rank}(W)}$ and has distribution $N(0,I_d)$, so $\operatorname{rank}(W)=d$. The $d\times d$ matrix $Q$ is then invertible, since
\begin{align*}
\operatorname{rank}(Q)=\operatorname{rank}(U^\top W)=\operatorname{rank}(W)=d.
\annot{$U^\top$ is injective on $\operatorname{col}(W)$}
\end{align*}
Let $C\coloneqq\mathrm{Cov}(AZ)$. Then
\begin{align*}
Q^\top Q
= & ~W^\top UU^\top W=W^\top W=C,
\annot{$UU^\top$ projects onto $\operatorname{col}(W)$}\\
QCQ^\top
= & ~\mathrm{Cov}\bigl(U^\top WAZ\bigr)=I_d,
\annot{Use $U^\top WAZ\sim N(0,I_d)$}
\end{align*}
so
\begin{align*}
C
= & ~Q^{-1}Q^{-\top}
\annot{Solve $QCQ^\top=I_d$}\\
= & ~\bigl(Q^\top Q\bigr)^{-1}=C^{-1}.
\annot{Use $Q^\top Q=C$}
\end{align*}
Thus $C^2=I_d$, and $C\succeq0$ forces $C=I_d$. Finally,
\begin{align*}
AZ
= & ~Q^\top QAZ
\annot{$Q^\top Q=C=I_d$}\\
= & ~Q^\top\bigl(U^\top WAZ\bigr)\sim N(0,I_d).
\annot{$Q$ is orthogonal, and $U^\top WAZ\sim N(0,I_d)$}
\end{align*}
\end{proof}

\section{Additional Experimental Details}
\label{app:experimental-details}

\paragraph{Visualization.}
We plot finite-sample estimates as solid curves and population predictions as dashed curves, with standard-error bands.
In \cref{fig:bottleneck}(c), values below $10^{-4}$ are floored for display.

\subsection{Synthetic Experiment Details}
\label{app:synthetic-experimental-details}

\paragraph{Synthetic generator.}
We draw data from a linear-Gaussian model.
With a signal $s\sim N(0,I_{r_\star})$, the context and the $k$th target are
\[
z = C s + \sigma_z \epsilon_z,
\qquad
y_k = a_k^\top s + \sigma_y \epsilon_k,
\]
where $C\in\mathbb R^{D_x\times r_\star}$ is random with orthonormal columns, $a_k\in\mathbb R^{r_\star}$ is the $k$th target direction, and the noise terms are independent standard Gaussians.
\Cref{tab:appendix-configs} lists the sample sizes, dimensions, and noise level of each experiment.
For $Z=z$ and the stacked targets $Y=A_Ks+\sigma_y\epsilon\in\mathbb R^K$, where $A_K=[a_1,\ldots,a_K]^\top$, the whitened map in~\eqref{eq:raw_context_rrr_objects} is
\begin{crevedit}
\begin{align*}
T_K
= & ~\Sigma_{YZ}\Sigma_{ZZ}^{-1/2}
\\
= & ~A_KC^\top(CC^\top+\sigma_z^2I)^{-1/2}
\annot{$\Sigma_{YZ}=A_KC^\top$ and $\Sigma_{ZZ}=CC^\top+\sigma_z^2I$}
\\
= & ~(1+\sigma_z^2)^{-1/2}A_KC^\top.
\annot{$C^\top\Sigma_{ZZ}=(1+\sigma_z^2)C^\top$}
\end{align*}
\end{crevedit}%
Hence $r_{\mathrm{pop}}(K)=\rank(A_K)$, and $H_K=T_K^\top T_K=CA_K^\top A_KC^\top/(1+\sigma_z^2)$ has the nonzero eigenvalues of $A_K^\top A_K/(1+\sigma_z^2)$ because $C^\top C=I$.

\begin{figure}[t]
    \centering
    \includegraphics[width=\linewidth]{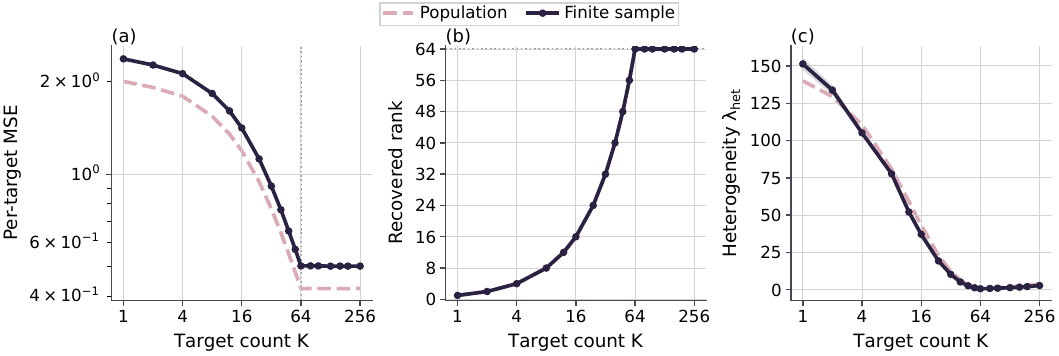}
    \caption{\small \red{\textbf{Rank saturation (\cref{prop:rank_growth,cor:saturation}).}} Complementary targets reduce
    per-target MSE and increase recovered rank until predictive rank
    saturates.}
    \label{fig:k-saturation}
\end{figure}

\begin{figure}[t]
    \centering
    \includegraphics[width=\linewidth]{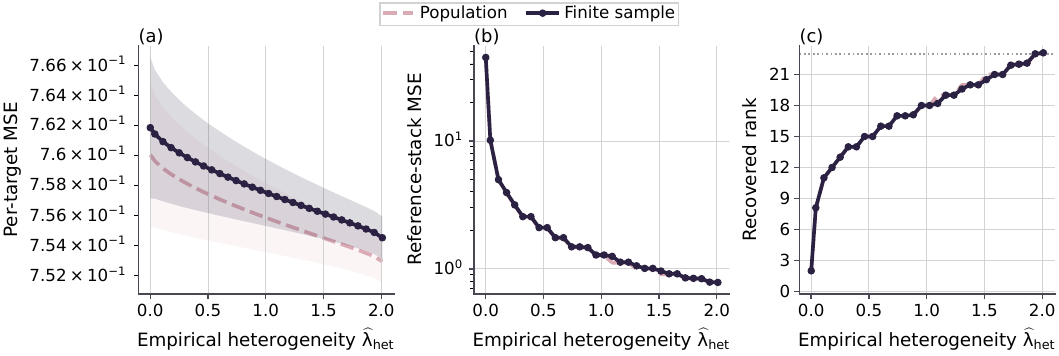}
    \caption{\small \red{\textbf{Target heterogeneity (\cref{prop:heterogeneity_identifiability}).}
    As $\widehat\lambda_{\mathrm{het}}$ grows, the model recovers more signal directions, and a linear probe on a fixed target stack improves sharply.
    Per-target MSE on the training targets barely changes, since they depend mainly on the recovered directions.
    }}
    \label{fig:heterogeneity}
\end{figure}

\begin{figure}[t]
    \centering
    \includegraphics[width=\linewidth]{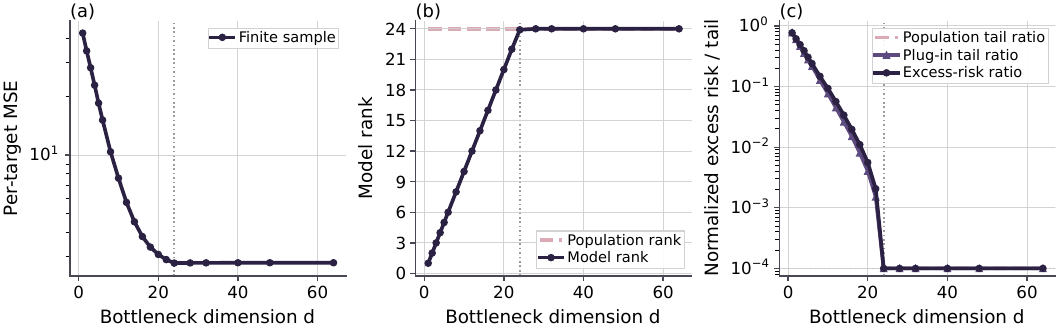}
    \caption{\small \red{\textbf{Embedding bottleneck (\cref{lem:rank_Br,prop:capacity_lower_bound}).}
    The recovered rank follows $\min\{d,r_\star\}$ and the \green{risk above} OLS matches the spectral tail, so the per-target MSE stops improving once the tail vanishes at $d=r_\star$ (dotted).}}
    \label{fig:bottleneck}
\end{figure}

\paragraph{Target stacks.}
In the saturation and bottleneck experiments (\cref{fig:k-saturation,fig:bottleneck}), the target stack is complementary (\cref{prop:rank_growth}) and progressively covers the $r_\star$ signal directions.
In the heterogeneity experiment (\cref{fig:heterogeneity}), \red{each target direction mixes a shared direction with its own basis direction, and a parameter $\alpha\in(0,1]$ controls the weight on the latter, moving the stack from nearly redundant ($\alpha\to0$) to complementary ($\alpha=1$).}
We plot against the measured value of $\lambda_{\mathrm{het}}$ (\cref{def:heterogeneity}).

\begin{figure}[t]
    \centering
    \includegraphics[width=\linewidth]{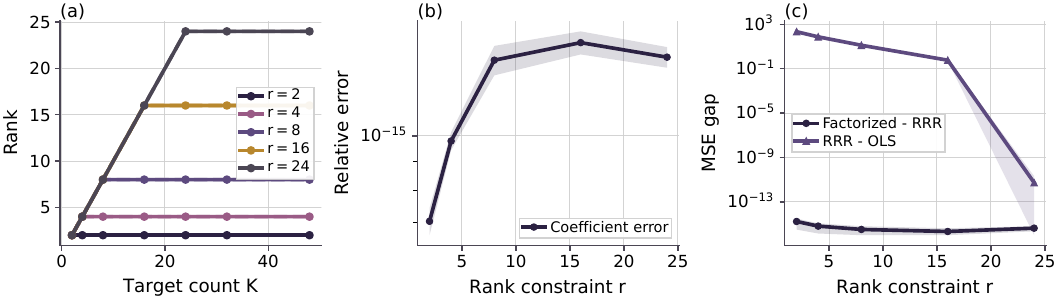}
    \caption{\small \red{\textbf{Reduction to RRR (\cref{prop:jepa_rrr,lem:rank_Br}).}} \red{Panel (a) shows that the rank of the closed-form RRR coefficient equals $\min\{r,\rank(T_K)\}$ (\cref{lem:rank_Br}) at every plotted $r$ and $K$.} Panels (b,c) show that an explicit $WA$ factorization reproduces the RRR coefficient and loss up to roundoff.}
    \label{fig:reduction-diagnostics}
\end{figure}

\paragraph{Models and baselines.}
\red{By \cref{prop:jepa_rrr}, the population and learned JEPA predictors are $B_d^\star$ and $\widehat B_d$ in~\eqref{eq:raw_context_rrr_solution}.}
The baseline is unrestricted OLS, $B^{\mathrm{raw}}_{\mathrm{OLS}}$ in~\eqref{eq:raw_context_rrr_objects}, which has no bottleneck (\cref{prop:capacity_lower_bound}).
\red{\Cref{fig:reduction-diagnostics} checks \cref{prop:jepa_rrr,lem:rank_Br}.}

\paragraph{Metrics.}
Test MSE is averaged over targets, matching $\mathcal R_K$ in~\eqref{eq:raw_context_loss}.
Recovered rank is the number of singular values of the learned predictor above $0.05$ times the largest.
Subspace error is $\|\sin\Theta(\calV_{K,d},\widehat{\calV}_{K,d})\|_{\mathrm{op}}$ for \red{the top-$d$ right singular subspaces of $T_K$ and $\widehat T_K$} (\cref{prop:heterogeneity_identifiability}).
Reference-stack MSE is the test MSE of a linear probe from the learned embedding to a fixed target stack shared by all conditions, so unlike $\mathcal R_K$ it is comparable across target stacks.

\begin{table}[t]
\centering
\small
\caption{\small {Synthetic experiment configurations.}}
\label{tab:appendix-configs}
\begin{tabular}{lccccccc}
\hline
Experiment & $n_{\mathrm{train}}$ & $n_{\mathrm{test}}$ & $D_x$ & $r_\star$ & $K$ & $d$ & \grev{$(\sigma_z,\sigma_y)$} \\
\hline
$K$ saturation & $1024$ & $8192$ & $160$ & $64$ & sweep & $64$ & $\grev{(0.12,}\,0.12\grev{)}$ \\
Heterogeneity & $32768$ & $8192$ & $64$ & $24$ & $48$ & $24$ & $\grev{(0.10,}\,0.10\grev{)}$ \\
Bottleneck & $128$ & $8192$ & $64$ & $24$ & $48$ & sweep & $\grev{(0.16,}\,0.16\grev{)}$ \\
{Oracle inequality} & {sweep} & \red{--} & {$80$} & {$32$} & {$64$} & {$16$} & {$\grev{(0.25,}\,0.25\grev{)}$} \\
Post-saturation & \red{$2^{25}$} & \red{--} & $160$ & $64$ & sweep & $64$ & $\grev{(0.25,}\,0.25\grev{)}$ \\
Predictive isotropy & $1024$ & \grev{--} & $64$ & \grev{$64$} & $24$ & $24$ & $\grev{(0,}\,0.25\grev{)}$ \\
Gauge factorization & $8192$ & $8192$ & $64$ & $24$ & $24$ & $24$ & $\grev{(0.25,}\,0.25\grev{)}$ \\
\hline
\end{tabular}
\end{table}

\begin{figure}[t]
    \centering
    \includegraphics[width=\linewidth]{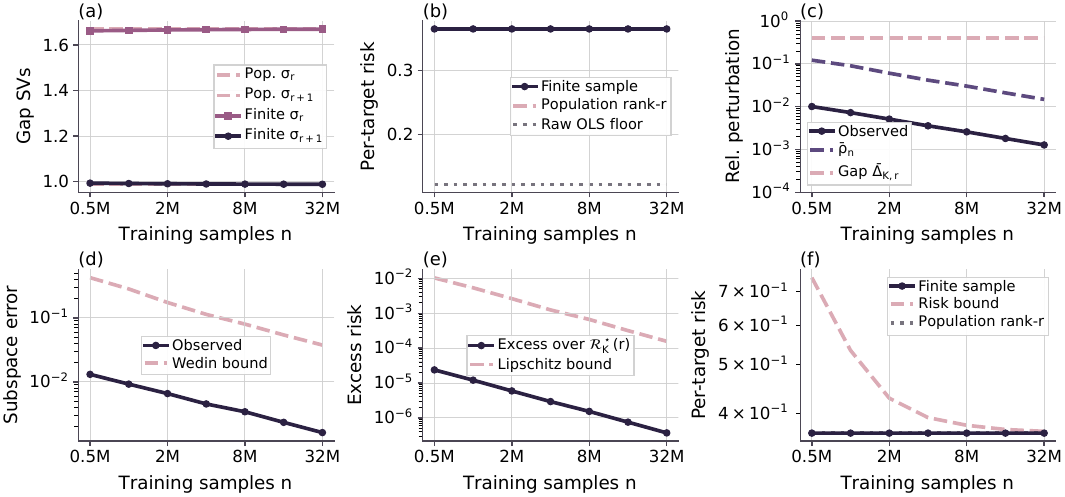}
    \caption{\small \red{\textbf{Oracle inequality with an active spectral tail ($r=16<r_\star=32$).}
    The \green{population} risk stays below the bound of \cref{thm:unified_risk_decomposition} \red{on every run} and approaches the rank-$r$ \red{oracle} risk $\mathcal R_K^\star(r)$.
    Against the training size $n$: (a) population and finite-sample singular values at ranks $r$ and $r+1$, (b) \red{population risk} with $\mathcal R_K^\star(r)$ and the OLS floor, (c) relative perturbation with \red{the effective noise level $\bar\rho_n$} and the gap $\bar\Delta_{K,r}$, (d) subspace error and the Wedin bound, (e) excess risk over $\mathcal R_K^\star(r)$ and its Lipschitz bound (\cref{lem:lipschitz_excess_risk}), and (f) \green{population} risk between $\mathcal R_K^\star(r)$ and the bound.}
    }
\label{fig:unified-risk}
\end{figure}

\begin{figure}[t]
    \centering
    \includegraphics[width=\linewidth]{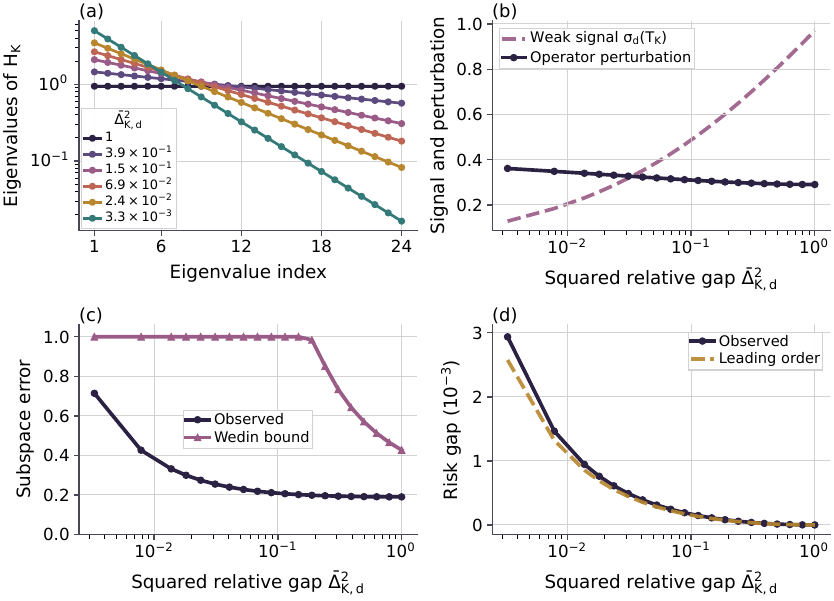}
    \caption{\small \red{\textbf{Predictive isotropy (\cref{lem:predictive_isotropy}, \cref{thm:predictive_isotropy_opt} \grev{and \cref{thm:iso_expected_risk}}).}
    At fixed rank and trace, a flatter spectrum of $H_K$ raises $\sigma_d(T_K)$\grev{, improves} subspace recovery and lowers \grev{the expected excess risk}.
    \grev{The panels show (a) eigenvalues} of $H_K$ for selected $\grev{\bar\Delta_{K,d}^2}$
    \grev{and, against} $\grev{\bar\Delta_{K,d}^2}$, (b) $\sigma_d(T_K)$ and $\|\widehat T_K\grev{\widehat F^{1/2}}-T_K\|_{\mathrm{op}}$, (c) subspace error and \grev{its} bound (\cref{prop:heterogeneity_identifiability}), \grev{and (d) expected excess risk above the isotropic minimum and its leading-order prediction~\eqref{eq:iso_gap}}.}}
    \label{fig:predictive-isotropy}
\end{figure}

\paragraph{Heterogeneity.}
\Cref{fig:predictive-isotropy}~(c) tests the bound of \cref{prop:heterogeneity_identifiability}, because $\sigma_d(T_K)^2=\lambda_{\mathrm{het}}$ there.

\paragraph{Embedding bottleneck.}
We sweep $d$ with the target stack fixed.
Panel~(c) of \cref{fig:bottleneck} plots the spectral tail $\sum_{j>d}\sigma_j(T_K)^2$ of \cref{prop:capacity_lower_bound}, its plug-in version from $\widehat T_K$, and the rank-$d$ estimator's excess test MSE over OLS.
All three are divided by $\sum_j\sigma_j(T_K)^2$.

\paragraph{Oracle inequality.}
\red{
\Cref{fig:unified-risk} tests \cref{thm:unified_risk_decomposition} at $r=d=16<r_\star=32$, so the spectral tail is active (it is zero in \cref{fig:post-saturation}).
\red{We sweep $n_{\mathrm{train}}\in\{2^{19},2^{20},\ldots,2^{25}\}$ over ten seeds. We draw the sample second moments of $(Z,Y)$ exactly from their Wishart distribution and compute every risk in closed form.}
\red{At each $n$ we set $\rho_n$ and $\varepsilon_n$ in~\eqref{eq:relative_perturbation_event} to the largest values of $\|\widehat T_K-T_K\|_{\mathrm{op}}/\|T_K\|_{\mathrm{op}}$ and $\|\widehat F-I\|_{\mathrm{op}}$ over seeds.}
Panel~(c) shows $\bar\rho_n<\bar\Delta_{K,r}$ over the sweep, as \cref{ass:gap_compatible_perturbation} requires.
\red{The excess of the population risk over $\mathcal R_K^\star(r)$ falls as $1/n$.}
}

\paragraph{Post-saturation conditioning.}
\red{\Cref{fig:post-saturation} tests \cref{prop:post_saturation_risk}.}
The stack has full rank from $K^\star=d=64$ onward, with
\[
\lambda_i\bigl(A_{K^\star}^\top A_{K^\star}\bigr)=0.02^{(i-1)/63}\quad(i=1,\ldots,64),
\qquad
A_{K+1}^\top A_{K+1}=A_K^\top A_K+0.1\,q_Kq_K^\top,
\]
where $q_K$ is the unit eigenvector of the smallest eigenvalue of $A_K^\top A_K$. Thus $\grev{\bar\Delta_{K,d}^2}$ starts at $0.02$ and rises \grev{across the plotted values of $K$}.
We fix $n=2^{25}$ and use the same samples for every $K$.
We set $\rho_n$ and $\varepsilon_n$ as for \cref{fig:unified-risk}.
\red{\grev{Panel~(c) shows that $r_{\mathrm{eff}}(H_K)$ rises from $16.30$ to $60.65$ as $K$ increases from $64$ to $512$.}
\grev{Over the same range, mean excess risk falls by a factor of $2.11$.}
Both \cref{fig:unified-risk,fig:post-saturation} evaluate every bound with the theory's constants and no calibration.}

\paragraph{Predictive isotropy.}
\Cref{fig:predictive-isotropy} tests \cref{lem:predictive_isotropy}, \cref{thm:predictive_isotropy_opt} \grev{and \cref{thm:iso_expected_risk}} at fixed rank and trace.
\grev{To test \cref{thm:iso_expected_risk} in panel~(d), we set $r_\star=D_x$ and $\sigma_z=0$, and we group the $Kd$ scalar targets into $K$ blocks of dimension $d$.}
\grev{With these choices, $C$ is orthogonal, the context is $Z\sim N(0,I_{D_x})$, and $T_K=A_KC^\top$.}
We give $A_K^\top A_K$ the \grev{$d$ nonzero} eigenvalues $\rho^{i-1}$ ($i=1,\ldots,d$), scaled to a fixed sum \grev{$\tau=384/17$}, so $\grev{\bar\Delta_{K,d}^2}=\rho^{d-1}$.
We use 20 values of $\rho$ in $[0.78,1]$, so $\grev{\bar\Delta_{K,d}^2}$ runs from $0.78^{23}=3.3\times10^{-3}$ to $1$.

Panel~(a) plots the \grev{nonzero} eigenvalues of $H_K$, \red{which are the nonzero covariance eigenvalues of $P_K=T_K\widetilde Z$} in \cref{lem:predictive_isotropy}.

\grev{Panels~(b) and~(c) use the sample-whitened estimate $\widehat T_K\widehat F^{1/2}$ of \cref{lem:erm_sample_whitening}.}
\grev{Let $\eta:=\|\widehat T_K\widehat F^{1/2}-T_K\|_{\mathrm{op}}$.}
\grev{Panel~(b) plots $\sigma_d(T_K)$ and $\eta$.}
Panel~(c) compares the subspace error with the \grev{clipped} bound of \cref{prop:heterogeneity_identifiability},
\[
\grev{\begin{cases}
\dfrac{\eta}{\sigma_d(T_K)-\eta} & \text{if } 2\eta<\sigma_d(T_K),\\[4pt]
1 & \text{otherwise.}
\end{cases}}
\]
Panel~(d) \grev{compares the expected excess risk above the isotropic minimum with its leading-order prediction from~\eqref{eq:iso_gap},}
\[
\grev{\frac{3d(K-1)(D_x-d)\sigma^4}{n^2 K}
\left(\sum_{i=1}^d\frac{1}{\lambda_i(H_K)}-\frac{d^2}{\tau}\right).}
\]
\grev{In each draw, we fit the ERM for every spectrum using the same contexts and noise.}
\grev{We compute $\|\widehat B_d-T_K\|_F^2/K$ for each fit and subtract its value at the flat spectrum.}
\grev{We plot the mean difference over $128$ independent draws with bands of one standard error.}

\begin{figure}[t]
    \centering
    \includegraphics[width=\linewidth]{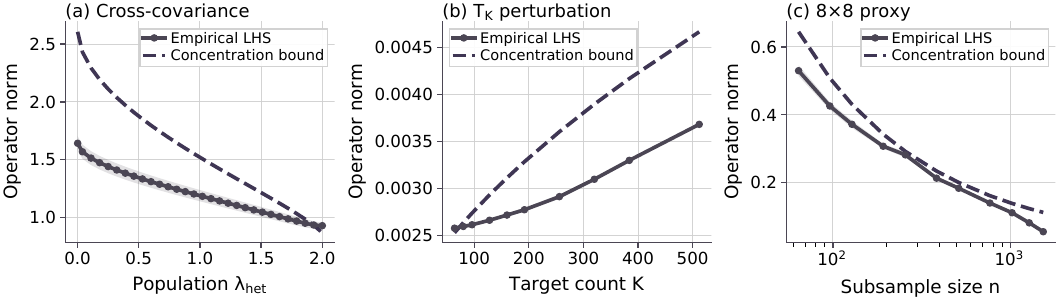}
    \caption{\small \red{\textbf{Concentration bounds (\cref{lem:concentration}).}
    With a calibrated constant, each bound follows the trend of its perturbation on (a) the heterogeneity sweep, (b) the post-saturation window, and (c) $8\times8$ digit halves.
    }}
    \label{fig:concentration-lemmas}
\end{figure}

\paragraph{{Concentration and perturbation diagnostics.}}
\crev{\Cref{fig:concentration-lemmas} checks the concentration bounds.}
\crev{Panel~(a) tests the bound on $\|\widehat\Sigma_{YZ}-\Sigma_{YZ}\|_{\mathrm{op}}$ in \cref{lem:concentration} on the heterogeneity sweep.}
\crev{Panel~(b) tests the analogous bound for $\|\widehat T_K-T_K\|_{\mathrm{op}}$,}
\[
\widehat C_{0.9}\|T_K\|_{\mathrm{op}}
\left(\sqrt{\frac{r_{\grev{\mathrm{eff}}}(\grev{H}_K)+\log(1/\delta)}{n}}+\frac{r_{\grev{\mathrm{eff}}}(\grev{H}_K)+\log(1/\delta)}{n}\right)\crev{,}
\]
\red{on the post-saturation window}.
\crev{Panel~(c) repeats (b) on the real $8\times8$ digit halves, where the operator estimated from the full dataset replaces $T_K$.}
\crev{We use $\delta=0.1$ and set $\widehat C_{0.9}$ to the smallest constant for which each bound holds on $90\%$ of runs, so the figure tests how each bound scales.}

\begin{figure}[t]
    \centering
    \includegraphics[width=\linewidth]{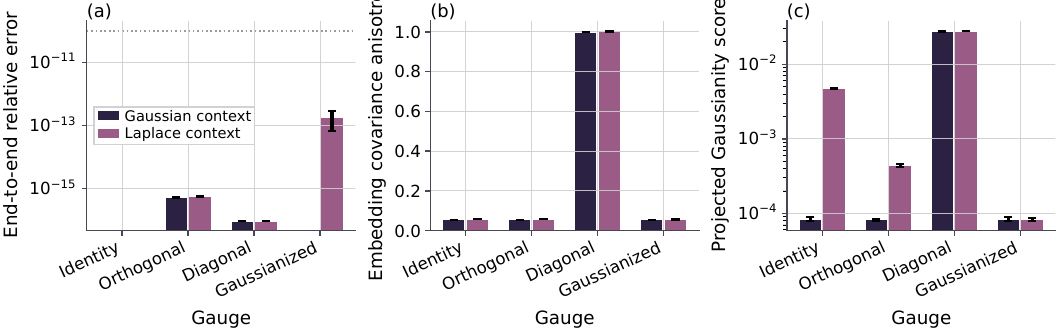}
    \caption{\small \red{\textbf{Gauge factorization (\cref{lem:gauge_invariance,thm:subsumes_cov_isotropy,thm:subsumes_gaussian_isotropy}).}
    Every gauge gives the same prediction up to roundoff (a), and only the diagonal gauge breaks covariance isotropy beyond finite-sample error (b).
    The identity gauge already gives a Gaussian embedding under Gaussian context (\cref{cor:linear_gauss}), while under Laplace context only the Gaussianizing gauge does (c).}}
    \label{fig:gauge-factorization}
\end{figure}

\paragraph{Gauge factorization.}
\Cref{fig:gauge-factorization} tests \cref{lem:gauge_invariance,thm:subsumes_cov_isotropy,thm:subsumes_gaussian_isotropy}.
We construct the population whitened map $T_K=U_KS_KV_K^\top$ and draw the SVD coordinate \red{$V_K^\top\widetilde Z$} of the whitened context from a standard Gaussian distribution (\cref{cor:linear_gauss}) or a standardized Laplace distribution.
We compare the pairs \red{$(\Lambda_G,F_G)$ of \cref{lem:gauge_invariance}} for four gauges $G$, namely the identity, a random orthogonal matrix, an anisotropic diagonal matrix \red{as a non-orthogonal control}, and a nonlinear map sending each coordinate to a standard-normal marginal.
Panel~(a) checks \cref{lem:gauge_invariance} \red{with the relative error of $F_G\circ\Lambda_G$ against $P_K=T_K\widetilde Z$}.
Panel~(b) checks \cref{thm:subsumes_cov_isotropy} \red{with the anisotropy of $\Lambda_G(Z)$, the relative Frobenius distance of its sample covariance from the nearest multiple of $I_d$}.
Panel~(c) checks \cref{thm:subsumes_gaussian_isotropy,cor:linear_gauss} with the projected Gaussianity statistic~\eqref{eq:predictive_isotropy_regularizer} of $\Lambda_G(Z)$, which averages the Epps--Pulley standard-normal statistic over \red{the coordinate axes and} random directions.

\subsection{Real-Image Regularizer Details}
\label{app:real-image-regularizer-details}
\begin{figure}[t]
    \centering
    \includegraphics[width=0.85\linewidth]{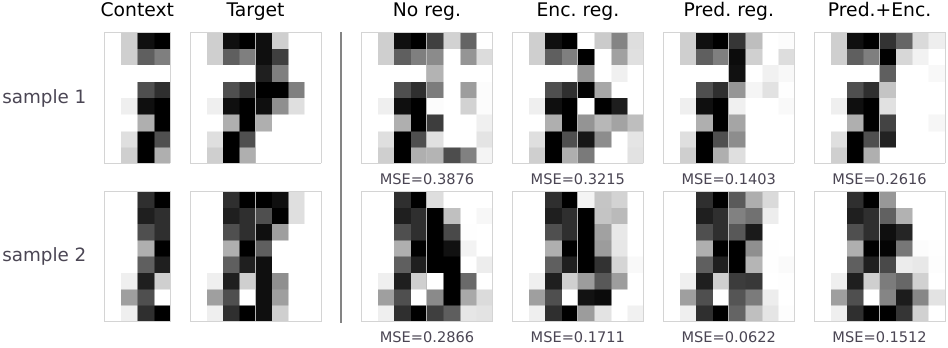}
    \caption{\small $8\times8$ digit completion examples. The left half is
    observed, and \red{the pixel head renders each objective's prediction of the right half}.}
    \label{fig:regularizer-digits-samples}
\end{figure}

\begin{figure}[t]
    \centering
    \includegraphics[width=0.85\linewidth]{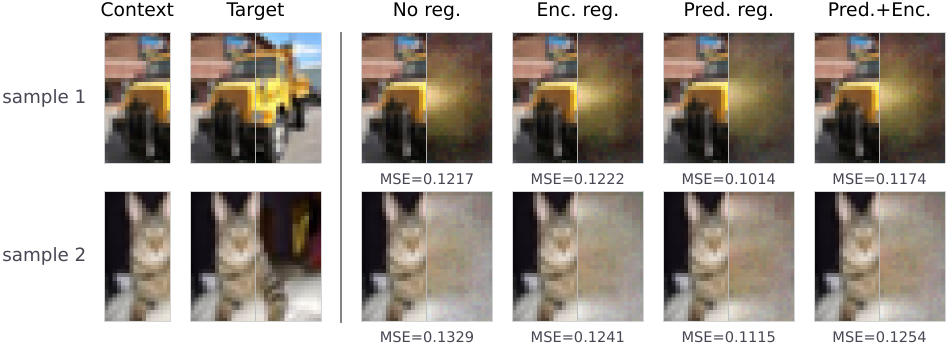}
    \caption{\small \green{CIFAR-10 completion examples. The left half is observed, and} \red{the pixel head renders each objective's prediction of the right half}.}
    \label{fig:regularizer-cifar10-samples}
\end{figure}

\begin{figure}[t]
    \centering
    \includegraphics[width=0.85\linewidth]{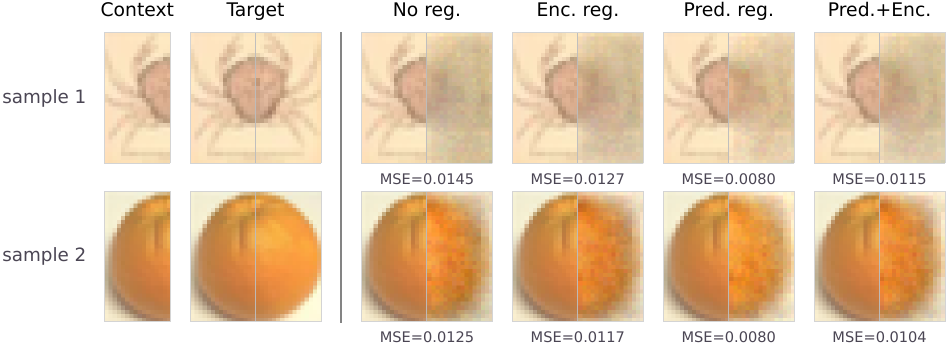}
    \caption{\small \red{CIFAR-100 completion examples. The left half is observed, and the pixel head renders each objective's prediction of the right half.}}
    \label{fig:regularizer-cifar100-samples}
\end{figure}

\green{\Cref{fig:regularizer-digits-samples,fig:regularizer-cifar10-samples,fig:regularizer-cifar100-samples} show completions for $8\times8$ digits}\red{, CIFAR-10 and CIFAR-100.}

\paragraph{\red{Objectives.}}
\red{The four objectives in \cref{tab:regularizer-realdata} are special cases of}
\[
    \mathcal L
    =
    \mathcal L_{\mathrm{pred}}
    +
    \lambda_{\mathrm{emb}}\mathcal L_{\mathrm{emb\text{-}iso}}
    +
    \lambda_{\mathrm{pred}}\mathcal R_{\mathrm{PI}},
\]
where \red{$\mathcal L_{\mathrm{pred}}$ is the latent MSE between the predictions and the teacher embedding,} $\mathcal R_{\mathrm{PI}}$ is the regularizer~\eqref{eq:predictive_isotropy_regularizer} on the \red{predictions}, and \red{$\mathcal L_{\mathrm{emb\text{-}iso}}$ is the same penalty on the encoder embedding}.
\begin{crevedit}
Both penalties add a moment-matching term on the batch mean $\hat\mu$ and covariance $\widehat C$ of their $d$-dimensional representation,
\begin{align}
\mathcal M:=\frac{1}{d}\|\hat\mu\|^2+\frac{1}{d^2}\|\widehat C-I_d\|_F^2,
\label{eq:moment_matching}
\end{align}
scaled by the covariance weight given below.
We evaluate the Epps--Pulley statistic at $t\in\{0.5,1,1.5,2\}$.
We center each batch first, so $\mathcal M$ supplies the mean constraint.
\end{crevedit}
Encoder-side regularization sets $\lambda_{\mathrm{pred}}=0$, prediction-side regularization sets $\lambda_{\mathrm{emb}}=0$, and the combined objective uses both.
\red{The pixel head trains on the detached predictions with its own pixel MSE.}

\paragraph{\red{Architectures and training.}}
The $8\times8$ task \red{trains on a stratified $8\%$ split, chooses regularizer weights on $500$ held-out images, and tests on the rest.
Its encoder, predictor, and pixel head are MLPs with hidden width $512$, and the embedding and prediction are $16$-dimensional.
It trains with AdamW for $400$ epochs with batch size $32$, learning rate $10^{-3}$, no weight decay, covariance weight $10$, and $32$ random projection directions plus the coordinate axes, with regularizer weights from eleven values between $0.05$ and $5000$.}

The MNIST task uses a convolutional encoder with channels $(64,128,256)$ and a \red{$16$-dimensional} embedding, \red{a linear $16{\to}16$ predictor, and a convolutional pixel head}.
It trains on $10000$ images \red{with AdamW} for $50$ epochs with batch size $256$, learning rate $3{\times}10^{-4}$ with cosine decay, \red{weight decay $2$ on the encoder and predictor and $10^{-4}$ on the pixel head}, covariance weight $1.0$, and $128$ random projection directions \red{plus the coordinate axes}, and it is tested on the standard split.
\red{Regularizer weights are chosen from $\{0.08, 0.24, 0.8, 2.4, 8, 24\}$ by validation latent risk on $5000$ images drawn from the training images outside the training split.}

\green{The CIFAR-10 and CIFAR-100 tasks use the MNIST architecture and training settings, adapted to $32\times32$ color images.
They train on $10000$ stratified images from the $50000$-image training split and are tested on the standard $10000$-image split.
\Cref{tab:architectures} specifies all three architectures layer by layer.}

\begin{table}[t]
\centering
\color{markgreen}
\caption{\small \green{\textbf{\red{Encoder, predictor, and pixel-head architectures.}}
Convolutions are listed as kernel/stride and input$\to$output channels, and ConvT is a transposed convolution.}}
\label{tab:architectures}
\small
\setlength{\tabcolsep}{4pt}
\begin{tabular}{llll}
\hline
Component & $8{\times}8$ digits & MNIST CNN & CIFAR-10/100 CNN \\
\hline
Context / target & $32$ / $32$ & $1{\times}28{\times}14$ & $3{\times}32{\times}16$ \\
Encoder input layer & Linear $32{\to}512$ & Conv $3{\times}3$, $1{\to}64$ & Conv $3{\times}3$, $3{\to}64$ \\
Encoder stage 1 & -- & Conv $3{\times}3$/2, $64{\to}128$ & Conv $3{\times}3$/2, $64{\to}128$ \\
Encoder stage 2 & -- & Conv $3{\times}3$/2, $128{\to}256$ & Conv $3{\times}3$/2, $128{\to}256$ \\
Spatial path & -- & $28{\times}14{\to}14{\times}7{\to}7{\times}4$ & $32{\times}16{\to}16{\times}8{\to}8{\times}4$ \\
Encoder head & Linear $512{\to}16$ & Linear $7168{\to}512{\to}\red{16}$ & Linear $8192{\to}512{\to}\red{16}$ \\
Embedding dim & $16$ & \red{$16$} & \red{$16$} \\
Predictor & Linear $16{\to}512{\to}16$ & \red{Linear $16{\to}16$} & \red{Linear $16{\to}16$} \\
Predictor dim & $16$ & \red{$16$} & \red{$16$} \\
\red{Pixel head} projection & -- & Linear $\red{16}{\to}64{\cdot}7{\cdot}4$ & Linear $\red{16}{\to}64{\cdot}8{\cdot}4$ \\
\red{Pixel head} stage 1 & -- & ConvT $4{\times}3$/2, $64{\to}128$ & ConvT $4{\times}4$/2, $64{\to}128$ \\
\red{Pixel head} stage 2 & -- & ConvT $4{\times}4$/2, $128{\to}256$ & ConvT $4{\times}4$/2, $128{\to}256$ \\
Readout & \red{Linear $16{\to}512{\to}32$} & Conv $1{\times}1$, $256{\to}1$ & Conv $1{\times}1$, $256{\to}3$ \\
Norm / activation & GELU & GroupNorm($8$) + GELU & GroupNorm($8$) + GELU \\
Parameters & \red{$6.7{\times}10^{4}$} & \red{$4.7{\times}10^{6}$} & \red{$5.3{\times}10^{6}$} \\
\hline
\end{tabular}
\end{table}

\paragraph{\red{Metrics.}}
\red{Foreground MSE is the MSE over target pixels with intensity above $0.05$.
The Gaussianity distance is $\mathcal R_{\mathrm{PI}}$ evaluated on \red{the test-set predictions}, and the predictive effective rank is $r_{\grev{\mathrm{eff}}}(\widehat C)$ (\cref{lem:concentration}) for their sample covariance $\widehat C$. We also evaluate the effective rank of the encoder embedding, and its Gaussianity distance after whitening it. Whitening is a linear gauge (\cref{lem:gauge_invariance}) that folds into the last encoder layer and the first predictor layer, so it leaves every prediction unchanged and makes the embedding isotropic.}

\begin{figure}[t]
    \centering
    \includegraphics[width=\linewidth]{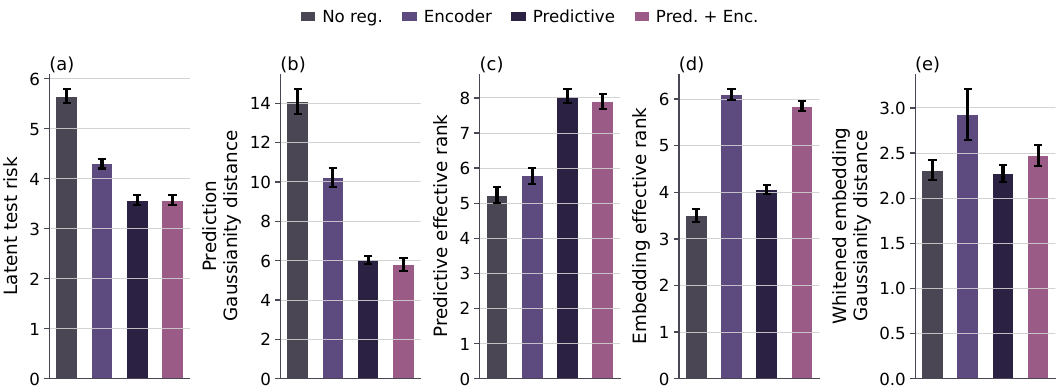}
    \caption{\small \red{\textbf{Regularizer~\eqref{eq:predictive_isotropy_regularizer} on $8\times8$ digits.}
    Gaussianity distances are in units of $10^{-3}$. Relative to no regularization, prediction-side regularization lowers the Gaussianity distance from $14.1$ to $6.04$ and raises the predictive effective rank from $5.24$ to $8.06$, beyond encoder-side regularization ($10.2$ and $5.78$). Encoder-side regularization instead raises the embedding effective rank from $3.50$ to $6.09$.}}
    \label{fig:regularizer-digits}
\end{figure}

\begin{figure}[t]
    \centering
    \includegraphics[width=\linewidth]{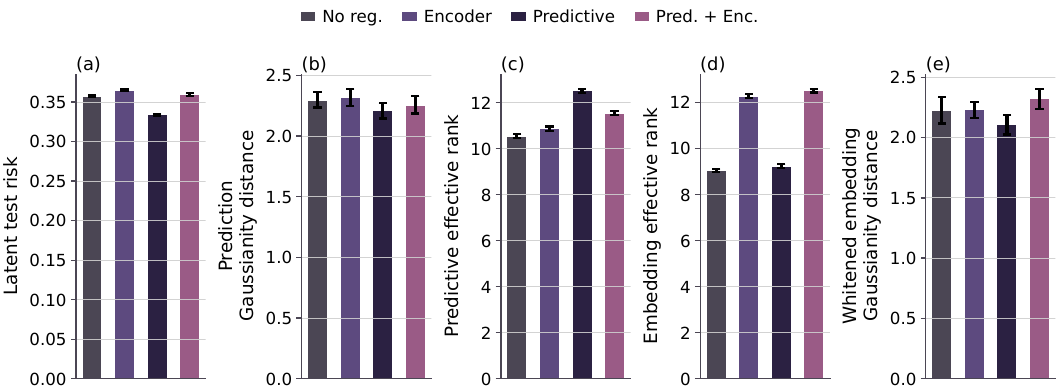}
    \caption{\small \red{\textbf{Regularizer~\eqref{eq:predictive_isotropy_regularizer} on MNIST.}
    Gaussianity distances are in units of $10^{-3}$. Relative to no regularization, prediction-side regularization lowers the Gaussianity distance from $2.30$ to $2.21$, which encoder-side regularization barely changes, and raises the predictive effective rank from $10.55$ to $12.52$. Encoder-side regularization instead raises the embedding effective rank from $9.05$ to $12.29$ but the predictive effective rank only to $10.87$.}}
    \label{fig:regularizer-mnist}
\end{figure}

\begin{figure}[t]
    \centering
    \includegraphics[width=\linewidth]{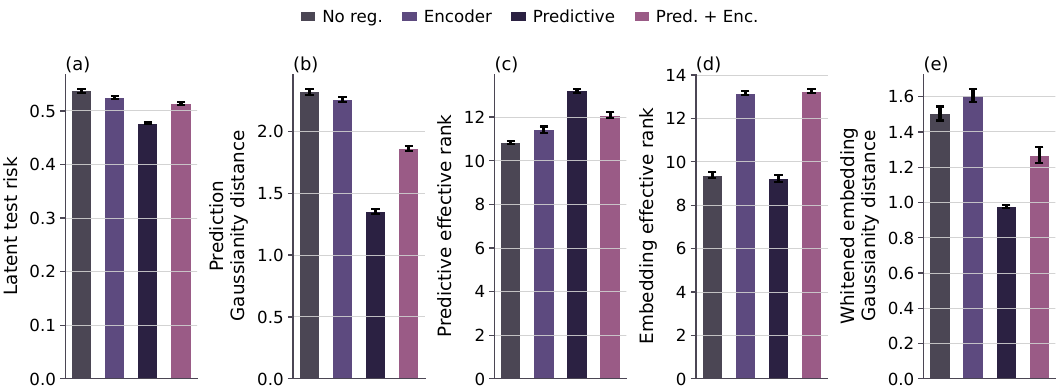}
    \caption{\small \green{\textbf{Regularizer~\eqref{eq:predictive_isotropy_regularizer} on CIFAR-10.}}
    \red{Gaussianity distances are in units of $10^{-3}$. Relative to no regularization, prediction-side regularization lowers the Gaussianity distance from $2.32$ to $1.35$, which encoder-side regularization barely changes, and raises the predictive effective rank from $10.84$ to $13.21$. Encoder-side regularization instead raises the embedding effective rank from $9.39$ to $13.16$ but the predictive effective rank only to $11.43$. After whitening, prediction-side regularization lowers the encoder embedding's Gaussianity distance from $1.50$ to $0.98$, which encoder-side regularization raises to $1.61$.}}
    \label{fig:regularizer-cifar10}
\end{figure}

\begin{figure}[t]
    \centering
    \includegraphics[width=\linewidth]{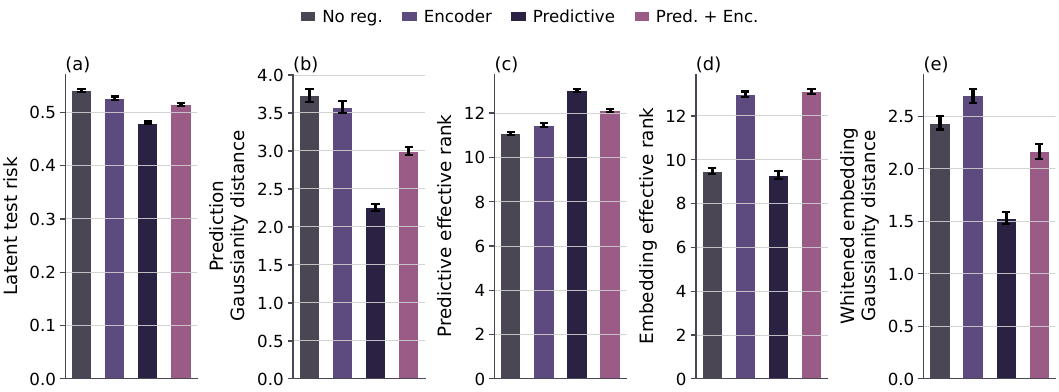}
    \caption{\small \green{\textbf{Regularizer~\eqref{eq:predictive_isotropy_regularizer} on CIFAR-100.}}
    \red{Gaussianity distances are in units of $10^{-3}$. Relative to no regularization, prediction-side regularization lowers the Gaussianity distance from $3.73$ to $2.25$, which encoder-side regularization barely changes, and raises the predictive effective rank from $11.07$ to $13.03$. Encoder-side regularization instead raises the embedding effective rank from $9.49$ to $12.98$ but the predictive effective rank only to $11.46$. After whitening, prediction-side regularization lowers the encoder embedding's Gaussianity distance from $2.44$ to $1.53$, which encoder-side regularization raises to $2.70$.}}
    \label{fig:regularizer-cifar100}
\end{figure}

\clearpage
\section*{NeurIPS Paper Checklist}

\begin{enumerate}

\item {\bf Claims}
    \item[] Question: Do the main claims made in the abstract and introduction accurately reflect the paper's contributions and scope?
    \item[] Answer: \answerYes{}
    \item[] Justification: The main claims are scoped to the linearized/frozen-teacher setting and matched to the stated theorems.

\item {\bf Limitations}
    \item[] Question: Does the paper discuss the limitations of the work performed by the authors?
    \item[] Answer: \answerYes{}
    \item[] Justification: Please see the Limitations paragraph at the end of Appendix B (Related Works and Discussion).

\item {\bf Theory assumptions and proofs}
    \item[] Question: For each theoretical result, does the paper provide the full set of assumptions and a complete (and correct) proof?
    \item[] Answer: \answerYes{}
    \item[] Justification: Please see our main text and appendix.

    \item {\bf Experimental result reproducibility}
    \item[] Question: Does the paper fully disclose all the information needed to reproduce the main experimental results of the paper to the extent that it affects the main claims and/or conclusions of the paper (regardless of whether the code and data are provided or not)?
    \item[] Answer: \answerYes{}
    \item[] Justification: Please see our experimental section.

\item {\bf Open access to data and code}
    \item[] Question: Does the paper provide open access to the data and code, with sufficient instructions to faithfully reproduce the main experimental results, as described in supplemental material?
    \item[] Answer: \answerYes{}
    \item[] Justification: We release a public code repository (\url{https://github.com/thermau5/on-jepa-isotropy}) containing experiment scripts, configurations, plotting scripts, tests, and reproduction instructions. The experiments use public datasets (\texttt{sklearn} digits, MNIST, CIFAR-10, and CIFAR-100) and synthetic generators included in the repository.

\item {\bf Experimental setting/details}
    \item[] Question: Does the paper specify all the training and test details (e.g., data splits, hyperparameters, how they were chosen, type of optimizer) necessary to understand the results?
    \item[] Answer: \answerYes{}
    \item[] Justification: Please see our experimental section.

\item {\bf Experiment statistical significance}
    \item[] Question: Does the paper report error bars suitably and correctly defined or other appropriate information about the statistical significance of the experiments?
    \item[] Answer: \answerYes{}
    \item[] Justification: Please see our experimental section.

\item {\bf Experiments compute resources}
    \item[] Question: For each experiment, does the paper provide sufficient information on the computer resources (type of compute workers, memory, time of execution) needed to reproduce the experiments?
    \item[] Answer: \answerYes{}
    \item[] Justification: Please see our experimental section.
    
\item {\bf Code of ethics}
    \item[] Question: Does the research conducted in the paper conform, in every respect, with the NeurIPS Code of Ethics \url{https://neurips.cc/public/EthicsGuidelines}?
    \item[] Answer: \answerYes{}
    \item[] Justification: All authors read through carefully.

\item {\bf Broader impacts}
    \item[] Question: Does the paper discuss both potential positive societal impacts and negative societal impacts of the work performed?
    \item[] Answer: \answerYes{}
    \item[] Justification: Please see our impact statement.
    
\item {\bf Safeguards}
    \item[] Question: Does the paper describe safeguards that have been put in place for responsible release of data or models that have a high risk for misuse (e.g., pre-trained language models, image generators, or scraped datasets)?
    \item[] Answer: \answerNA{}
    \item[] Justification: The paper releases no pretrained models, datasets, or other assets that could pose misuse or dual-use risks.

\item {\bf Licenses for existing assets}
    \item[] Question: Are the creators or original owners of assets (e.g., code, data, models), used in the paper, properly credited and are the license and terms of use explicitly mentioned and properly respected?
    \item[] Answer: \answerYes{}
    \item[] Justification: Please see our experimental section.

\item {\bf New assets}
    \item[] Question: Are new assets introduced in the paper well documented and is the documentation provided alongside the assets?
    \item[] Answer: \answerYes{}
    \item[] Justification: The code repository is documented with a README covering dependencies, reproduction commands, generated outputs, and dataset usage. The paper does not introduce a new dataset or pretrained model.

\item {\bf Crowdsourcing and research with human subjects}
    \item[] Question: For crowdsourcing experiments and research with human subjects, does the paper include the full text of instructions given to participants and screenshots, if applicable, as well as details about compensation (if any)? 
    \item[] Answer: \answerNA{}
    \item[] Justification: The paper does not involve crowdsourcing or research with human subjects.

\item {\bf Institutional review board (IRB) approvals or equivalent for research with human subjects}
    \item[] Question: Does the paper describe potential risks incurred by study participants, whether such risks were disclosed to the subjects, and whether Institutional Review Board (IRB) approvals (or an equivalent approval/review based on the requirements of your country or institution) were obtained?
    \item[] Answer: \answerNA{}
    \item[] Justification: The paper does not involve research with human subjects, so no IRB approval was required.

\item {\bf Declaration of LLM usage}
    \item[] Question: Does the paper describe the usage of LLMs if it is an important, original, or non-standard component of the core methods in this research? Note that if the LLM is used only for writing, editing, or formatting purposes and does \emph{not} impact the core methodology, scientific rigor, or originality of the research, declaration is not required.
    \item[] Answer: \answerYes{}
        \item[] Justification: The core contributions of this paper are theoretical (a reduced-rank regression formulation of JEPA, the predictive isotropy condition, and accompanying proofs). LLM-based coding assistants were used as basic code assistance for implementing the numerical validation experiments (e.g., plotting and data pipelines), and did not impact the core methodology, scientific rigor, or originality of the research. \crev{The exception is \cref{pf:iso_expected_risk,sec:soft_balancing}, which were added after the review as a concrete quantitative instance of the theory. LLMs assisted the derivation of their proofs. The LLM Usage Disclosure lists every use.}

\end{enumerate}

\end{document}